\documentclass[10pt]{article} 
\usepackage[preprint]{tmlr}

\usepackage{amsmath,amsfonts,bm}

\def\eqref#1{equation~\ref{#1}}

\def\1{\bm{1}}

\DeclareMathAlphabet{\mathsfit}{\encodingdefault}{\sfdefault}{m}{sl}
\SetMathAlphabet{\mathsfit}{bold}{\encodingdefault}{\sfdefault}{bx}{n}

\newcommand{\R}{\mathbb{R}}

\DeclareMathOperator{\Tr}{Tr}

\usepackage{hyperref}
\usepackage{url}

\title{Designing JEPAs for Control: Spectral Geometry and Controllable Affine Dynamics}

\author{\name Avirup Das \email avirup.das@postgrad.manchester.ac.uk \\
      \addr Department of Computer Science\\
      The University of Manchester
      \AND
      \name Jaeyoung Lee \email jaeyoung.lee@manchester.ac.uk \\
      \addr Department of Computer Science\\
      The University of Manchester
      \AND
      \name Samuel Kaski \email samuel.kaski@aalto.fi \\
      \addr Department of Computer Science\\
      The University of Manchester\\
      Aalto University}

\def\month{MM}  
\def\year{YYYY} 
\def\openreview{\url{https://openreview.net/forum?id=XXXX}} 

\usepackage{amssymb, amsthm}
\usepackage{graphicx, subcaption, wrapfig, multirow}
\usepackage{longtable, booktabs, microtype}
\newtheorem{theorem}{Theorem}[section]
\newtheorem{lemma}[theorem]{Lemma}
\newtheorem{proposition}[theorem]{Proposition}
\newtheorem{remark}[theorem]{Remark}
\newcommand{\std}[1]{\ensuremath{{\scriptstyle \pm #1}}}

\begin{document}

\maketitle
{\let\thefootnote\relax\footnotetext{Preprint.}}

\begin{abstract}
Joint-embedding predictive world models learn visual representations and latent dynamics without reconstructing observations, offering a compact space for planning and optimal control. However, their suitability for control depends on the geometry of the learned coordinates and the structure of the induced dynamics. We study these properties using a relation-Dirichlet objective to shape the geometry of the learned representation. For an analytical VICReg formulation with soft anti-collapse regularization, we derive an eigengap-dependent bound characterizing the stability of the relation-defined low-frequency spectral subspace under joint predictive training. We then establish how local coordinate conditioning and higher-order derivatives influence the curvature of the induced dynamics and the achievable affine approximation error. To address controllability in latent space, we characterize a class of affine dynamics with a Brunovsk\'y realization under an orthogonal change of basis, guaranteeing Kalman controllability while preserving latent distances and coordinate conditioning. Controlled geometric experiments and visual-control evaluations demonstrate how the choice of training relations and dynamics parameterization influences geometric fidelity, finite-horizon control authority, and closed-loop planning. These findings offer theoretical insights and empirical evidence toward developing geometry-aware world models for control from learned visual coordinates.
\end{abstract}

\section{Introduction}
\label{sec:introduction}
Model-based control separates representation and dynamics learning from action selection, allowing the learned model to be reused by established planning and optimal-control procedures. This separation is particularly attractive in visual control, where observations are high dimensional while the variables required for control are often much lower dimensional. A substantial body of work therefore learns compact visual representations and predictive latent dynamics for planning or policy improvement from images~\citep{watter2015embed,finn2016spatial,hafner2019planet,zhang2019solar,hansen2022tdmpc,hansen2024tdmpc2}. Predictive coding and joint-embedding approaches further demonstrate that visual representations and dynamics can be learned without reconstructing future observations at the pixel level \citep{shu2020predictive,schwarzer2021spr,sobal2026learning,maes2026lewm}. These developments make the learned representation part of the control computation itself. Latent coordinates determine the geometry in which costs and local approximations are evaluated, while the learned transition model determines how actions propagate through that geometry.

The dependence of costs and local models on latent coordinates has motivated control-oriented representation learning methods that seek simple predictive dynamics, locally linear transitions, or low transition curvature \citep{watter2015embed,banijamali2018robust,zhang2019solar,levine2020pcc,shu2020predictive}. Recent work further demonstrates that the geometry of learned trajectories affects distance-based planning and the conditioning of its optimization objective~\citep{wang2026temporal}. However, the same underlying dynamics can exhibit substantially different local curvature under different coordinate transformations. Poorly conditioned coordinates can amplify perturbations through the inverse map, while higher-order coordinate derivatives further influence the curvature of the induced dynamics. Understanding these dependencies is essential for determining when the dynamics induced by the learned representations admit accurate affine approximations. Spectral analyses of self-supervised learning relate inter-sample relations and representation objectives to classical spectral embedding methods and kernel eigenspaces~\citep{haochen2021spectral,balestriero2022spectral,kiani2022joint}, connecting self-supervised learning to manifold-learning constructions \citep{belkin2003laplacian,coifman2006diffusion}. We build on this perspective by using a relation-Dirichlet objective over observations to shape latent coordinates. We characterize the stability of its low-frequency spectral structure under joint predictive training, deriving a bound that accounts for predictive compatibility, approximate whitening of latents, encoder approximation, and optimization error. We further show how the curvature of the induced dynamics is bounded by local coordinate conditioning and higher-order derivatives, relating the geometry of the learned representation to the best achievable accuracy of affine dynamics approximations.

The usefulness of these coordinates for control also depends on whether the induced dynamics can be approximated accurately over the states relevant to planning. The curvature of the induced dynamics determines the best achievable affine approximation error, thereby motivating the use of affine and locally linear latent dynamics with established optimization-based controllers~\citep{shu2020predictive, bounou2021efficient, zhang2026lalqr}. Recent works on joint-embedding world models also establish conditions under which recovering latent variables up to an orthogonal transformation preserves optimal latent-space planning~\citep{klindt2026lejepa}. For controlled affine dynamics, predictive accuracy alone does not determine whether control inputs can influence all latent directions. Fitting \(z_{t+1}=Kz_t+Bu_t+c\) places no constraint on the Kalman rank condition \citep{kalman1960contributions,kailath1980linear}, so an accurate affine model may still have unreachable latent directions. Recent work has accordingly incorporated controllability guarantees directly into the learned linear dynamics~\citep{miao2026koopman}. However, introducing such structure should also preserve the coordinate geometry that governs affine approximation. We show that a controllable affine realization can be expressed in an orthogonally related control basis. The resulting dynamics are Kalman controllable for every admissible parameter value, while the orthogonal transformation preserves latent distances and the singular values of the coordinate map, and therefore preserves its local conditioning.

These results motivate a unified study of how representation geometry and latent dynamics structure affect control from high-dimensional observations. Our contributions are threefold.
\begin{itemize}
    \item \textbf{Control-oriented spectral geometry.}
    We formulate representation learning through a general relation-Dirichlet objective and characterize the spectral structure induced by joint predictive training. We show that the learned representation remains close to the target low-frequency eigenspace under controlled approximation, whitening, and optimization error. We further derive how local coordinate conditioning influences the curvature and affine-approximation error of the induced latent dynamics.

    \item \textbf{Controllable latent dynamics without geometric distortion.}
    We characterize a class of multi-input affine latent dynamics that is Kalman controllable for every admissible parameter value. By expressing the control realization in an orthogonally related basis, the construction preserves pairwise latent distances and the local conditioning of the learned coordinate map. We establish the corresponding invariance of the Dirichlet objective and the transformation properties of quadratic costs and finite-horizon controllability Gramians.

    \item \textbf{Mechanistic and end-to-end validation.}
    We investigate the predicted relationships between representation geometry, dynamics structure, and control through measurements of latent distortion, local conditioning, prediction accuracy, and finite-horizon control authority. Controlled geometric studies examine how the learned representation affects affine modeling, while visual-control benchmarks evaluate the implications of these properties for closed-loop planning from high-dimensional observations.
\end{itemize}

\section{Control from Learned Visual Coordinates}
\label{sec:control_from_visual_coordinates}

We consider a controlled nonlinear system with physical state $s_t\in\mathcal S\subseteq\mathbb R^{d_s}$, control input $u_t\in\mathcal U\subseteq\mathbb R^{d_u}$, and high-dimensional observation $x_t\in\mathcal X$,
\begin{equation}
    s_{t+1}=f(s_t,u_t),
    \qquad
    x_t=g(s_t).
    \label{eq:physical_system}
\end{equation}
A standard formulation for model-based control from high-dimensional observations introduces a lower-dimensional latent state, learns predictive dynamics in that space, and performs planning or control using the learned model \citep{levine2020pcc,shu2020predictive}. In the offline setting, training is based on a dataset $\mathcal D$ of observation-control trajectories. We represent the information available at time $t$ by a finite history $h_t=\bigl(x_{t-L+1:t},u_{t-L+1:t-1}\bigr)\in\mathcal H$ and encode it as $z_t=E_\theta(h_t)\in\mathbb R^m$. A reconstruction-free formulation learns the controlled transition directly in representation space, $\widehat z_{t+1}=F_\psi(z_t,u_t)$, without training an observation decoder from latent states back to the observation space. This removes the requirement for the learned coordinates to preserve observation-level information solely for reconstruction, while the latent predictive objective constrains the representation to support controlled dynamics \citep{shu2020predictive,balestriero2024reconstruction}.

At deployment, the learned dynamics define a latent rollout for each candidate control sequence $U_t=(u_t,\ldots,u_{t+H_p-1})$, and the controller selects the sequence that minimizes the associated finite-horizon cost,
\begin{align}
    \widehat z_t &= E_\theta(h_t), \qquad
    \widehat z_{t+k+1}=F_\psi(\widehat z_{t+k},u_{t+k}),
    \quad k=0,\ldots,H_p-1,
    \label{eq:latent_rollout} \\
    U_t^\star &\in \arg\min_{U_t\in \mathcal{U}^{H_p}}J(U_t;h_t),
    \qquad
    J(U_t;h_t) = \sum_{k=0}^{H_p-1} \ell(\widehat z_{t+k},u_{t+k}) + \ell_T(\widehat z_{t+H_p}). \label{eq:latent_control_objective}
\end{align}
Here $H_p$ is the planning horizon, and $\ell$ and $\ell_T$ are stage and terminal costs respectively. The finite-horizon optimization through learned latent rollouts underlies latent MPC and related test-time planning methods \citep{hansen2024tdmpc2,zhou2025dinowm,sobal2026learning}. For goal-reaching, a visual goal $h_g$ can be encoded as $z_g=E_\theta(h_g)$ and evaluated with a terminal objective such as $\ell_T(z)=\lVert z-z_g\rVert_2^2$ \citep{zhou2025dinowm,wang2026temporal}. This makes the encoder $E_\theta$ part of the optimization problem \ref{eq:latent_control_objective}, since the representation determines the distances between predicted and goal states and how perturbations in the underlying trajectory space are scaled when expressed in latent coordinates. When feasible trajectories are curved or non-uniformly distorted in the representation, Euclidean distance between their endpoints can differ substantially from distance accumulated along feasible transitions, yielding a poorly conditioned planning objective \citep{wang2026temporal}. Therefore, the encoder determines both the coordinates in which the learned dynamics are composed and, for distance-based latent costs, the geometry in which control objective is evaluated. The learning problem is therefore to identify coordinates that are simultaneously predictive under control and suitable for optimization over the behavior-supported region of the data.

\section{Representation Geometry and Latent Dynamics for Control}
\label{sec:rep_geometry_latentdyn}
\subsection{Joint spectral-predictive learning}
\label{sec:problem_joint}

The latent coordinates introduced previously are shaped jointly by the representation and dynamics objectives. A relation-based self-supervised objective constrains the coordinates through pairwise relations and, under appropriate whitening constraints, admits a spectral characterization determined by the relation graph \citep{balestriero2022spectral, kiani2022joint}. At the same time, the encoder $E_\theta$ is optimized jointly with the dynamics model $F_\psi$ to support accurate rollouts under control. The resulting coordinates therefore reflect an interaction between the predictive fit and the spectral structure preferred by the relation-based objective.

Consider a finite set of histories $\{h_i\}_{i=1}^N$ on which the relation structure is defined, and let $Z=[z_1,\ldots,z_N]^\top\in\mathbb R^{N\times m}$ denote their embeddings. Let $W=W^\top\in\mathbb R_+^{N\times N}$ be the corresponding relation matrix with $W_{ii}=0$, $D_W=\operatorname{diag}(W\mathbf 1)$, and $L_W=D_W-W$. The corresponding relation energy is
\begin{equation}
    \mathcal E_W(Z) =\frac12\sum_{i,j=1}^{N}W_{ij}\lVert z_i-z_j\rVert_2^2 =\Tr(Z^\top L_W Z).
    \label{eq:relation_dirichlet}
\end{equation}
This is the graph Dirichlet form associated with $W$ \citep{von2007tutorial, belkin2003laplacian}, and appears as the pairwise-relation in spectral analyses of joint-embedding objectives~\citep{balestriero2022spectral}. Let $P=I_N-\frac1N\mathbf 1\mathbf 1^\top$ and $C_Z=(N-1)^{-1}Z^\top PZ$ denote the sample covariance of the centered embeddings. The analytical VICReg formulation replaces the standard variance hinge by a squared variance-to-one penalty while retaining the off-diagonal covariance penalty \citep{bardes2022vicreg,balestriero2022spectral},
\begin{align}
    &\mathcal L_{\mathrm{var}}(Z) =\sum_{k=1}^m\bigl(1-[C_Z]_{kk}\bigr)^2, \qquad
    \mathcal L_{\mathrm{cov}}(Z) =\sum_{k\neq\ell}[C_Z]_{k\ell}^2, \label{eq:analytical_vicreg}\\
    &\mathcal L_{\mathrm{rep}}(Z;W)
    =\lambda_{\mathrm{rel}}\mathcal E_W(Z) +\lambda_{\mathrm{var}}\mathcal L_{\mathrm{var}}(Z) +\lambda_{\mathrm{cov}}\mathcal L_{\mathrm{cov}}(Z).\label{eq:representation_objective}
\end{align}

The same encoder is simultaneously constrained by the latent dynamics objective, which measures rollout error over a horizon $H$:
\begin{equation}
    \mathcal L_{\mathrm{dyn}}(\theta,\psi) =
    \mathbb E_{\mathcal D}\!\left[\frac1H\sum_{k=1}^{H} \left\lVert \widehat z_{t+k}-E_\theta(h_{t+k}) \right\rVert_2^2 \right].
    \label{eq:latent_dynamics_loss}
\end{equation}
The encoder and dynamics model are therefore optimized with the joint representation and dynamics objective~\citep{sobal2026learning}:
\begin{equation}
    \mathcal L_{\mathrm{joint}}(\theta,\psi) =
    \mathcal L_{\mathrm{dyn}}(\theta,\psi)
    + \mathcal L_{\mathrm{rep}}(Z_\theta;W).
    \label{eq:joint_objective}
\end{equation}

The spectral reference associated with the representation objective can be identified by first considering exact centering and whitening. With $Y=PZ$ and $C_Z=I_m$,
\begin{equation}
    Y^\top\mathbf 1=0,
    \qquad
    Y^\top Y=(N-1)I_m.
    \label{eq:ordinary_whitening}
\end{equation}
For a connected relation graph, let $0=\nu_0<\nu_1\leq\cdots\leq\nu_{N-1}$ denote the eigenvalues of $L_W$, with $v_0\propto\mathbf 1$. Under the constraints in \eqref{eq:ordinary_whitening}, minimizing the relation energy \ref{eq:relation_dirichlet} is a Rayleigh-Ritz trace problem whose solution spans the lowest non-constant eigenspace of $L_W$ \citep{von2007tutorial}. For $m\leq N-2$, the spectral reference subspace and corresponding eigengap are
\begin{equation}
    \mathcal U_\star =\operatorname{span}\{v_1,\ldots,v_m\}, \qquad \Delta_m=\nu_{m+1}-\nu_m .
    \label{eq:spectral_target}
\end{equation}

However, joint training does not optimize this constrained spectral problem in isolation. The dynamics loss may favor coordinates that reduce rollout error, while the representation loss favors the low-frequency structure induced by $W$. Consequently, if $\widehat{\mathcal U}=\operatorname{col}(PZ_{\widehat\theta})$ denotes the centered subspace learned at the joint solution, the resulting problem is to characterize the deviation between $\widehat{\mathcal{U}}$ and $\mathcal{U}_\star$ under soft whitening and joint optimization. We measure this deviation through the principal angles between the two subspaces, $\left\lVert \sin\Theta(\widehat{\mathcal U},\mathcal U_\star)\right\rVert_F^2,$  which provide a basis-invariant measure of discrepancy \citep{stewart1990matrix}.

\subsection{Induced dynamics and coordinate conditioning}
\label{sec:problem_induced_dynamics}
The finite-sample spectral structure above is defined for any fixed relation matrix $W$. When $W$ is constructed from local geometric affinities on histories lyong on a smooth manifold $\mathcal M$, it also admits a continuum interpretation. Under dense sampling, appropriate graph construction and kernel scaling, and spectral separation, low-frequency graph-Laplacian eigenvectors converge to eigenfunctions of a continuum Laplacian whose form depends on the graph normalization and sampling density, yielding smooth low-frequency coordinate functions \citep{trillos2018variational, hein2007}. However, smoothness of the coordinate map does not by itself control the curvature of the dynamics expressed in those coordinates. Regularity of the dynamics is important for planning and control because it provides control over the sensitivity of predicted trajectories to local perturbations and model errors \citep{asadi2018lipschitz,gelada2019deepmdp}. For locally linear control, bounding this curvature is needed to ensure that first-order transition models remain accurate over a rollout \citep{levine2020pcc,shu2020predictive}. 

Let $\mathcal M\subset\mathcal H$ denote an $r$-dimensional $C^2$ manifold of behavior histories, and let $T:\mathcal M\times\mathcal U\rightarrow\mathcal M$ denote the induced transition. For the learned coordinate map $\Phi=E_\theta|_{\mathcal M}$, consider a compact region $\mathcal R_h\subset\mathcal M$ on which $\Phi$ is injective with a $C^2$ inverse on its image. The dynamics expressed in the learned coordinates are
\begin{equation}
    \Psi(z,u) = \Phi\!\left( T\!\left(\Phi^{-1}(z),u\right) \right), \qquad
    z\in\Phi(\mathcal R_h). \label{eq:induced_latent_dynamics}
\end{equation}
Even when $T$ and $\Phi$ are smooth, the local behavior of $\Psi$ depends on how the coordinate map and its inverse transform perturbations on $\mathcal R_h$. To characterize this transformation, let $V_h$ be an orthonormal basis for the tangent space $T_h\mathcal M$ and define the tangent Jacobian $J_{\Phi,\mathcal M}(h)=D\Phi(h)V_h$. For $m\geq r$, suppose that throughout $\mathcal R_h$,
\begin{equation}
    0<\alpha_\Phi
    \leq
    \sigma_{\min}\!\left(J_{\Phi,\mathcal M}(h)\right)
    \leq
    \sigma_{\max}\!\left(J_{\Phi,\mathcal M}(h)\right)
    \leq\beta_\Phi,
    \qquad
    \kappa_\Phi=\frac{\beta_\Phi}{\alpha_\Phi}.
    \label{eq:coordinate_conditioning}
\end{equation}
The constants $\alpha_\Phi$ and $\beta_\Phi$ bound local contraction and expansion along the behavior-supported manifold, while $\kappa_\Phi$ measures the conditioning of the learned coordinates. While these bounds characterize the first-order coordinate distortion, the accuracy of local affine approximations to $\Psi=\Phi\circ T\circ\Phi^{-1}$ also depends on how rapidly its differential varies across $\Phi(\mathcal R_h)\times\mathcal U$. This variation is characterized by
\begin{equation}
    M_\Psi =
    \sup_{(z,u)\in\Phi(\mathcal R_h)\times\mathcal U}
    \left\lVert D^2\Psi(z,u)\right\rVert_{\mathrm{op}},
    \label{eq:latent_curvature}
\end{equation}
where derivatives with respect to $z$ are restricted to admissible tangent
directions of $\Phi(\mathcal M)$. We derive an upper bound on $M_\Psi$ in terms of the conditioning and higher-order derivatives of the coordinate transformation, together with the first- and second-order derivatives of $T$, thereby relating how the learned coordinate geometry controls the second-order remainder of local affine approximations.

\subsection{Affine latent dynamics and controllability}
Affine dynamics offer a tractable structure for planning and control~\citep{mondal2024efficient, bounou2021efficient}, but their effectiveness depends on the accuracy of capturing the nonlinear transitions induced by the learned representation. This accuracy depends on the curvature of the induced dynamics and the range of latent states and control inputs over which the approximation is evaluated. Consider the controlled affine model
\begin{equation}
\widehat z_{t+1}=Kz_t+Bu_t+c .
\label{eq:affine_surrogate}
\end{equation}
Let $\mu$ denote the behavior-induced distribution over $(z,u)\in\Phi(\mathcal R_h)\times\mathcal U$. The best achievable affine approximation error is
\begin{equation}
\mathcal R_{\mathrm{aff}}(\mathcal R_h) = \inf_{K,B,c} \mathbb E_{(z,u)\sim\mu} \left[\left\lVert \Psi(z,u)-(Kz+Bu+c) \right\rVert_2^2\right].
\label{eq:affine_risk}
\end{equation}

A small affine approximation error, however, does not guarantee controllability. The predictive loss in \ref{eq:joint_objective} constrains the error between predicted and observed latent transitions, but does not ensure that control inputs can influence every latent direction. For the $m$-dimensional model in \eqref{eq:affine_surrogate}, full-state controllability is characterized by the Kalman rank condition
\begin{equation}
\operatorname{rank}\mathcal C(K,B)=m, \qquad \mathcal C(K,B) = \bigl[B,KB,\ldots,K^{m-1}B\bigr].
\label{eq:kalman_rank}
\end{equation}
If $\operatorname{rank}\mathcal C(K,B)<m$, the reachable subspace is strictly smaller than the latent state space, even when the model accurately predicts transitions on the training distribution \citep{kalman1960contributions,kailath1980linear}. To impose controllability while preserving the geometry of the learned representation, consider an orthogonal change of coordinates,
\begin{equation}
y_t=Q^\top z_t,
\qquad
Q^\top Q=I,
\qquad
y_{t+1}=A_cy_t+B_cu_t+d,
\label{eq:orthogonal_control_coordinates}
\end{equation}
where $(A_c,B_c)$ belongs to a multi-input Brunovsk\'y-type controllable family. Transforming back to the learned coordinates gives
\begin{equation}
K=QA_cQ^\top,
\qquad
B=QB_c,
\qquad
c=Qd .
\label{eq:orthogonal_effective_dynamics}
\end{equation}
Orthogonal transformations preserve pairwise Euclidean distances and the singular values of the tangent Jacobian $J_{\Phi,\mathcal M}$. We show that the structured realization guarantees controllability of $(K,B)$ for every admissible parameter value, while preserving the representation geometry and coordinate conditioning. We instantiate this construction as a trainable structured affine dynamics model, in which the orthogonal basis and the parameters of the multi-input Brunovsk\'y realization are optimized jointly with the neural encoder $E_\theta$. This is the affine dynamics model used for latent prediction and control during experiments.

\section{Geometry, Approximation, and Controllability}
\label{sec:geometry_approx_control}
The representation objective specifies a geometry for latent control, while the dynamics objective requires that geometry to support predictive transitions. We first establish how these two requirements interact during joint training. We then relate the learned coordinates to affine approximation and the controllability of the resulting model.

\subsection{Spectral structure under joint predictive learning}
\label{sec:joint_spectral_theory}

The spectral reference in \eqref{eq:spectral_target} minimizes the relation energy $\mathcal E_W(Z)$ under exact whitening conditions \ref{eq:ordinary_whitening}. The joint objective \eqref{eq:joint_objective} additionally fits latent dynamics and imposes whitening through penalties. To characterize the resulting deviation from the spectral reference, let $\vartheta=(\theta,\psi)$ collect the encoder and dynamics parameters. Since $L_W\mathbf{1}=0$, the relation energy depends only on the centered embeddings $Y_\vartheta=PZ_\theta$, where $P=I_N-\mathbf{1}\mathbf{1}^\top/N$. We decompose objective \ref{eq:joint_objective} as
\begin{equation}
\mathcal J(\vartheta)=\lambda_{\mathrm{rel}}\mathcal E_W(Y_\vartheta)+\mathcal Q(\vartheta),\qquad 
\mathcal Q(\vartheta)=\mathcal L_{\mathrm{dyn}}(\vartheta)+\lambda_{\mathrm{var}}\mathcal L_{\mathrm{var}}(Z_\theta)+\lambda_{\mathrm{cov}}\mathcal L_{\mathrm{cov}}(Z_\theta),
\label{eq:rev_joint_decomposition}
\end{equation}
where $\mathcal Q$ collects the latent dynamics loss and the anti-collapse penalties. For a parameter choice $\vartheta$, let $C_\vartheta=(N-1)^{-1}Y_\vartheta^\top Y_\vartheta$ denote the sample covariance of the centered embeddings. The whitening constraint in \eqref{eq:ordinary_whitening} is imposed through the penalties in \eqref{eq:analytical_vicreg}. For $a,b>0$, the analytical penalty $\mathcal W_{a,b}(C)=a\sum_k(1-C_{kk})^2+b\sum_{k\neq l}C_{kl}^2$ satisfies
\begin{equation}
\mathcal W_{a,b}(C)\leq\tau
\quad\Longrightarrow\quad
\lVert C-I_m\rVert_{\mathrm{op}}
\leq\sqrt{\tau/a+\tau/b}.
\label{eq:rev_main_penalty_whitening}
\end{equation}
Thus, sufficiently small variance-covariance penalties ensure that $C_\vartheta$ is close to identity. When $\lVert C_\vartheta-I_m\rVert_{\mathrm{op}}<1$, the covariance is positive definite and allows us to construct
\begin{equation}
X_\vartheta
=(N-1)^{-1/2}Y_\vartheta C_\vartheta^{-1/2},
\qquad
X_\vartheta^\top X_\vartheta=I_m,
\qquad
\operatorname{col}(X_\vartheta)
=\operatorname{col}(Y_\vartheta).
\label{eq:rev_rewhiten_definition}
\end{equation}
The matrix $X_\vartheta$ is a Euclidean-orthonormal representative of the learned subspace. It allows the relation energy to be compared with the exactly whitened spectral reference while preserving the subspace represented by the encoder. The corresponding energy comparison is established in Appendix~\ref{app:rev_whitening}.

To accommodate finite encoder capacity and potential incompatibility between spectral structure and predictive learning, consider an admissible comparator $\vartheta^\circ$, i.e., a feasible encoder-dynamics parameter choice whose embedding covariance is sufficiently close to identity. Let
$\Omega_m=\sum_{i=1}^m\nu_i$ denote the minimum relation energy for an orthonormal representation, and define
$q_\star=\inf_\vartheta\mathcal Q(\vartheta)$.
The comparator is characterized by
\begin{align}
a_{\mathrm{spec}}(\vartheta^\circ)
&=\Tr
\left(X_{\vartheta^\circ}^\top L_W X_{\vartheta^\circ}\right)
-\Omega_m\geq0,
&&\text{(spectral excess)},\nonumber\\
\Delta_{\mathcal Q}(\vartheta^\circ)
&=\mathcal Q(\vartheta^\circ)-q_\star\geq0,
&&\text{(non-relation compatibility gap)}.
\label{eq:rev_error_terms}
\end{align}
The spectral excess measures the comparator's additional relation energy relative to the low-frequency reference. The compatibility gap measures the additional dynamics and regularization loss incurred by choosing this comparator instead of minimizing $\mathcal Q$ alone. Together, these quantities characterize the trade-off between spectral approximation and predictive compatibility within the admissible model class. Finally, let $\eta_{\mathrm{opt}}\geq0$ bound the suboptimality of the learned parameters $\widehat\vartheta$ in the joint objective.

\begin{theorem}[Spectral stability under joint predictive learning]
\label{thm:rev_spectral_stability}
Let $W$ define a connected symmetric nonnegative relation graph, $1\le m\le N-2$, and $\Delta_m>0$. Assume $\lambda_{\mathrm{rel}}>0$, $q_\star> -\infty$, and
$\mathcal J(\widehat\vartheta)\le \inf_\vartheta\mathcal J(\vartheta)+\eta_{\mathrm{opt}}$.
Suppose there is an admissible comparator $\vartheta^\circ$ whose covariance and that of the learned embedding satisfy
\begin{equation}
\left\lVert C_{\vartheta^\circ}-I_m\right\rVert_{\mathrm{op}}\le\varepsilon_\circ<1,\qquad
\left\lVert C_{\widehat\vartheta}-I_m\right\rVert_{\mathrm{op}}\le\widehat\varepsilon<1.
\label{eq:rev_whitening_assumptions}
\end{equation}
Then the centered learned subspace $\widehat{\mathcal U}=\operatorname{col}(Y_{\widehat\vartheta})$ satisfies
\begin{equation}
\boxed{\displaystyle
\left\lVert\sin\Theta(\widehat{\mathcal U},\mathcal U_\star)\right\rVert_{\mathrm F}^2
\le
\frac{(\widehat\varepsilon+\varepsilon_\circ)\Omega_m
+(1+\varepsilon_\circ)a_{\mathrm{spec}}(\vartheta^\circ)
+\dfrac{\Delta_{\mathcal Q}(\vartheta^\circ)+\eta_{\mathrm{opt}}}
{(N-1)\lambda_{\mathrm{rel}}}}
{(1-\widehat\varepsilon)\Delta_m}.}
\label{eq:rev_joint_bound}
\end{equation}
\end{theorem}

The theorem quantifies how joint optimization can preserve the relation-defined low-frequency subspace despite competing predictive requirements. It relates the resulting subspace deviation to spectral approximation, predictive compatibility, whitening and optimization errors, with the relation weight $\lambda_{\mathrm{rel}}$ and boundary eigengap $\Delta_m$ governing their influence. When the spectral reference is realizable and both representations are exactly whitened, the influence of the non-relation objective $\mathcal Q$ in \eqref{eq:rev_joint_decomposition} can be isolated. For an admissible comparator spanning $\mathcal U_\star$, \eqref{eq:rev_joint_bound} reduces to
\begin{equation}
\left\lVert\sin\Theta(\widehat{\mathcal U},\mathcal U_\star)\right\rVert_{\mathrm F}^2
\le
\frac{\Delta_{\mathcal Q}(\vartheta^\circ)+\eta_{\mathrm{opt}}}
{(N-1)\lambda_{\mathrm{rel}}\Delta_m}.
\label{eq:rev_main_ideal_case}
\end{equation}
In this setting, the deviation from the spectral reference is controlled by the non-relation compatibility gap and optimization error. For fixed values of these terms, increasing the relation weight $\lambda_{\mathrm{rel}}$ tightens the bound. A larger boundary eigengap $\Delta_m$ likewise provides stronger control of subspace deviation, reflecting greater separation between the retained low-frequency modes and the remaining spectrum. Appendix~\ref{app:rev_spectral_derivation} establishes this connection through an excess-energy inequality and the joint-objective comparison.

For neural encoders with finite capacity, the low-frequency reference may only be approximated within the available representation class. The resulting trade-off depends on both the accuracy of this spectral approximation and the ability of nearby representations to support predictive dynamics. Appendix~\ref{app:rev_class_refinements} characterizes these contributions separately, relating the approximation capacity of the encoder to its compatibility with the latent dynamics objective. The comparison can also be sharpened using the non-relation losses attained by the learned model and comparator, as derived in Appendix~\ref{app:rev_predictive_refinements}. Under soft whitening, the covariance errors introduce an additional dependence on the relative strengths of the relation and anti-collapse objectives, so increasing $\lambda_{\mathrm{rel}}$ alone need not improve spectral agreement.

\subsection{Coordinate conditioning and induced latent curvature}
\label{sec:coordinate_curvature_theory}
The induced transition in \ref{eq:induced_latent_dynamics} is the composition $\Psi=\Phi\circ T\circ\Phi^{-1}$. Its second-order variation depends on the derivatives of the history transition and the coordinate transformation. We bound this variation using the tangent-Jacobian conditioning in \ref{eq:coordinate_conditioning} and the latent curvature defined in \ref{eq:latent_curvature}.

Let $H_\Phi=\Phi^{-1}$ on $\Phi(\mathcal R_h)$, and write $\mathcal D_h=\mathcal R_h\times\mathcal U$ and $\mathcal D_z=\Phi(\mathcal R_h)\times\mathcal U$. The successor-history region is $\mathcal R_h^+=\{T(h,u):(h,u)\in\mathcal D_h\}$. Assume that $H_\Phi$, $T$, and $\Phi$ admit compatible $C^2$ local extensions, and let $\mathcal N_z$ be an open neighborhood of $\mathcal D_z$ on which their composition is well-defined. Assume the following bounds hold uniformly for $(z,u)\in\mathcal N_z$, with $h=H_\Phi(z)$ and $h^+=T(h,u)$:
\begin{equation}
\begin{gathered}
\lVert D_hT(h,u)\rVert_{\mathrm{op}}\le L_h,\qquad
\lVert D_uT(h,u)\rVert_{\mathrm{op}}\le L_u, \qquad \lVert D^2T(h,u)\rVert_{\mathrm{op}}\le M_T,\\
\lVert DH_\Phi(z)\rVert_{\mathrm{op}}\le \alpha_\Phi^{-1},\qquad
\lVert D^2H_\Phi(z)\rVert_{\mathrm{op}}\le M_H,\qquad 
\lVert D\Phi(h^+)\rVert_{\mathrm{op}}\le \beta_\Phi,\qquad
\lVert D^2\Phi(h^+)\rVert_{\mathrm{op}}\le M_\Phi.
\end{gathered}
\label{eq:coordinate_curvature_derivative_bounds}
\end{equation}

On the embedded latent manifold, the inverse differential is bounded by $\alpha_\Phi^{-1}$ along tangent directions, as implied by \ref{eq:coordinate_conditioning}. The uniform bounds above additionally apply to the chosen local extensions on $\mathcal N_z$.

\begin{proposition}[Coordinate conditioning and induced latent curvature]
\label{prop:coordinate_curvature_bound}
Under the regularity and derivative assumptions above, the curvature of the induced transition satisfies
\begin{equation}
\boxed{\displaystyle
M_\Psi\le
M_\Phi\left(\frac{L_h}{\alpha_\Phi}+L_u\right)^2
+\beta_\Phi\left[
M_T\max\{\alpha_\Phi^{-2},1\}+L_hM_H
\right].}
\label{eq:coordinate_curvature_bound}
\end{equation}
The same upper bound holds for the Hessian of the chosen extension throughout $\mathcal N_z$.
\end{proposition}

The first term bounds the second-order variation introduced by the encoder, while the second accounts for curvature in the history transition and inverse coordinates. The factors $\alpha_\Phi^{-1}$ and $\beta_\Phi$ characterize the influence of coordinate conditioning on this bound, together with the higher-order derivatives of $\Phi$, $H_\Phi$, and $T$. The proof is given in Appendix~\ref{app:coordinate_curvature_proof}.

\begin{remark}[Regional affine approximation]
\label{rem:affine_approx_error}
The curvature bound in \ref{eq:coordinate_curvature_bound} also provides a guarantee for affine approximation over a bounded operating region. Let the behavior-induced distribution $\mu$ in \ref{eq:affine_risk} be supported within distance $R$ of a reference state-control pair $(z_0,u_0)\in\mathcal D_z$, and suppose the line segments connecting this point to the support of $\mu$ lie in $\mathcal N_z$. Let $\overline M_\Psi$ bound the Hessian of the induced-dynamics extension on these segments, with the right-hand side of \ref{eq:coordinate_curvature_bound} providing a valid choice. Then the best achievable affine approximation error satisfies
\begin{equation}
\mathcal R_{\mathrm{aff}}(\mathcal R_h)
\leq \frac{\overline M_\Psi^2 R^4}{4}.
\label{eq:regional_affine_bound}
\end{equation}
The bound follows from a first-order Taylor approximation of the induced transition.
\end{remark}

\subsection{Controllability of structured affine dynamics}
\label{sec:affine_controllability_theory}

The Kalman rank condition in \ref{eq:kalman_rank} characterizes whether the control inputs of an affine model can reach every latent direction. We enforce this property through a structured realization in the orthogonal control coordinates of \ref{eq:orthogonal_control_coordinates}. The construction uses multi-input Brunovsk\'y chains as a controllable base and learns dependencies between their coordinates (see Appendix~\ref{app:structured_controllability_proof} for the canonical matrices and a brief background).

Consider $q$ chains with lengths $n_1,\ldots,n_q\geq1$, where $1\leq q\leq\min\{m,d_u\}$ and $\sum_{j=1}^q n_j=m$. Let $A_{\mathrm{shift}}\in\R^{m\times m}$ denote the within-chain shift matrix and let $\widetilde B\in\R^{m\times q}$ inject one virtual input into the final coordinate of each chain. The control-basis dynamics is parameterized by
\begin{equation}
A_c=A_{\mathrm{shift}}+\widetilde B F, \qquad B_c=\widetilde B\operatorname{diag}(g)M,
\label{eq:structured_brunovsky_pair}
\end{equation}
where $F\in\R^{q\times m}$ is a trainable full state-feedback matrix, $g\in\R_{>0}^{q}$ contains positive input gains, and $M\in\R^{q\times d_u}$ has full row rank. The feedback term allows the terminal update of each chain to depend on coordinates from every chain, extending the uncoupled shift structure while preserving controllability. The mixer $M$ maps the physical controls to the virtual inputs.

\begin{proposition}[Controllability of the structured affine realization]
\label{prop:structured_affine_controllability}
For any positive chain lengths summing to $m$, any $F\in\R^{q\times m}$, positive gains $g$, full-row-rank mixer $M$, and orthogonal $Q$, the affine pair
$(K,B)=(QA_cQ^\top,QB_c)$ satisfies $\operatorname{rank}\mathcal C(K,B)=m$.
\end{proposition}

Each Brunovsk\'y chain is reachable from its virtual input. Adding $\widetilde B F$ preserves this reachability since state feedback does not change the controllable subspace. Positive gains and full-row-rank input mixing preserve the span of the virtual inputs, and the orthogonal transformation transfers controllability to the learned latent coordinates. The guarantee concerns the structured affine pair, while its predictive accuracy is determined by the learned dynamics objective.

The orthogonal control basis also preserves the geometry of the representation. Since $\|Q^\top z_i-Q^\top z_j\|_2=\|z_i-z_j\|_2$, the relation energy in \ref{eq:relation_dirichlet} and Euclidean latent goal costs are unchanged when the coordinates of the goal are transformed consistently. More generally, a quadratic cost $(z-z_g)^\top S(z-z_g)$ becomes $(y-y_g)^\top Q^\top S Q(y-y_g)$ in the control coordinates, so the cost is preserved under the corresponding weight $Q^\top SQ$ and its eigenvalues are unchanged. The tangent Jacobian of $Q^\top\Phi$ is $Q^\top J_{\Phi,\mathcal M}$, which preserves the singular values and conditioning constants in \ref{eq:coordinate_conditioning}. For the finite-horizon controllability Gramian, we obtain
\begin{equation}
\mathcal G_H(K,B)
=\sum_{j=0}^{H-1}K^jBB^\top(K^\top)^j
=Q\mathcal G_H(A_c,B_c)Q^\top.
\label{eq:orthogonal_gramian_invariance}
\end{equation}
Thus the choice of orthogonal control basis leaves the Gramian eigenvalues unchanged. Controllability itself does not guarantee a uniform lower bound on these eigenvalues, which depend on the learned feedback and input gains.

\section{Experiments}
We evaluate how the interplay between representation geometry and predictive dynamics influences spectral alignment, latent controllability, and downstream visual control. We first examine predictive compatibility and soft whitening in a controlled setting with an exact spectral reference (Section~\ref{sec:exp_sectral_structure}). We then assess geometric fidelity and finite-horizon control authority on Planar navigation (Section~\ref{sec:exp_planar_geometry_control}), before evaluating closed-loop performance across five visual-control tasks (Section~\ref{sec:exp_visual_control}).

\subsection{Spectral structure under joint predictive learning}
\label{sec:exp_sectral_structure}
Theorem~\ref{thm:rev_spectral_stability} connects spectral retention under the joint objective in \ref{eq:joint_objective} to predictive compatibility, approximate whitening, and the relation eigengap. In visual control, these effects are difficult to separate because neither the ideal spectral coordinates nor their best achievable dynamics fit is known. We therefore study a controlled construction in which both can be determined analytically. This allows us to test whether spectral alignment and prediction can coexist, what changes when the reference dynamics are not affine, and how soft whitening modifies the outcome.

\begin{figure*}[t]
    \centering
    \begin{subfigure}[t]{0.495\textwidth}
        \centering
        \includegraphics[width=\linewidth]{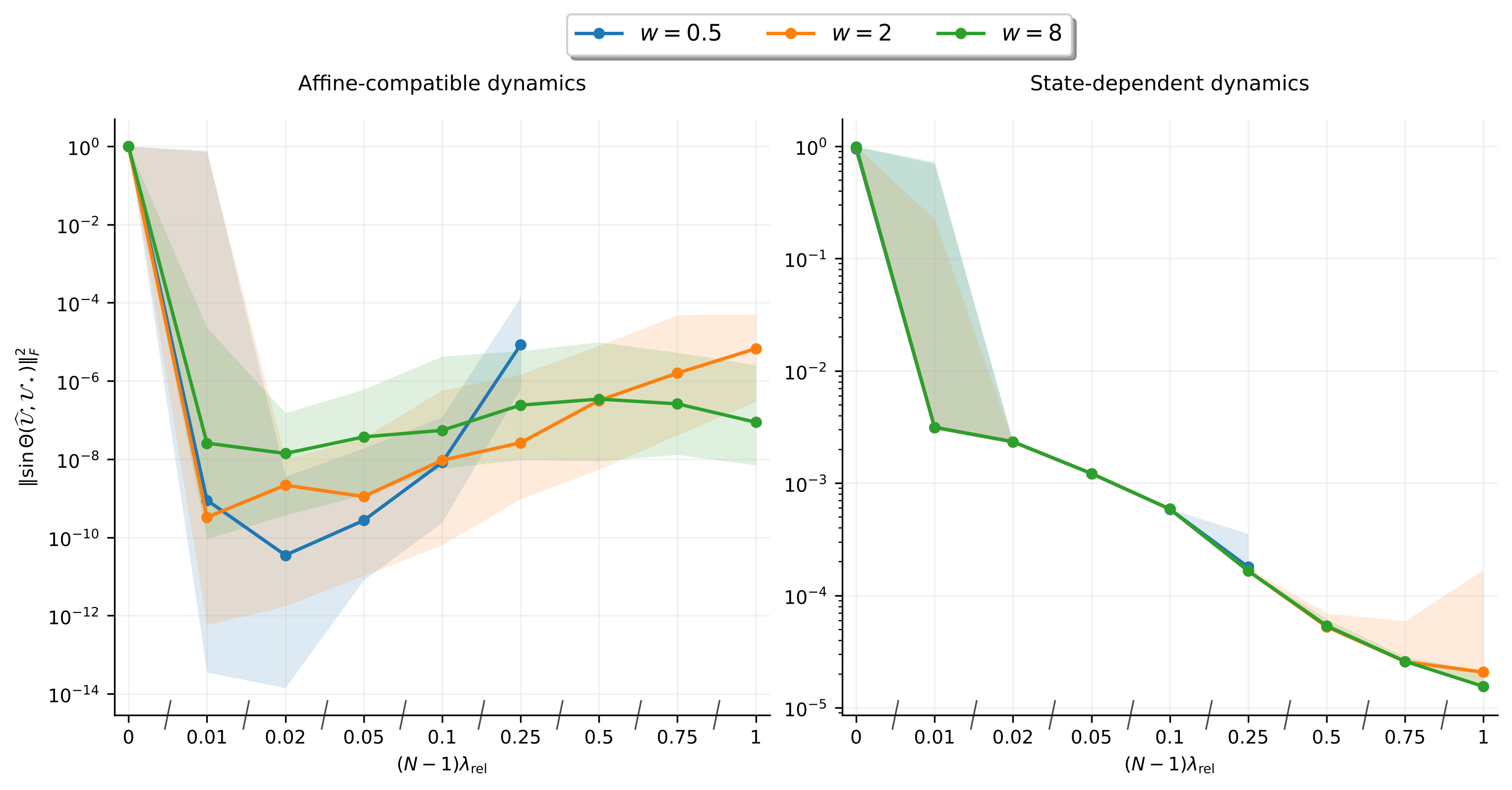}
        \caption{Squared spectral subspace deviation.}
        \label{fig:exp_alignment}
    \end{subfigure}
    \begin{subfigure}[t]{0.495\textwidth}
        \centering
        \includegraphics[width=\linewidth]{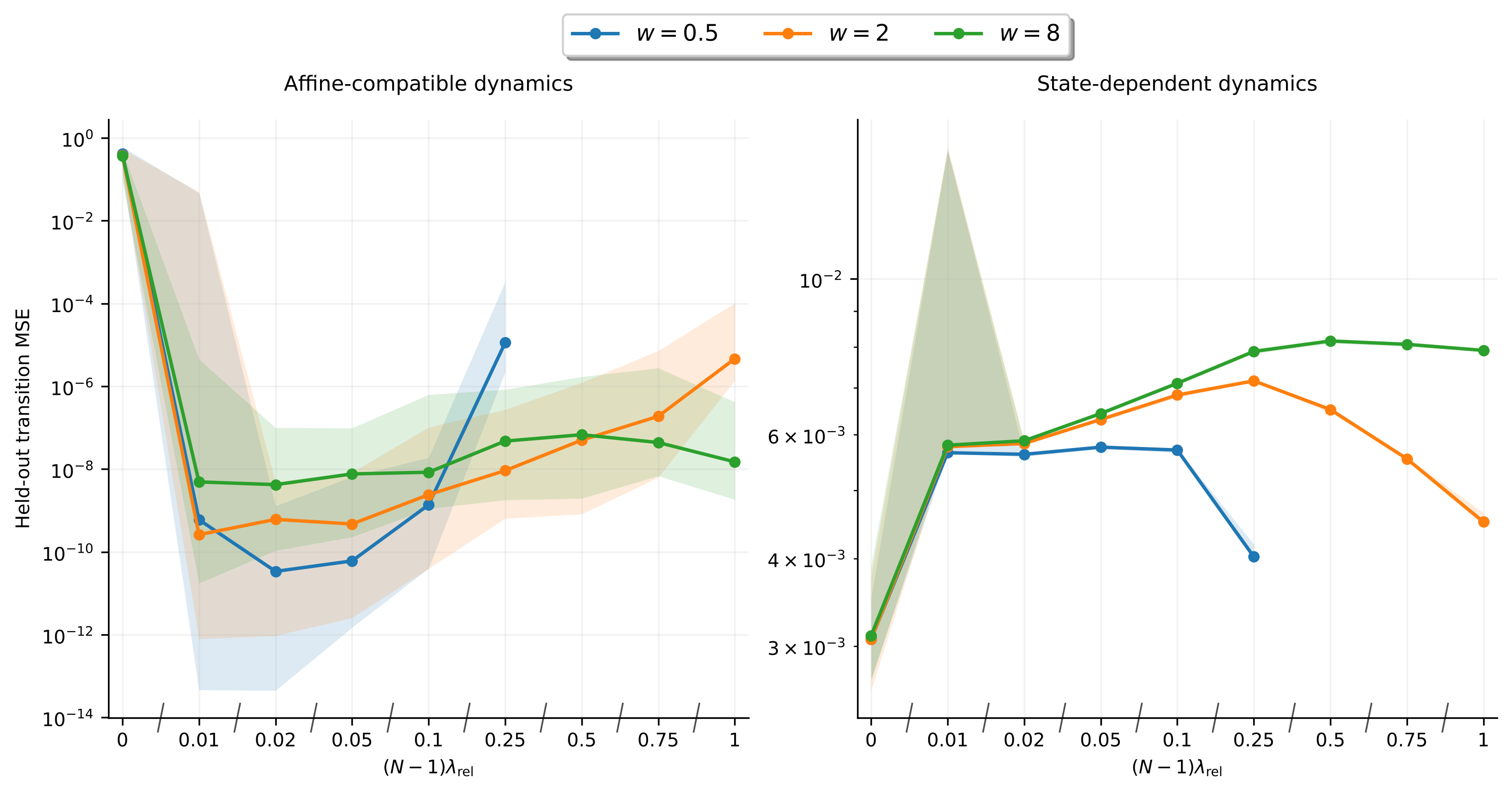}
        \caption{Held-out transition MSE.}
        \label{fig:exp_prediction}
    \end{subfigure}
    \caption{
        \textbf{Spectral alignment and predictive compatibility.}
        Effect of relation regularization on spectral deviation and held-out prediction error under affine-compatible and state-dependent dynamics.
    }
    \label{fig:exp_alignment_prediction}
\end{figure*}

\paragraph{Controlled compatibility experiment.} We construct a weighted relation graph on a $9\times9$ grid whose two lowest non-constant Laplacian eigenvectors are the centered grid coordinates, giving $\Omega_2=4$ and $\Delta_2=2$. We consider two controlled transition laws on the same grid. In the affine-compatible regime, the reference coordinates admit an exact affine predictor. In the state-dependent regime, a piecewise state-dependent drift introduces a nonzero best affine prediction error in those coordinates. The two regimes share the relation graph and the training and held-out state-action pairs. We jointly optimize a trainable two-dimensional node embedding and the structured controllable affine dynamics in \ref{eq:orthogonal_control_coordinates}. The experiments vary the normalized relation weight $\lambda_g=(N-1)\lambda_{\mathrm{rel}}\in\{0, 0.01, 0.02, 0.05, 0.1, 0.25, 0.5, 0.75, 1.0\}$ and the anti-collapse weight $w=\lambda_{\mathrm{var}}=\lambda_{\mathrm{cov}}\in\{0.5,2,8\}$, restricted to $\lambda_g<w$ since the whitening penalty cannot prevent collapse otherwise. All configurations are tested across 25 independent trials, with curves reporting medians and shaded bands the inter-quartile range. The exact construction and objective are given in Appendix~\ref{app:exp_spectral_graph}.

\paragraph{Spectral alignment and predictive compatibility.} We first examine whether joint training can preserve the relation-defined spectral structure while maintaining accurate affine predictions, and how this relationship changes when the reference dynamics are not affine. We measure deviation from the known reference $\mathcal U_\star=\operatorname{span}\{v_1,v_2\}$ using the squared principal-angle distance $d^2=\left\lVert\sin\Theta(\operatorname{col}(PZ),\mathcal U_\star)\right\rVert_{\mathrm F}^2$. Figure~\ref{fig:exp_alignment} shows that relation regularization substantially improves spectral alignment in both regimes. In the affine-compatible setting, $d^2$ decreases from approximately $1$ at $\lambda_g=0$ to below $10^{-5}$ for every $\lambda_g\geq 0.01$. The state-dependent regime also exhibits substantial improvements in alignment, although its deviation remains higher than in the compatible setting.

The corresponding predictive behavior reveals an important distinction. In Figure~\ref{fig:exp_prediction}, the held-out transition MSE in the affine-compatible regime decreases to approximately $10^{-5}$ or below for every $\lambda_g\geq 0.01$, demonstrating that accurate affine prediction and spectral alignment can be achieved simultaneously. In contrast, stronger relation regularization in the state-dependent regime improves spectral alignment at the expense of higher held-out prediction error. The median error rises from $0.003$ at $\lambda_g=0$ to $0.008$ for $w=8$, approaching the value $0.009$ attained by the best affine fit at the reference coordinates. For smaller $w$ it decreases again at larger $\lambda_g$ because the embedding contracts. This contrast directly illustrates the predictive-compatibility mechanism underlying \ref{eq:rev_joint_bound}. When the reference coordinates admit affine dynamics, the geometric and predictive objectives can be satisfied jointly. Under dynamics mismatch, preserving the relation-defined geometry can instead compromise predictive accuracy, demonstrating why spectral retention under joint learning must be considered alongside the compatibility gap in \ref{eq:rev_error_terms}.

\begin{wrapfigure}{r}{0.5\textwidth}
    \centering
    \includegraphics[width=\linewidth]{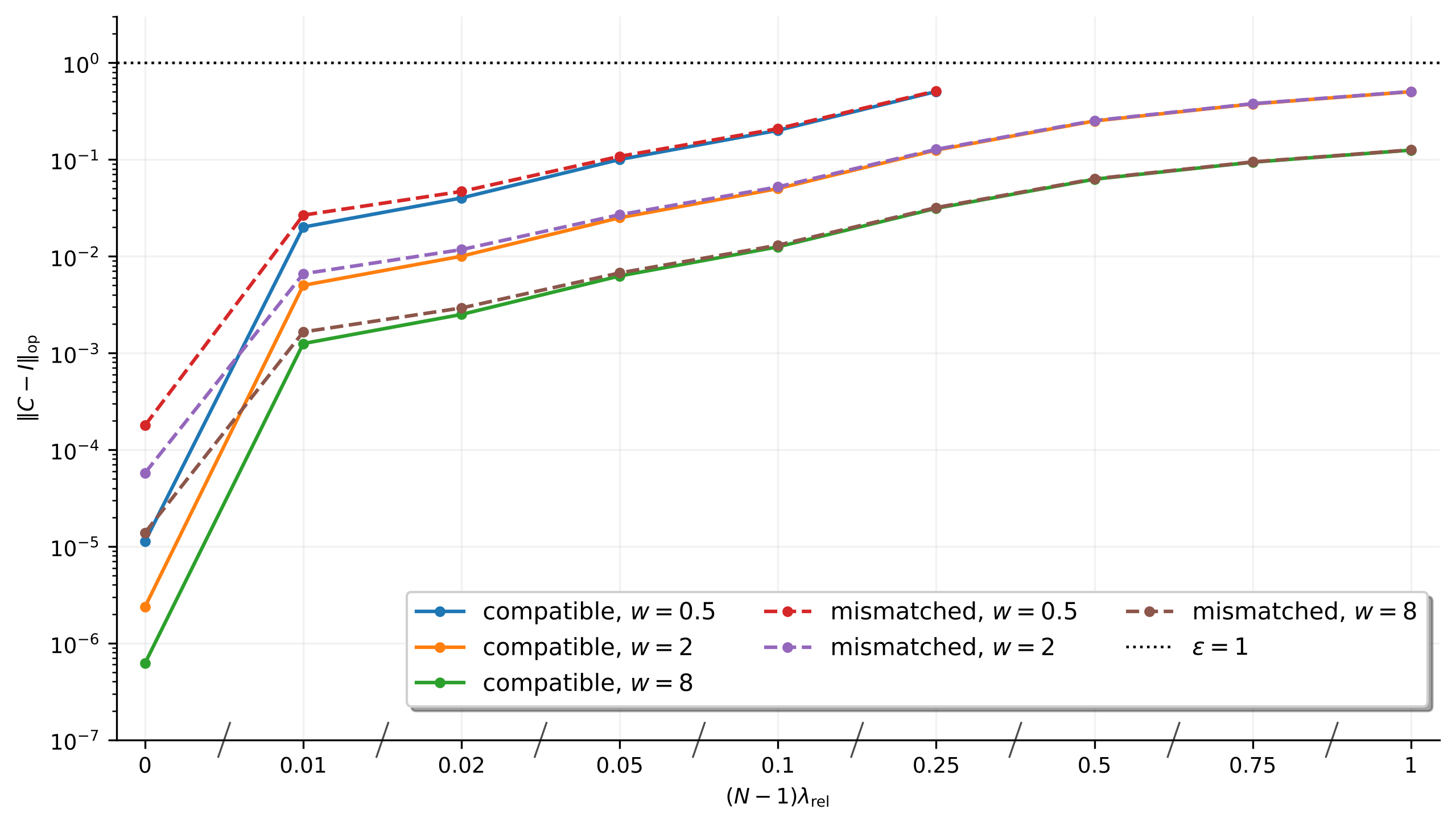}
    \caption{\textbf{Soft whitening under joint learning.} Covariance deviation $\varepsilon=\lVert C-I_2\rVert_{\mathrm{op}}$ across relation weights $\lambda_g$ and anti-collapse strengths $w$ for affine-compatible and state-dependent dynamics.}
    \label{fig:exp_spectral_whitening}
\end{wrapfigure}

\paragraph{Soft whitening and covariance contraction.}
The preceding results show that stronger relation regularization can improve spectral alignment, but this does not necessarily imply that the learned coordinates remain well-whitened. The relation energy can be reduced by contracting the embeddings without changing their subspace, whereas the variance penalty opposes such contraction. We therefore examine how the competing regularization objectives affect covariance whitening, whose deviation from identity contributes separately to the spectral stability bound in \ref{eq:rev_joint_bound}. We measure this deviation as $\varepsilon=\lVert C-I_2\rVert_{\mathrm{op}}$. Figure~\ref{fig:exp_spectral_whitening} shows that increasing the relation weight $\lambda_g$ generally increases covariance deviation in both regimes, whereas stronger anti-collapse regularization ($w=0.5,2,8$) suppresses this effect. All individual runs satisfy $\varepsilon<1$, consistent with the re-whitening assumptions in \ref{eq:rev_whitening_assumptions}. 

The affine-compatible setting provides an exact explanation for this behavior. For $0<\lambda_g<w$, the joint objective admits a global optimum with zero spectral deviation and prediction error, but whitening deviation remains non-zero $\varepsilon=\lambda_g/w$. Thus, stronger relation regularization can contract the embedding covariance even when the spectral subspace and affine dynamics are exact. This establishes that covariance drift can arise from the joint objective itself, rather than imperfect optimization, and explains why the stability bound in \ref{eq:rev_joint_bound} must account for whitening errors separately from spectral excess and predictive compatibility. The derivation and comparison with the observed covariance deviations are provided in Appendix~\ref{app:exp_spectral_scale}.

\paragraph{Spectral diagnostics and implications.}
Beyond the preceding measurements, the re-whitened spectral excess provides a finer characterization of the learned geometry. Across both dynamics regimes, the measured excess respects the eigengap lower bound $e_{\mathrm{spec}}\ge\Delta_2d^2$, while its slack reveals the contribution of higher graph-frequency modes to the remaining subspace error. Appendix~\ref{app:exp_spectral_diagnostics} examines this relationship and the realized comparator bounds, which remain valid but can be conservative even for nearly aligned representations. Together, these experiments substantiate the  distinction between spectral alignment, predictive compatibility, and approximate whitening, in \ref{eq:rev_joint_bound}. 

\subsection{Planar navigation: Representation geometry and control authority}
\label{sec:exp_planar_geometry_control}
We proceed to investigate whether the visual coordinates learned jointly with predictive dynamics preserve useful physical geometry and whether the resulting latent transitions provide sufficient control authority. We consider the simple obstacle-constrained Planar benchmark~\citep{levine2020pcc,shu2020predictive}, which provides $40\times40$ rendered observations of a system with two-dimensional physical states and actions, and learn a two-dimensional latent representation. The simplicity of the underlying system allows us to assess the learned geometry over the entire valid state domain, providing a direct reference for measuring local distortion and coordinate conditioning. At the same time, the obstacles distinguish Euclidean proximity from traversable proximity, making the preservation of physical neighborhoods relevant to navigation. We first evaluate the geometry of the learned representations and then examine the finite-horizon control authority of their predictive dynamics. The benchmark and reference graph, baselines, and evaluation metrics are detailed in Appendices~\ref{app:planar_reference}, \ref{app:planar_models}, and \ref{app:planar_metrics}, respectively.

\paragraph{Representation geometry.}
The relation objective in \ref{eq:relation_dirichlet} favors smooth coordinates over related states, while the coordinate-conditioning assumptions in \ref{eq:coordinate_conditioning} identify the local directional properties relevant to induced latent dynamics. We examine whether the dynamics parameterization used during joint training influences the preservation of obstacle-aware neighborhoods and the conditioning of the resulting coordinates. We compare the orthogonal Brunovsk\'y model with an unconstrained global-affine predictor, locally affine dynamics, a residual MLP, and PC3~\citep{shu2020predictive}. We measure scale-aligned edge distortion $D_{\mathrm{edge}}$ and physical-neighborhood overlap $O_8$ to assess local metric and neighborhood preservation, together with the median and 95th-percentile condition numbers $\kappa_{50}$ and $\kappa_{95}$ of locally estimated physical-to-latent Jacobians.

\begin{table}[]
\centering
\caption{\textbf{Representation geometry on Planar.} Mean $\pm$ standard deviation over 15 independent trials. Lower distortion and condition numbers and higher neighborhood overlap indicate more faithful local geometry.}
\label{tab:planar_geometry}
\begin{tabular}{@{}llcccc@{}}
\toprule
                  &                      & $D_{\mathrm{edge}}\downarrow$           & $O_8\uparrow$            &  $\kappa_{50}\downarrow$      & $\kappa_{95}\downarrow$         \\ \midrule
\multirow{4}{*}{\rotatebox[origin=c]{90}{VICReg +}} & Brunovsk\'y            & $\mathbf{0.25131\std{0.01362}}$ & $\mathbf{0.73892\std{0.01631}}$ & $\mathbf{1.36675\std{0.03602}}$ & $\mathbf{1.73087\std{0.03115}}$ \\
                  & Unconstrained Affine & $0.26763\std{0.01281}$ & $0.72280\std{0.01320}$ & $1.53820\std{0.07281}$ & $2.53426\std{0.04292}$ \\
                  & Locally Affine       & $0.30368\std{0.04725}$ & $0.69620\std{0.01293}$ & $1.46463\std{0.03355}$ & $2.29691\std{0.01805}$ \\
                  & Residual MLP         & $0.30531\std{0.02534}$ & $0.69355\std{0.01217}$ & $1.57793\std{0.05211}$ & $2.45708\std{0.03866}$ \\ \midrule
\multicolumn{2}{c}{PC3}                  & $0.28360\std{0.01583}$ & $0.70783\std{0.01735}$ & $1.90165\std{0.03569}$ & $3.12028\std{0.03237}$ \\ \bottomrule 
\end{tabular}
\end{table}

Table~\ref{tab:planar_geometry} shows that the orthogonal Brunovsk\'y model achieves the best mean across all four measures. Relative to the unconstrained affine model, it reduces the 95th-percentile condition number by $31.7\%$, compared with an $11.1\%$ reduction in median conditioning, while edge distortion decreases by a modest $6.1\%$. The larger improvement in the upper tail indicates that the structured model produces substantially less anisotropic coordinates in poorly conditioned regions. Since both models fit globally affine transitions, this comparison highlights the influence of the dynamics parameterization on the jointly learned representation. The proposed model also reduces edge distortion by $11.4\%$ and $\kappa_{95}$ by $44.5\%$ relative to PC3. The locally affine and residual MLP baselines recover less faithful neighborhood and metric structure despite their more flexible state-dependent predictions. Interestingly, these baselines achieve better conditioning metrics despite slightly poorer distortion and neighborhood overlap than PC3.

\begin{figure*}[t]
\centering
\begin{minipage}[t]{0.32\textwidth}
\centering
\includegraphics[width=\linewidth]{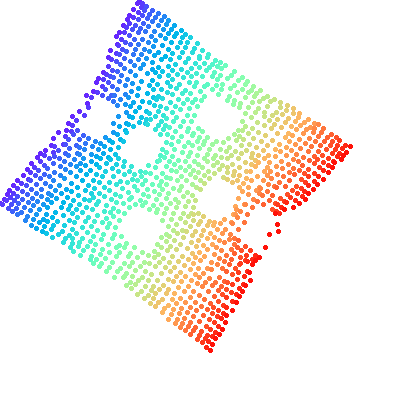}\\[-1pt]
{\small (a) Orthogonal Brunovsk\'y}
\end{minipage}\hfill
\begin{minipage}[t]{0.32\textwidth}
\centering
\includegraphics[width=\linewidth]{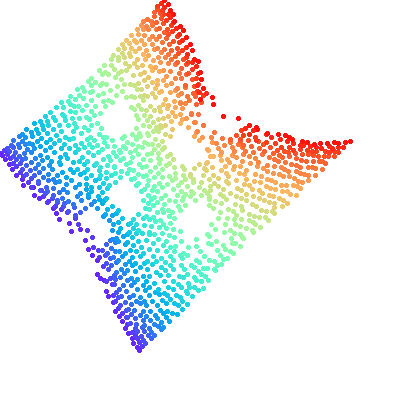}\\[-1pt]
{\small (b) Locally affine}
\end{minipage}\hfill
\begin{minipage}[t]{0.32\textwidth}
\centering
\includegraphics[width=\linewidth]{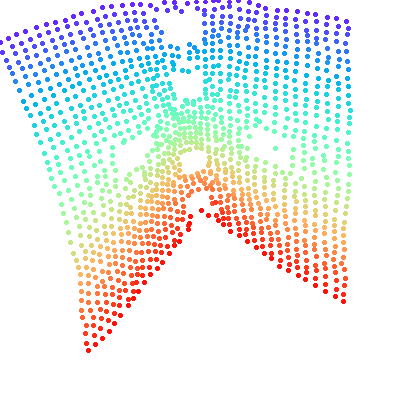}\\[-1pt]
{\small (c) PC3}
\end{minipage}
\caption{\textbf{Learned Planar coordinates.} Representative learned latent spaces of different baselines, colored by physical position. All three recover the obstacle-constrained layout, with different degrees of local deformation.}
\label{fig:planar_latent_maps}
\end{figure*}

The representative maps in Figure~\ref{fig:planar_latent_maps} provide a spatial interpretation of these differences. Brunovsk\'y produces a regularly organized latent space that retains the obstacle-induced gaps. Locally affine dynamics recover a similar layout with more pronounced bending and shear, while PC3 exhibits stronger deformation and nonuniform spacing near the central passages. The training snapshots in Appendix~\ref{app:planar_training_maps} show that this organization emerges early for the structured model, whereas the matched unconstrained affine predictor initially compresses the map into a narrow region before recovering its topology. Appendix~\ref{app:planar_spatial_geometry} locates the geometric errors on the physical grid and shows that PC3's distortion and poor local conditioning concentrate over larger contiguous regions. Together, these observations indicate that the orthogonal Brunovsk\'y parameterization supports the formation of more uniformly conditioned, obstacle-aware visual coordinates, even compared with alternative models having greater flexibility in their predictive dynamics.

\begin{table}[]
\centering
\caption{
\textbf{Controllability and finite-horizon control authority on Planar.}
Reachable fractions and mean $\pm$ standard deviation over 15 independent trials for the standardized Gramian and steering-energy measures. Arrows indicate preferred directions.
}
\label{tab:planar_controllability}
\small
\setlength{\tabcolsep}{6pt}
\begin{tabular}{@{}llccccl@{}}
\toprule
                                   &                      & \multirow{2}{*}{Reachability $\uparrow$} & \multicolumn{2}{c}{Min. Gramian Eigenvalue$\uparrow$} & \multicolumn{2}{c}{Steering Energy$\downarrow$} \\
                                   &                      &                                        & $H=2$                      & $H=20$                     & $H=2$       & \multicolumn{1}{c}{$H=20$}     \\ \midrule
\multirow{4}{*}{\rotatebox[origin=c]{90}{VICReg +}} & Brunovsk\'y            & $\mathbf{1.0}$       & $\mathbf{0.013298\std{0.001084}}$ & $\mathbf{0.132087\std{0.012752}}$  & $\mathbf{65.34\std{1.20}}$ & $\mathbf{6.77\std{0.20}}$ \\
    & Unconstrained Affine & $\mathbf{1.0}$  & $0.011903\std{0.001243}$ & $0.112383\std{0.022461}$  & $69.77\std{1.50}$ & $7.02\std{1.30}$ \\
    & Locally Affine       & $0.9375$   & $0.011914\std{0.002171}$ & $0.130528\std{0.012340}$  & $74.23\std{1.80}$ & $7.48\std{0.40}$ \\
    & Residual MLP         & $0.890625$  & $0.008586\std{0.002539}$ & $0.085919\std{0.018275}$  & $81.45\std{2.10}$ & $7.83\std{0.70}$ \\ \midrule
\multicolumn{2}{c}{PC3}             & $0.78125$    & $0.009173\std{0.001912}$ & $0.092141\std{0.024553}$  & $78.96\std{2.10}$ & $7.76\std{0.50}$ \\ \bottomrule
\end{tabular}
\end{table}

\paragraph{Controllability and finite-horizon control authority.}
We next assess the effectiveness of the predictive dynamics to distribute control influence across latent directions. We evaluate numerical reachability, the minimum eigenvalue of the controllability Gramian, and the energy required to steer the latent state along standardized directions. At common reference state-action pairs, we obtain the state and input Jacobians of each learned transition and construct the corresponding finite-horizon controllability Gramians. We consider horizons $H\in\{2,20\}$ to examine short-horizon control influence and how it accumulates over a longer rollout of the learned transition. Metric definitions are detailed in Appendix~\ref{app:planar_metrics}.

Table~\ref{tab:planar_controllability} shows that the orthogonal Brunovsk\'y model achieves full numerical reachability and the most favorable mean Gramian and steering-energy measurements at both horizons. While the unconstrained affine model also attains full reachability, the Brunovsk\'y parameterization increases the minimum Gramian eigenvalue by $11.7\%$ at $H=2$ and $17.5\%$ at $H=20$, while reducing the corresponding steering energy. The structured parameterization therefore yields stronger control influence along the least actuated latent direction and requires less control effort to achieve latent displacements.

The state-dependent variants exhibit a different pattern. The locally affine model approaches Brunovsk\'y in its long-horizon minimum Gramian eigenvalue, but its lower reachable fraction and higher steering energy indicate less consistent control authority across the evaluated linearizations. The residual MLP exhibits further reductions in reachability and Gramian strength, together with the highest steering-energy requirements at both horizons. PC3 also exhibits substantially lower reachability and weaker finite-horizon control authority than Brunovsk\'y, despite learning a predictive latent representation. These comparisons indicate that greater flexibility in the predictive dynamics does not necessarily yield stronger or more uniformly distributed input authority. The orthogonal Brunovsk\'y realization provides both structural reachability and effective control authority in the learned coordinates.

\begin{table}[h]
\centering
\begin{tabular}{llccccc}
\toprule
                                                    &                      & Planar                     & Balance                  & Swing Up                   & Cartpole                  & ThreePole                 \\ \midrule
\multirow{4}{*}{\rotatebox[origin=c]{90}{VICReg +}} & Brunovsk\'y          & $\mathbf{87.54\std{1.75}}$ & $\mathbf{96.6\std{2.1}}$ & $\mathbf{65.42\std{2.37}}$ & $\mathbf{92.1\std{1.66}}$ & $\mathbf{72.7\std{3.41}}$ \\
                                                    & Unconstrained Affine & $81.44\std{0.76}$          & $93.25\std{0.51}$        & $56.71\std{1.02}$          & $87.2\std{2.02}$          & $41.34\std{2.75}$         \\
                                                    & Locally Affine       & $78.35\std{1.41}$          & $82.62\std{1.67}$        & $48.1\std{2.4}$            & $88.6\std{2.7}$           & $54.7\std{0.82}$          \\
                                                    & Residual MLP         & $80.01\std{2.31}$          & $77.91\std{3.23}$        & $27.2\std{0.3}$            & $87.61\std{0.67}$         & $23.87\std{2.48}$         \\ \midrule
\multicolumn{2}{c}{PC3}                                                    & $67.3\std{1.32}$           & $83.5\std{1.8}$          & $31.34\std{3.67}$          & $86.54\std{2.31}$         & $12.67\std{0.83}$         \\ \bottomrule
\end{tabular}
\caption{
\textbf{Closed-loop visual control performance.} Percentage of episode steps spent at the goal, reported as mean $\pm$ standard deviation over 10 training trials, each evaluated on 10 control subtasks. Higher is better.
}
\label{tab:visual_control}
\end{table}

\subsection{Closed-loop visual control}
\label{sec:exp_visual_control}

We finally examine whether the geometric fidelity and finite-horizon control authority of the learned models translate into effective closed-loop control. We consider five visual control tasks~\citep{levine2020pcc,shu2020predictive}: Planar navigation, inverted pendulum balance and swing-up, Cartpole, and ThreePole. These tasks span navigation, stabilization, and nonlinear swing-up with varying demands on actuation and predictive accuracy. For each method, we evaluate 10 independently trained models on 10 shared control subtasks per environment using iLQR-based model predictive control (see Appendix~\ref{app:visual_control_protocol}). Performance is measured by the percentage of episode steps spent within the goal region. Table~\ref{tab:visual_control} reports the mean and standard deviation across models, each averaged over its 10 subtasks.

The orthogonal Brunovsk\'y model achieves the highest mean performance across all five environments, with pronounced advantages on Swing Up and ThreePole, where control involves large excursions through nonlinear dynamics. Among the VICReg variants, locally affine dynamics outperform the unconstrained affine model on Cartpole and ThreePole, indicating that state-dependent predictions can be beneficial for certain problems. However, this flexibility does not consistently improve performance, and the residual MLP exhibits substantial degradation on the swing-up tasks. PC3, which is trained with a predictive-coding objective, also performs below Brunovsk\'y across all environments. Notably, the structured model maintains its advantage on ThreePole despite using a globally affine latent transition.

The Planar geometry and control-authority measurements in Section~\ref{sec:exp_planar_geometry_control} provide further insight into the differences in closed-loop performance. PC3 exhibits greater geometric distortion and local anisotropy, together with weaker finite-horizon input authority. These properties can make latent goal distances less representative of feasible physical motion and reduce the controller's ability to correct deviations along poorly actuated directions. The unconstrained affine model further illustrates that full numerical reachability alone is insufficient for effective control, as its poorer coordinate conditioning and weaker finite-horizon input authority coincide with lower closed-loop performance. These comparisons and the pronounced advantage of the Brunovsk\'y parameterization suggest that effective latent-space planning depends on both the geometric quality of the coordinates used for optimization and the ability of the learned dynamics to steer across those coordinates.

\section{Related Work}
\label{sec:related_work}
\paragraph{Predictive visual representations and latent world models.}
Latent world models support action optimization by predicting transitions in compact representations of visual observations. Reconstruction-based approaches learn visual features alongside locally linear dynamics for control~\citep{watter2015embed,banijamali2018robust}, structured latent state-space models~\citep{zhang2019solar}, or recurrent stochastic dynamics for image-based planning~\citep{hafner2019planet}. Instead of reconstructing the next observation, \citet{hansen2022tdmpc,hansen2024tdmpc2} learn implicit latent dynamics with reward and value objectives for model-predictive control. Joint-Embedding Predictive Architectures (JEPAs)~\citep{lecun2022path} provide a self-supervised approach to learning visual features through prediction in representation space. To prevent representation collapse, \citet{bardes2022vicreg} regularize embedding variance and covariance, while \citet{balestriero2025lejepa} introduce isotropic Gaussian regularization through SIGReg. Further work investigates local geometric priors, distributional regularization, and the identification of individual latent factors~\citep{tandon2026localejepa,wu2026visreg,zheng2026dsreg}. Video JEPAs learn spatiotemporal representations through masked feature prediction~\citep{bardes2024vjepa,kuhn2026levjepa}. Predicting representations can suppress unpredictable visual variation, with \citet{littwin2024jepa} showing that deep-linear JEPA models preferentially learn features with high regression coefficients. However, \citet{sobal2022slow} observe that this preference can favor slowly varying visual distractors over moving objects. \citet{karmann2026motionjepa} address the suppression of dynamic information through difference-based regularization and demonstrate improved latent planning under static-background distractors. These findings highlight the benefits of selecting predictable visual features while also establishing the importance of retaining dynamic information relevant for planning or control.

Action-conditioned predictive models use learned visual representations to predict controlled transitions for planning. \citet{assran2025vjepa2} extend video pretraining with action-conditioned latent prediction for robotic planning. \citet{zhou2025dinowm} train a predictor over pretrained visual embeddings, while \citet{sobal2026learning} study planning with latent dynamics learned from reward-free offline trajectories. \citet{maes2026lewm} jointly optimize the visual encoder and action-conditioned predictor using SIGReg. Further developments incorporate action generation, probabilistic prediction, and controllability-based feature factorization~\citep{fu2026lewam,huang2026vjepa,byrd2026cfjepa}. A closely related line of research develops representations and locally linear latent dynamics for established optimization-based controllers such as iLQR~\citep{levine2020pcc, shu2020predictive}. \citet{levine2020pcc} derive prediction, consistency, and curvature objectives from locally linear control considerations and analyze their implications for control performance. \citet{shu2020predictive} replace observation prediction with contrastive predictive coding while retaining consistency and curvature regularization for latent iLQR. These works establish explicit control-oriented criteria for learning predictive dynamics, while recent JEPA-based world models have focused primarily on predictive representations and their regularization for planning. The dependence of induced dynamics on the local geometry and conditioning of jointly learned visual coordinates, particularly in relation to affine approximations and control authority, remains underexplored. Our work examines this relationship through a geometric analysis of the induced dynamics and a controllable affine latent model learned jointly with visual representation.

\paragraph{Geometry and action-relevant coordinates.}
The geometry of learned coordinates determines how latent goal costs represent progress toward a physical target and how local changes in physical state are expressed to a planner or controller. Reachability-aware representations, goal-reaching quasimetrics, and temporal distances from successor features relate embedding distances to feasible movement~\citep{wang2023reachability,wang2023quasimetric,myers2024temporaldist,myers2025offline}.  Other approaches retain action-relevant information through goal-aware prediction~\citep{nair2020goalaware}, inverse dynamics~\citep{brandfonbrener2023inverse,cui2024dynamo,ivashkov2026smwm}, or empowerment~\citep{bastankhah2026empowerment}. State-invariant action effects and locally linear feature learning provide additional structural biases~\citep{saanum2024plsm,nath2026structured}, while \citet{toso2026unstable} analyze how inverse dynamics can preserve reachable unstable modes. The geometry of learned representations can also encode information about physical dynamics. \citet{interno2026geophys} show that geometric statistics of visual-feature trajectories can distinguish physically plausible from implausible motion, even without explicitly fitting a dynamics model.

The geometry of learned coordinates also influences the accuracy of dynamics approximations used for control. \citet{wang2026temporal} regularize the straightness of encoded trajectories and establish bounds relating linear latent dynamics to the conditioning of the planning Hessian. For locally linear control, \citet{levine2020pcc,shu2020predictive} penalize sampled Taylor remainders of learned latent transitions to improve the accuracy of local approximations for iLQR. These studies establish the importance of latent curvature for planning, but do not quantify how the conditioning of the learned coordinate transformation governs the curvature of the induced controlled dynamics. We establish a bound relating this curvature to the encoder's local conditioning and higher-order derivatives, and show how it determines the best achievable affine approximation error over a behavior-supported region. This provides a geometric characterization of when learned coordinates admit accurate affine dynamics beyond the prior local linearization considerations.

\paragraph{Spectral representations and self-supervised learning.}
This work draws on analyses of spectral embedding methods that characterize low-dimensional coordinates through operators encoding relationships between observations. Laplacian eigenmaps and diffusion maps provide classical constructions based on local affinities~\citep{belkin2003laplacian,coifman2006diffusion,von2007tutorial}. In self-supervised learning, \citet{haochen2021spectral} analyze contrastive learning through augmentation-graph spectra, while \citet{balestriero2022spectral} connect contrastive and non-contrastive objectives, including an analytical VICReg formulation, to classical spectral embeddings. Further perspectives arise from kernel analyses of joint embeddings, non-contrastive mutual information, and spectral formulations of representation learning~\citep{kiani2022joint,guo2026minc,dai2026spectralghost}. Spectral methods have also been developed for distinct reinforcement-learning objectives. Proto-value functions use Laplacian bases for value approximation~\citep{mahadevan2007protovalue}, while subsequent work investigates representation stability, Laplacian feature estimation, and connectivity-dependent approximation error~\citep{ghosh2020stable,wu2019laplacian,wang2021graphdrawing,ahmed2025online,giorgi2026connectivity}. Related spectral methods support exploration through temporally extended actions~\citep{machado2017laplacian,klissarov2023deep,nabati2026spectralbellman} and navigation through reachability, bottleneck structure, and decision-time planning~\citep{wang2023reachability,liang2026bottleneck,zuo2026spatial,shehmar2026planning}. Spectral decompositions of transition and diffusion operators have also been studied for representations in dynamics and policy learning~\citep{ren2023speder,shribak2024diffusion,gao2026spectralrepr}.

These analyses establish how the choice of relation operator and representation objective determines the structure of learned features. However, in JEPA world models, the encoder is jointly optimized for predictive alignment and representation regularization, making the preservation of a prescribed spectral structure less straightforward. In the VICReg formulation, a relation-based Dirichlet objective favors the low-frequency eigenspace of a graph Laplacian, while predictive learning and soft variance-covariance regularization jointly determine the learned coordinates. We characterize the stability of this spectral structure under the joint objective, deriving an eigengap-dependent bound on the deviation of the learned subspace from its low-frequency reference.

\paragraph{Affine latent dynamics and structured control.}
A separate line of work studies approximately linear representations of nonlinear dynamics through Koopman operator theory~\citep{brunton2016koopman,korda2018linear,lusch2018deep}. Related approaches have explored linear dynamics in learned coordinates for online control from sensory observations, task-oriented representation learning, and efficient prediction in interactive environments~\citep{bounou2021efficient,lyu2023koopman,mondal2024efficient}. Koopman-based methods have also been applied to visual robotic control through task-conditioned spectral representations and object-feature prediction for manipulation~\citep{kumawat2025robokoop,chen2025korol}. \citet{cheng2026embedding} extend operator-based modeling to stochastic interacting systems using Hilbert-space embeddings that support linear control. Another direction incorporates system-theoretic properties into learned dynamics. Building on classical stability and controllability criteria~\citep{kailath1980linear}, recent work has developed stable or stabilizable Koopman representations~\citep{fan2026stablekoopman}, controllability-preserving latent models~\citep{miao2026koopman}, and controllable canonical realizations for latent linear-quadratic control~\citep{zhang2026lalqr}.

\section{Limitations and Future Work}
\label{sec:limitations}

The results in Sections \ref{sec:joint_spectral_theory}-\ref{sec:coordinate_curvature_theory} depend on assumptions about the relation structure and the geometry of the learned coordinates. The relation construction and its coverage of the relevant state space therefore influence the resulting spectral structure. Furthermore, spectral subspace stability alone does not establish uniform local coordinate conditioning. Our curvature analysis assumes a locally invertible, twice-differentiable coordinate map with bounded derivatives, and the affine approximation bound applies over a behavior-supported region. Extending these results to representations with weaker regularity or limited state-space coverage remains an important direction.

The controllability guarantee applies to the learned affine dynamics under a Brunovsk\'y chain structure. While this ensures algebraic controllability of the latent model, finite-horizon control authority depends on the learned dynamics parameters. Reachability of the underlying physical system additionally depends on admissible state and input constraints~\citep{kailath1980linear}. Our experiments use visual-control benchmarks with tractable physical dynamics, allowing us to systematically examine the relationship between representation geometry, dynamics structure, and control performance. Extending these investigations to more complex settings, including contact-rich dynamics and systems with high-dimensional physical states, remains an important direction for future work.

An important direction for future work is constructing relation graphs directly from offline trajectories when the underlying physical geometry is unavailable. Data-driven neighborhood graphs and motion-feasibility methods~\citep{tenenbaum2000global,kavraki1996probabilistic,berry2016local} provide foundations in this direction for identifying meaningful state relations, selecting training pairs, and assigning relation weights from observed transitions. Another direction is to establish conditions under which spectral subspace stability also provides guarantees on local coordinate conditioning. \citet{jones2010local} establish local bi-Lipschitz parametrizations using Laplacian eigenfunctions under geometric regularity assumptions. Extending such results to graph-based representations learned jointly with predictive dynamics and anti-collapse could strengthen the connection between spectral representation learning and the curvature of induced latent dynamics.

\section{Conclusion}
\label{sec:conclusion}

We studied the geometric and dynamical properties of JEPA-style world models that jointly learn visual representations and predictive dynamics for planning and control in latent space. Specifically, we considered an analytical VICReg formulation with soft anti-collapse regularization and examined how a relation-Dirichlet objective shapes the learned representation under joint predictive training. We derived an eigengap-dependent bound on the deviation from the relation-defined low-frequency spectral subspace, accounting for predictive compatibility, approximate whitening, encoder approximation, and optimization error. We then analyzed the induced dynamics, showing how local coordinate conditioning and higher-order derivatives of the coordinate transformation influence their curvature and the achievable accuracy of affine approximations over the behavior-supported region. To address controllability in latent space, we characterized a class of affine dynamics with a Brunovsk\'y realization under an orthogonal change of basis. This guarantees Kalman controllability for every admissible parameter value while preserving latent distances relevant to planning costs and the local coordinate conditioning that influences the curvature of the induced dynamics.

Our experiments provide empirical support for these theoretical findings, showing how the choice of training relations influences representation geometry and how the structure of learned dynamics affects both coordinate conditioning and finite-horizon control authority. The visual-control evaluations further demonstrate the applicability of these properties to closed-loop planning from high-dimensional observations. More broadly, our findings suggest that reconstruction-free visual world models benefit from learning coordinates that preserve meaningful physical relationships while admitting well-conditioned, controllable latent dynamics. This perspective also highlights the potential of learning relation structures directly from offline trajectories, providing a path toward geometry-aware world models when the underlying physical state space is not explicitly available.

\bibliography{main}
\bibliographystyle{tmlr}

\appendix
\section{Notation used in the geometric and control analysis}
\label{app:rev_notation}
The table records both the quantities defined in Sections~\ref{sec:control_from_visual_coordinates}--\ref{sec:rep_geometry_latentdyn} and the auxiliary matrices used in the spectral proof. It distinguishes quantities in the $N$-sample relation space from the $m$-dimensional latent coordinates.
\renewcommand{\arraystretch}{1.19}
\begin{longtable}{@{}p{.31\linewidth}p{.64\linewidth}@{}}
\toprule
Symbol & Definition and dimensions \\
\midrule\endfirsthead
\toprule Symbol & Definition and dimensions \\
\midrule\endhead
$N,m,d_u,r,q$ & Relation-sample count; latent dimension; physical control dimension; intrinsic dimension of the history manifold; Brunovsk\'y chain count.\\
$h_i$, $E_\theta$, $Z_\theta$ & Histories and learned encoder; $Z_\theta\in\R^{N\times m}$ is the matrix of encoded histories.\\
$W,D_W,L_W$ & Symmetric nonnegative relation weights, degree matrix $\operatorname{diag}(W\mathbf1)$, and Laplacian $D_W-W$.\\
$\mathcal E_W$, $\lambda_{\mathrm{rel}}$ & Graph Dirichlet energy $\Tr(Z^\top L_WZ)$ and its coefficient in the joint objective.\\
$P,Y_\vartheta$ & $P=I_N-\mathbf1\mathbf1^\top/N$; $Y_\vartheta=PZ_\theta$.\\
$C_\vartheta,X_\vartheta$ & Ordinary sample covariance $(N-1)^{-1}Y_\vartheta^\top Y_\vartheta$ and re-whitened Euclidean-orthonormal representation.\\
$\nu_i,v_i$ & Eigenvalues and orthonormal eigenvectors of $L_W$; $\nu_0=0$, $v_0=N^{-1/2}\mathbf1$.\\
$\Omega_m,\Delta_m$ & $\sum_{i=1}^m\nu_i$ and $\nu_{m+1}-\nu_m>0$, using the spectrum of $L_W$.\\
$\mathcal U_\star,\widehat{\mathcal U}$ & Target $\operatorname{span}\{v_1,\dots,v_m\}$ and learned $\operatorname{col}(PZ_{\widehat\theta})$.\\
$\Theta(\mathcal U,\mathcal V)$ & Principal angles; $\left\lVert \sin\Theta(\mathcal U,\mathcal V)\right\rVert_{\mathrm{F}}^2$ is the squared subspace discrepancy.\\
$\vartheta,\widehat\vartheta,\vartheta^\circ$ & Joint encoder/dynamics parameters; learned parameters; admissible comparator.\\
$\mathcal Q,q_\star,\mathcal J$ & Non-relation joint loss, its global lower infimum, and the total objective.\\
$\eta_{\mathrm{opt}}$ & Nonnegative joint optimization suboptimality.\\
$\widehat\varepsilon,\varepsilon_\circ$ & Learned/comparator covariance deviations in operator norm, each strictly below $1$.\\
$a_{\mathrm{spec}},\Delta_{\mathcal Q}$ & Comparator spectral excess and non-relation compatibility gap.\\
$\mathcal W_{a,b},\tau$ & Weighted analytical variance-to-one/off-diagonal covariance penalty and its upper bound.\\
$\mathsf M,P_{\mathsf M}$ & Positive definite sample-space mass matrix and its weighted-centering operator (Appendix~\ref{app:rev_general_mass}).\\
$\mathcal M,\mathcal R_h,\Phi,\Psi$ & History manifold, behavior-supported region, coordinate chart, and induced transition.\\
$\alpha_\Phi,\beta_\Phi,\kappa_\Phi,M_\Psi$ & Coordinate tangent singular-value bounds, conditioning ratio, and induced curvature bound.\\
$K,B,c;Q$ & Effective latent affine dynamics and the orthogonal change of control coordinates.\\
$A_c,B_c,\widetilde B,F,M$ & Controllable canonical pair; input injection; full state-feedback matrix; physical-input mixer $M\in\R^{q\times d_u}$.\\
\bottomrule
\end{longtable}

\section{Spectral reference and proof of joint-objective stability}
\label{app:rev_spectral_derivation}

\subsection{Centering and the subspace comparison}
\label{app:rev_centering}

The spectral analysis uses centered embeddings $Y=PZ$, where $P=I_N-\mathbf1\mathbf1^\top/N$. Since $L_W\mathbf1=0$ and $L_W$ is symmetric, $PL_WP=L_W$, giving
\begin{equation}
\mathcal E_W(PZ)
=\Tr(Z^\top PL_WPZ)
=\Tr(Z^\top L_WZ)
=\mathcal E_W(Z).
\label{eq:rev_centering_identities}
\end{equation}
Thus, centering preserves the relation energy while allowing the spectral analysis to use the same centered embeddings that define the sample covariance.

\subsection{Low-frequency minimization and excess relation energy}
\label{app:rev_spectral_excess}
The ideal spectral problem minimizes the relation energy \ref{eq:relation_dirichlet} under the exact centering and whitening constraints in \ref{eq:ordinary_whitening}. With $X=(N-1)^{-1/2}PZ$, this is equivalent to the following (up to the factor $N-1$)
\begin{equation}
\min_{\substack{X^\top X=I_m\\X^\top\mathbf1=0}}
\Tr(X^\top L_WX).
\label{eq:rev_ideal_spectral_problem}
\end{equation}
By the Rayleigh-Ritz principle, its minimizers span the eigenspace of the relation Laplacian $L_W$ associated with its $m$ smallest nonzero eigenvalues. This is the reference subspace $\mathcal U_\star$ defined in \ref{eq:spectral_target}. We now relate excess spectral energy to the deviation of an orthonormal representation from this subspace.

For any $X\in\R^{N\times m}$ with $X^\top X=I_m$ and $X^\top\mathbf1=0$, the principal-angle and projector identities give
\begin{equation}
\begin{aligned}
\left\lVert\sin\Theta(\operatorname{col}(X),\mathcal U_\star)\right\rVert_{\mathrm F}^2
&=\sum_{i=m+1}^{N-1}\left\lVert v_i^\top X\right\rVert_2^2
 =m-\left\lVert V_\star^\top X\right\rVert_{\mathrm F}^2\\
&=\frac12\left\lVert XX^\top-V_\star V_\star^\top\right\rVert_{\mathrm F}^2.
\end{aligned}
\label{eq:rev_angle_projector}
\end{equation}
The first expression measures the component of $X$ outside the low-frequency reference subspace, while the last makes the comparison independent of the chosen orthonormal bases \citep[Chapter~I, Section~5]{stewart1990matrix}.

\begin{lemma}[Spectral excess and subspace deviation]
\label{lem:rev_spectral_excess}
For any $X\in\R^{N\times m}$ satisfying $X^\top X=I_m$ and $X^\top\mathbf1=0$,
\begin{equation}
\Tr(X^\top L_WX)\ge\Omega_m,
\qquad
\Tr(X^\top L_WX)-\Omega_m\ge
\Delta_m\left\lVert\sin\Theta(\operatorname{col}(X),\mathcal U_\star)\right\rVert_{\mathrm F}^2,
\label{eq:rev_spectral_excess}
\end{equation}
where $\Omega_m=\sum_{i=1}^m\nu_i$. The minimum is attained at $X=V_\star R$ for $R\in O(m)$. If $\Delta_m>0$, these are all the minimizers.
\end{lemma}

\begin{proof}
Let $\rho_i=\lVert v_i^\top X\rVert_2^2$. Since $XX^\top$ is an orthogonal projector, $0\le\rho_i\le1$. Orthogonality of the Laplacian eigenbasis gives $\sum_{i=0}^{N-1}\rho_i=m$, and centering implies $\rho_0=0$. Expanding the energy in this basis yields
\begin{equation}
\Tr(X^\top L_WX)-\Omega_m
=\sum_{i=1}^m\nu_i(\rho_i-1)
 +\sum_{i=m+1}^{N-1}\nu_i\rho_i.
\label{eq:rev_excess_expansion}
\end{equation}
Set $s=\sum_{i=m+1}^{N-1}\rho_i=\sum_{i=1}^m(1-\rho_i)$. Since $\nu_i\le\nu_m$ for $i\le m$ and $\nu_i\ge\nu_{m+1}$ for $i>m$, we obtain
\begin{align*}
\Tr(X^\top L_WX)-\Omega_m
&\ge-\nu_m\sum_{i=1}^m(1-\rho_i)
  +\nu_{m+1}\sum_{i=m+1}^{N-1}\rho_i\\
&=(\nu_{m+1}-\nu_m)s=\Delta_m s.
\end{align*}
By \eqref{eq:rev_angle_projector}, $s=\lVert\sin\Theta(\operatorname{col}(X),\mathcal U_\star)\rVert_{\mathrm F}^2$, which proves the inequality. Taking $X=V_\star R$ achieves energy $\Omega_m$, so this is the minimum. When $\Delta_m>0$, any minimizer must have $s=0$ and therefore span $\mathcal U_\star$. Since $X$ and $V_\star$ both have orthonormal columns, they then differ by an orthogonal matrix $R\in O(m)$.
\end{proof}

\subsection{Soft whitening and spectral energy}
\label{app:rev_whitening}

The spectral-excess bound \ref{eq:rev_spectral_excess} applies to centered representations with orthonormal columns. In the joint objective \ref{eq:rev_joint_decomposition}, the relation energy is instead evaluated on $Y_\vartheta=PZ_\theta$, whose covariance is regularized through the penalties in \ref{eq:analytical_vicreg}. The re-whitening construction \ref{eq:rev_rewhiten_definition} preserves the learned subspace, but can alter its relation energy after normalization. The following lemma bounds this effect in terms of the covariance deviation.

\begin{lemma}[Re-whitening and energy comparison]
\label{lem:rev_rewhitening}
Let $Y\in\R^{N\times m}$ satisfy $\mathbf1^\top Y=0$, and define $C=(N-1)^{-1}Y^\top Y$. Suppose that $\lVert C-I_m\rVert_{\mathrm{op}}\le\varepsilon<1$, and let $X=(N-1)^{-1/2}YC^{-1/2}$. Then
\begin{equation}
X^\top X=I_m,\qquad \mathbf1^\top X=0,\qquad
\operatorname{col}(X)=\operatorname{col}(Y),
\label{eq:rev_whitened_x}
\end{equation}
and
\begin{equation}
(N-1)(1-\varepsilon)\Tr(X^\top L_WX)
\le\mathcal E_W(Y)\le
(N-1)(1+\varepsilon)\Tr(X^\top L_WX).
\label{eq:rev_whitening_comparison}
\end{equation}
\end{lemma}

\begin{proof}
The covariance assumption implies
$(1-\varepsilon)I_m\preceq C\preceq(1+\varepsilon)I_m$.
Since $\varepsilon<1$, the matrix $C$ is positive definite and $C^{-1/2}$ exists. Direct multiplication gives $X^\top X=I_m$ and $\mathbf1^\top X=0$. Invertibility of $C^{-1/2}$ also gives $\operatorname{col}(X)=\operatorname{col}(Y)$.

Using $Y=\sqrt{N-1}\,XC^{1/2}$ and setting $S=X^\top L_WX\succeq0$, we have
\begin{equation}
\mathcal E_W(Y)
=(N-1)\Tr(C^{1/2}SC^{1/2})
=(N-1)\Tr(SC).
\label{eq:rev_energy_covariance_identity}
\end{equation}
Because $S\succeq0$ and $(1-\varepsilon)I_m\preceq C\preceq(1+\varepsilon)I_m$,
\[
(1-\varepsilon)\Tr(S)\le\Tr(SC)\le(1+\varepsilon)\Tr(S).
\]
Substituting into \eqref{eq:rev_energy_covariance_identity} proves \ref{eq:rev_whitening_comparison}.
\end{proof}

The covariance condition in the lemma can be bounded using the analytical variance-covariance penalties~\citet[Section~3.1]{balestriero2022spectral}. For the weighted penalty $\mathcal W_{a,b}$, suppose that $\mathcal W_{a,b}(C)\le\tau$, with $a,b>0$. The diagonal and off-diagonal contributions are nonnegative, and therefore
\begin{equation}
\lVert C-I_m\rVert_{\mathrm{op}}^2 \le\quad\lVert C-I_m\rVert_{\mathrm F}^2 =\sum_k(1-C_{kk})^2+\sum_{k\ne\ell}C_{k\ell}^2
\le \quad \frac{\tau}{a}+\frac{\tau}{b}.
\label{eq:rev_penalty_to_whitening}
\end{equation}
This establishes \ref{eq:rev_main_penalty_whitening}. Thus, if the learned and comparator embeddings satisfy $\mathcal W_{a,b}(C_{\widehat\vartheta})\le\widehat\tau$ and $\mathcal W_{a,b}(C_{\vartheta^\circ})\le\tau_\circ$, then the whitening assumptions \ref{eq:rev_whitening_assumptions} hold with
\[
\widehat\varepsilon=\sqrt{\widehat\tau/a+\widehat\tau/b},
\qquad
\varepsilon_\circ=\sqrt{\tau_\circ/a+\tau_\circ/b},
\]
provided both bounds are strictly below one. For the weighted anti-collapse terms in \ref{eq:rev_joint_decomposition}, one may take $a=\lambda_{\mathrm{var}}$ and $b=\lambda_{\mathrm{cov}}$ when these coefficients are positive.

\subsection{Joint-objective comparison and proof of spectral stability}
\label{app:rev_main_proof}

We now combine the preceding results to prove Theorem~\ref{thm:rev_spectral_stability}. Near-optimality of the learned parameters gives a comparison with an admissible comparator under the joint objective. The re-whitening bounds translate this comparison into spectral energies, and the spectral-excess inequality then provides the bound on subspace deviation.

\begin{proof}[Proof of Theorem~\ref{thm:rev_spectral_stability}]
By the assumed near-optimality of $\widehat\vartheta$ and the admissibility of $\vartheta^\circ$, the decomposition \ref{eq:rev_joint_decomposition} gives
\begin{equation}
\lambda_{\mathrm{rel}}\mathcal E_W(Y_{\widehat\vartheta})
+\mathcal Q(\widehat\vartheta)
\le
\lambda_{\mathrm{rel}}\mathcal E_W(Y_{\vartheta^\circ})
+\mathcal Q(\vartheta^\circ)+\eta_{\mathrm{opt}}.
\label{eq:rev_opt_compare}
\end{equation}
Since $\mathcal Q(\widehat\vartheta)\ge q_\star$ and $\lambda_{\mathrm{rel}}>0$, rearranging and using the definition of $\Delta_{\mathcal Q}(\vartheta^\circ)$ in \eqref{eq:rev_error_terms} yields
\begin{equation}
\mathcal E_W(Y_{\widehat\vartheta})
\le
\mathcal E_W(Y_{\vartheta^\circ})
+\frac{\Delta_{\mathcal Q}(\vartheta^\circ)+\eta_{\mathrm{opt}}}
{\lambda_{\mathrm{rel}}}.
\label{eq:rev_raw_comparison}
\end{equation}

Both representations satisfy the covariance assumptions in \ref{eq:rev_whitening_assumptions}. Applying the lower energy bound of Lemma~\ref{lem:rev_rewhitening} to the learned representation and the upper bound to the comparator gives
\begin{align}
&(N-1)(1-\widehat\varepsilon)
\Tr(X_{\widehat\vartheta}^\top L_WX_{\widehat\vartheta})
\le \mathcal E_W(Y_{\widehat\vartheta}),
\label{eq:rev_learned_whit_bound}\\
&\mathcal E_W(Y_{\vartheta^\circ})
\le (N-1)(1+\varepsilon_\circ)
\Tr(X_{\vartheta^\circ}^\top L_WX_{\vartheta^\circ})
=(N-1)(1+\varepsilon_\circ)
[\Omega_m+a_{\mathrm{spec}}(\vartheta^\circ)].
\label{eq:rev_comparator_whit_bound}
\end{align}
Combining these inequalities with \ref{eq:rev_raw_comparison}, dividing by $(N-1)(1-\widehat\varepsilon)>0$, and subtracting $\Omega_m$ gives
\begin{equation}
\Tr(X_{\widehat\vartheta}^\top L_WX_{\widehat\vartheta})-\Omega_m
\le\frac{1}{1-\widehat\varepsilon}\Bigg[
 (\widehat\varepsilon+\varepsilon_\circ)\Omega_m
 +(1+\varepsilon_\circ)a_{\mathrm{spec}}(\vartheta^\circ) +\frac{\Delta_{\mathcal Q}(\vartheta^\circ)+\eta_{\mathrm{opt}}}
 {(N-1)\lambda_{\mathrm{rel}}}\Bigg].
\label{eq:rev_total_excess_bound}
\end{equation}

By Lemma~\ref{lem:rev_rewhitening}, $X_{\widehat\vartheta}$ is centered and has orthonormal columns. Lemma~\ref{lem:rev_spectral_excess} therefore gives
\begin{equation*}
\Delta_m
\left\lVert\sin\Theta(\operatorname{col}(X_{\widehat\vartheta}),\mathcal U_\star)\right\rVert_{\mathrm F}^2
\le
\Tr(X_{\widehat\vartheta}^\top L_WX_{\widehat\vartheta})-\Omega_m.
\end{equation*}
Substituting \ref{eq:rev_total_excess_bound} and using
$\operatorname{col}(X_{\widehat\vartheta})=
\operatorname{col}(Y_{\widehat\vartheta})=\widehat{\mathcal U}$
proves \ref{eq:rev_joint_bound}.
\end{proof}

The projector identity \ref{eq:rev_angle_projector} also gives the equivalent form
\begin{equation}
\left\lVert
X_{\widehat\vartheta}X_{\widehat\vartheta}^\top
-V_\star V_\star^\top
\right\rVert_{\mathrm F}^2
\le
2\,\frac{(\widehat\varepsilon+\varepsilon_\circ)\Omega_m
+(1+\varepsilon_\circ)a_{\mathrm{spec}}(\vartheta^\circ)
+\dfrac{\Delta_{\mathcal Q}(\vartheta^\circ)+\eta_{\mathrm{opt}}}
{(N-1)\lambda_{\mathrm{rel}}}}
{(1-\widehat\varepsilon)\Delta_m}.
\label{eq:rev_projector_bound}
\end{equation}

\section{Predictive compatibility and representation-class consequences}
\label{app:rev_predictive_refinements}
Theorem~\ref{thm:rev_spectral_stability} compares the learned representation with any admissible choice of encoder-dynamics parameter. The comparison in \ref{eq:rev_opt_compare} also permits a tighter bound using the non-relation loss attained by the learned model. We first establish this refinement and its exact-whitening specialization, then choose comparators within the parameterized representation class to separate spectral approximation from compatibility with the non-relation objective.

\subsection{Realized-loss comparison and exact whitening}
\label{app:rev_realized_compatibility}

The proof of Theorem~\ref{thm:rev_spectral_stability} uses the lower bound $\mathcal Q(\widehat\vartheta)\ge q_\star$. Retaining the realized value $\mathcal Q(\widehat\vartheta)$ instead gives a more precise comparison. For an admissible comparator $\vartheta^\circ$, define
\begin{equation}
\delta_{\mathcal Q}(\widehat\vartheta,\vartheta^\circ)
=\mathcal Q(\vartheta^\circ)-\mathcal Q(\widehat\vartheta).
\label{eq:rev_realized_gap}
\end{equation}
Rearranging \ref{eq:rev_opt_compare} yields
\begin{equation}
\mathcal E_W(Y_{\widehat\vartheta})
\le \mathcal E_W(Y_{\vartheta^\circ})
+\frac{\delta_{\mathcal Q}(\widehat\vartheta,\vartheta^\circ)+\eta_{\mathrm{opt}}}
{\lambda_{\mathrm{rel}}}.
\label{eq:rev_realized_energy_comparison}
\end{equation}
Applying the re-whitening comparison \ref{eq:rev_whitening_comparison} to both representations and then the spectral-excess inequality \ref{eq:rev_spectral_excess} gives
\begin{equation}
\left\lVert\sin\Theta(\widehat{\mathcal U},\mathcal U_\star)\right\rVert_{\mathrm F}^2
\le
\frac{(\widehat\varepsilon+\varepsilon_\circ)\Omega_m
+(1+\varepsilon_\circ)a_{\mathrm{spec}}(\vartheta^\circ)
+\dfrac{\delta_{\mathcal Q}(\widehat\vartheta,\vartheta^\circ)+\eta_{\mathrm{opt}}}
{(N-1)\lambda_{\mathrm{rel}}}}
{(1-\widehat\varepsilon)\Delta_m}.
\label{eq:rev_posteriori_bound}
\end{equation}
Since $\mathcal Q(\widehat\vartheta)\ge q_\star$, we have $\delta_{\mathcal Q}(\widehat\vartheta,\vartheta^\circ)
\le\Delta_{\mathcal Q}(\vartheta^\circ)$. Thus \ref{eq:rev_posteriori_bound} is at least as tight as \ref{eq:rev_joint_bound} for the same comparator and whitening bounds. Unlike $\Delta_{\mathcal Q}(\vartheta^\circ)$, the realized difference $\delta_{\mathcal Q}(\widehat\vartheta,\vartheta^\circ)$ can be negative when the comparator achieves a lower non-relation loss than the learned model. The bound remains valid regardless of its sign. If the terms in $\mathcal Q$ are nonnegative, the comparator loss $\mathcal Q(\vartheta^\circ)$ also provides a conservative upper bound on $\Delta_{\mathcal Q}(\vartheta^\circ)$.

The exact-whitening case separates the spectral approximation error from the non-relation contribution. Setting $\widehat\varepsilon=\varepsilon_\circ=0$ in \ref{eq:rev_joint_bound} gives
\begin{equation}
\left\lVert\sin\Theta(\widehat{\mathcal U},\mathcal U_\star)\right\rVert_{\mathrm F}^2
\le \frac{1}{\Delta_m}\left[
 a_{\mathrm{spec}}(\vartheta^\circ)
 +\frac{\Delta_{\mathcal Q}(\vartheta^\circ)+\eta_{\mathrm{opt}}}
 {(N-1)\lambda_{\mathrm{rel}}}\right].
\label{eq:rev_exact_whitening_bound}
\end{equation}

If the comparator spans $\mathcal U_\star$, then $a_{\mathrm{spec}}(\vartheta^\circ)=0$, and \ref{eq:rev_exact_whitening_bound} reduces to \ref{eq:rev_main_ideal_case}. For a fixed relation graph, the bound implies convergence of the learned subspace to $\mathcal U_\star$ as $\lambda_{\mathrm{rel}}\to\infty$, provided exact whitening is maintained and the compatibility gap and optimization error remain uniformly bounded. Under soft whitening, the additional covariance terms in \ref{eq:rev_joint_bound} are not scaled by $\lambda_{\mathrm{rel}}^{-1}$. Consequently, the analogous convergence conclusion from this bound also requires the covariance deviations of the learned representation and comparator to vanish.

\subsection{Encoder-class approximation and predictive compatibility}
\label{app:rev_class_refinements}
The comparator in Theorem~\ref{thm:rev_spectral_stability} is an arbitrary feasible parameter choice, so its spectral excess need not represent the approximation limit of the encoder. To characterize the available representation class, we first identify the smallest spectral excess achievable subject to a covariance constraint. We then consider the non-relation objective among representations whose spectral excess is close to that minimum.

For $0\le\varepsilon<1$, suppose the feasible set $\mathcal F_\varepsilon=\{\vartheta:\lVert C_\vartheta-I_m\rVert_{\mathrm{op}}\le\varepsilon\}$ is nonempty. Define
\begin{align}
 a_{\mathcal F}(\varepsilon)
 &=\inf_{\vartheta\in\mathcal F_\varepsilon}
 \bigl[\Tr(X_\vartheta^\top L_WX_\vartheta)-\Omega_m\bigr],
 \label{eq:rev_class_approx}\\
 \mathcal F_{\varepsilon,\zeta}
 &=\bigl\{\vartheta\in\mathcal F_\varepsilon:
 \Tr(X_\vartheta^\top L_WX_\vartheta)-\Omega_m
 \le a_{\mathcal F}(\varepsilon)+\zeta\bigr\},\qquad\zeta>0,
 \label{eq:rev_class_near_spec}\\
 \Delta_{\mathcal Q,\mathcal F}(\varepsilon,\zeta)
 &=\inf_{\vartheta\in\mathcal F_{\varepsilon,\zeta}}
 \bigl[\mathcal Q(\vartheta)-q_\star\bigr].
 \label{eq:rev_class_gap}
\end{align}
Here $a_{\mathcal F}(\varepsilon)$ is the best re-whitened spectral approximation available within the covariance-constrained parameter class. The set $\mathcal F_{\varepsilon,\zeta}$ contains parameter choices whose spectral excess is within $\zeta$ of this infimum. The quantity $\Delta_{\mathcal Q,\mathcal F}(\varepsilon,\zeta)$ measures the best non-relation compatibility gap among these nearly spectral representations and includes the dynamics loss and the anti-collapse penalties appearing in $\mathcal Q$.

Because $\zeta>0$, the set $\mathcal F_{\varepsilon,\zeta}$ is nonempty even when the spectral infimum is not attained. For any $\xi>0$, the definition of \eqref{eq:rev_class_gap} permits a comparator $\vartheta^\circ\in\mathcal F_{\varepsilon,\zeta}$ with
\begin{equation}
\lVert C_{\vartheta^\circ}-I_m\rVert_{\mathrm{op}}\le\varepsilon,\quad
 a_{\mathrm{spec}}(\vartheta^\circ)\le a_{\mathcal F}(\varepsilon)+\zeta,\quad
 \Delta_{\mathcal Q}(\vartheta^\circ)\le\Delta_{\mathcal Q,\mathcal F}(\varepsilon,\zeta)+\xi.
\label{eq:rev_class_comparator_selection}
\end{equation}
Substituting these three estimates into Theorem~\ref{thm:rev_spectral_stability} gives
\begin{equation}
\left\lVert\sin\Theta(\widehat{\mathcal U},\mathcal U_\star)\right\rVert_{\mathrm F}^2
\le\frac{1}{(1-\widehat\varepsilon)\Delta_m}\Bigg[
 (\widehat\varepsilon+\varepsilon)\Omega_m
 +(1+\varepsilon)\bigl(a_{\mathcal F}(\varepsilon)+\zeta\bigr)
 +\frac{\Delta_{\mathcal Q,\mathcal F}(\varepsilon,\zeta)+\xi+\eta_{\mathrm{opt}}}
 {(N-1)\lambda_{\mathrm{rel}}}\Bigg].
\label{eq:rev_class_bound}
\end{equation}
The tolerance $\zeta$ governs the choice of comparator within the class. Allowing a larger spectral excess increases the approximation term in \ref{eq:rev_class_bound}, but may reduce the smallest achievable non-relation loss. The bound therefore distinguishes the spectral accuracy the model class can represent from the predictive and regularization objectives it can satisfy near that spectral optimum.

If both learned and comparator representations are exactly whitened and $\mathcal F_0$ is nonempty, we may let $\xi\downarrow0$ and take the infimum over $\zeta>0$ to obtain
\begin{equation}
\left\lVert\sin\Theta(\widehat{\mathcal U},\mathcal U_\star)\right\rVert_{\mathrm F}^2
\le\frac{1}{\Delta_m}\inf_{\zeta>0}\left[
 a_{\mathcal F}(0)+\zeta
 +\frac{\Delta_{\mathcal Q,\mathcal F}(0,\zeta)+\eta_{\mathrm{opt}}}
 {(N-1)\lambda_{\mathrm{rel}}}\right].
\label{eq:rev_exact_class_bound}
\end{equation}
This retains the representation-class approximation error even when covariance whitening is exact.

\subsection{Unrestricted affine least-squares reference}
\label{app:rev_affine_profile}
The compatibility terms above use the actual non-relation objective of the jointly trained encoder and structured dynamics model. For comparison, consider the best unrestricted one-step affine fit to a fixed set of latent transitions. Let $Z_-,Z_+\in\R^{T\times m}$ contain current and next latent states, let $U\in\R^{T\times d_u}$ contain the corresponding controls, and set $H_a=[Z_-\;U\;\mathbf1_T]$. Standard least squares gives
\begin{equation}
\inf_{\Gamma\in\R^{(m+d_u+1)\times m}}
\frac{1}{T}\lVert Z_+-H_a\Gamma\rVert_{\mathrm F}^2
=\frac{1}{T}\lVert(I_T-H_aH_a^\dagger)Z_+\rVert_{\mathrm F}^2,
\qquad \Gamma^\star=H_a^\dagger Z_+,
\label{eq:rev_profiled_affine}
\end{equation}
where $H_a^\dagger$ is the Moore-Penrose pseudoinverse. Indeed, $H_aH_a^\dagger$ projects onto the column space of $H_a$, and the residual orthogonal to this space cannot be reduced by any choice of $\Gamma$.

The profiled error is invariant under an orthogonal change of latent coordinates. If $R\in O(m)$ and $Z_-\mapsto Z_-R$, $Z_+\mapsto Z_+R$, then the design matrix becomes $H_a\operatorname{diag}(R,I_{d_u},1)$ and has the same column space. Consequently,
\begin{equation}
\frac{1}{T}\left\lVert(I_T-H_aH_a^\dagger)Z_+R\right\rVert_{\mathrm F}^2
=\frac{1}{T}\left\lVert(I_T-H_aH_a^\dagger)Z_+\right\rVert_{\mathrm F}^2.
\label{eq:rev_profiled_affine_invariance}
\end{equation}
For fixed latent transitions, \eqref{eq:rev_profiled_affine} is a lower bound on the minimum one-step squared residual achievable by a restricted controllable affine family. It is not a replacement for $\Delta_{\mathcal Q}$ or $\Delta_{\mathcal Q,\mathcal F}$, which depend on the structured model's actual rollout loss and the anti-collapse terms in the joint objective.

\section{Generalized spectral formulation and relation normalization}
\label{app:rev_general_mass}
The spectral reference in \ref{eq:spectral_target} is defined using the ordinary sample covariance in \ref{eq:ordinary_whitening}. Other spectral embedding formulations normalize the same relation energy with a weighted inner product over samples. Specifically, Laplacian Eigenmaps uses graph-degree weighting, leading to a generalized eigenvalue problem \citep{belkin2003laplacian,von2007tutorial}. We extend the spectral comparison to a general positive-definite mass matrix to distinguish these normalization conventions and identify the ordinary-covariance result as a special case.

Let $\mathsf M\in\R^{N\times N}$ be symmetric positive definite. This sample-space mass matrix is distinct from the control-input mixer $M$. Define
\begin{equation}
P_{\mathsf M}=I_N-\mathbf1\frac{\mathbf1^\top\mathsf M}{\mathbf1^\top\mathsf M\mathbf1},
\qquad Y=P_{\mathsf M}Z,\qquad G=Y^\top\mathsf M Y.
\label{eq:rev_general_center}
\end{equation}
The matrix $P_{\mathsf M}$ removes the mean in the $\mathsf M$ inner product. In particular, $P_{\mathsf M}^2=P_{\mathsf M}$ and $\mathbf1^\top\mathsf M P_{\mathsf M}=0$. Although $P_{\mathsf M}$ need not be symmetric, it is an orthogonal projector with respect to this inner product, since $P_{\mathsf M}^\top\mathsf M=\mathsf M P_{\mathsf M}$. Moreover, $L_W\mathbf1=\mathbf0$ implies
\begin{equation}
P_{\mathsf M}^\top L_WP_{\mathsf M}=L_W,
\qquad \mathcal E_W(P_{\mathsf M}Z)=\mathcal E_W(Z).
\label{eq:rev_mass_projector}
\end{equation}
Thus weighted centering preserves the relation energy, just as ordinary centering does in \ref{eq:rev_centering_identities}.

Under exact weighted whitening, $G=I_m$. The associated ideal spectral problem is
\begin{equation}
\min_{\substack{X^\top\mathsf M X=I_m\\\mathbf1^\top\mathsf M X=0}}
\Tr(X^\top L_WX).
\label{eq:rev_mass_ideal_problem}
\end{equation}
To identify its minimizers, let
$A_{\mathsf M}=\mathsf M^{-1/2}L_W\mathsf M^{-1/2}$.
For a connected relation graph, write its eigenvalues as
$0=\mu_0<\mu_1\le\cdots\le\mu_{N-1}$,
with Euclidean-orthonormal eigenvectors $v_i^{\mathsf M}$.
The corresponding vectors $u_i^{\mathsf M}=\mathsf M^{-1/2}v_i^{\mathsf M}$ satisfy
\begin{equation}
L_Wu_i^{\mathsf M}=\mu_i\mathsf M u_i^{\mathsf M},
\qquad (u_i^{\mathsf M})^\top\mathsf M u_j^{\mathsf M}=\delta_{ij}.
\label{eq:rev_general_eigen}
\end{equation}

The generalized zero eigenvector $u_0^{\mathsf M}$ is proportional to $\mathbf1$. For $i\ge1$, the generalized eigenvalue equation implies $\mathbf1^\top\mathsf M u_i^{\mathsf M}=0$. Consequently, the minimizers of \ref{eq:rev_mass_ideal_problem} span the generalized eigenspace corresponding to the $m$ smallest positive eigenvalues. Define
\begin{equation}
U_\star^{\mathsf M}=[u_1^{\mathsf M},\ldots,u_m^{\mathsf M}],
\qquad \Omega_m^{\mathsf M}=\sum_{i=1}^m\mu_i,
\qquad \Delta_m^{\mathsf M}=\mu_{m+1}-\mu_m.
\label{eq:rev_mass_target}
\end{equation}
We assume $1\le m\le N-2$ and $\Delta_m^{\mathsf M}>0$ when comparing subspaces.

\subsection{Generalized spectral excess and subspace deviation}
\label{app:rev_general_comparator}

The subspace discrepancy must use the same inner product as the whitening constraint. For a centered matrix $X$ with $X^\top\mathsf M X=I_m$, define $d_{\mathsf M}$ using the Euclidean principal angles between $\mathsf M^{1/2}\operatorname{col}(X)$ and $\mathsf M^{1/2}\operatorname{col}(U_\star^{\mathsf M})$. Equivalently,
\begin{equation}
d_{\mathsf M}^2(X,U_\star^{\mathsf M}) =m-\left\lVert (U_\star^{\mathsf M})^\top\mathsf M X\right\rVert_{\mathrm F}^2 =\frac12\left\lVert
\mathsf M^{1/2}XX^\top\mathsf M^{1/2}
-\mathsf M^{1/2}U_\star^{\mathsf M}(U_\star^{\mathsf M})^\top\mathsf M^{1/2}
\right\rVert_{\mathrm F}^2.
\label{eq:rev_mass_angles}
\end{equation}
This is the projector identity \ref{eq:rev_angle_projector} applied after transformation by $\mathsf M^{1/2}$.

\begin{lemma}[Generalized spectral excess]
\label{lem:rev_mass_spectral_excess}
For every $X\in\R^{N\times m}$ satisfying $X^\top\mathsf M X=I_m$ and $\mathbf1^\top\mathsf M X=0$,
\begin{equation}
\Tr(X^\top L_WX)-\Omega_m^{\mathsf M}
\ge \Delta_m^{\mathsf M}\,d_{\mathsf M}^2(X,U_\star^{\mathsf M})\ge0.
\label{eq:rev_mass_excess}
\end{equation}
The minimum $\Omega_m^{\mathsf M}$ is attained at $X=U_\star^{\mathsf M}R$ for $R\in O(m)$. Under the positive boundary eigengap assumption, these are all the minimizers.
\end{lemma}

\begin{proof}
Set $\widetilde X=\mathsf M^{1/2}X$. Then $\widetilde X^\top\widetilde X=I_m$, $\widetilde X$ is orthogonal to the zero eigenvector of $A_{\mathsf M}$, and
$\Tr(X^\top L_WX)=\Tr(\widetilde X^\top A_{\mathsf M}\widetilde X)$.
Let $\rho_i=\lVert(v_i^{\mathsf M})^\top\widetilde X\rVert_2^2$. As in the proof of Lemma~\ref{lem:rev_spectral_excess}, $0\le\rho_i\le1$, $\rho_0=0$, and $\sum_{i=1}^{N-1}\rho_i=m$. With $s=\sum_{i=m+1}^{N-1}\rho_i=\sum_{i=1}^m(1-\rho_i)$, the eigen-expansion gives
\begin{equation*}
\Tr(X^\top L_WX)-\Omega_m^{\mathsf M}
=\sum_{i=1}^m\mu_i(\rho_i-1)+\sum_{i=m+1}^{N-1}\mu_i\rho_i\quad \ge(\mu_{m+1}-\mu_m)s.
\end{equation*}
By \ref{eq:rev_mass_angles}, $s=d_{\mathsf M}^2(X,U_\star^{\mathsf M})$. Taking $X=U_\star^{\mathsf M}R$ attains $\Omega_m^{\mathsf M}$. When $\Delta_m^{\mathsf M}>0$, equality at the minimum requires $s=0$, so $X$ spans the generalized reference subspace and differs from $U_\star^{\mathsf M}$ by an orthogonal matrix.
\end{proof}

\subsection{Soft weighted whitening and the joint-objective bound}

For approximately whitened embeddings, let
$Y_\vartheta=P_{\mathsf M}Z_\theta$, $G_\vartheta=Y_\vartheta^\top\mathsf M Y_\vartheta$, and
$X_\vartheta=Y_\vartheta G_\vartheta^{-1/2}$.
If $\lVert G_\vartheta-I_m\rVert_{\mathrm{op}}\le\varepsilon<1$, then $X_\vartheta$ is centered and $\mathsf M$-orthonormal, with the same column space as $Y_\vartheta$. Writing $Y_\vartheta=X_\vartheta G_\vartheta^{1/2}$ and applying the trace argument of Lemma~\ref{lem:rev_rewhitening} gives
\begin{equation}
(1-\varepsilon)\Tr(X_\vartheta^\top L_WX_\vartheta)
\le \mathcal E_W(Y_\vartheta)
\le (1+\varepsilon)\Tr(X_\vartheta^\top L_WX_\vartheta).
\label{eq:rev_mass_energy}
\end{equation}

To extend the joint-training comparison, consider the generalized objective
\begin{equation}
\mathcal J_{\mathsf M}(\vartheta)
=\lambda_{\mathrm{rel}}\mathcal E_W(Y_\vartheta)+\mathcal Q_{\mathsf M}(\vartheta),
\qquad q_\star^{\mathsf M}=\inf_\vartheta\mathcal Q_{\mathsf M}(\vartheta)>-\infty.
\label{eq:rev_mass_joint_objective}
\end{equation}
Here $\mathcal Q_{\mathsf M}$ denotes the non-relation part of the objective associated with the chosen normalization. The corresponding whitening assumptions must be expressed in terms of the weighted Gram matrix $G_\vartheta$, since controlling the ordinary covariance $C_\vartheta$ alone does not generally ensure approximate weighted whitening.

\begin{proposition}[Generalized joint-training spectral bound]
\label{prop:rev_general_mass_bound}

Let $W$ define a connected symmetric nonnegative relation graph, and let $\mathsf M$ be symmetric positive definite. Assume $1\le m\le N-2$, $\Delta_m^{\mathsf M}>0$, $\lambda_{\mathrm{rel}}>0$, and $q_\star^{\mathsf M}>-\infty$. Suppose the learned parameters satisfy
$\mathcal J_{\mathsf M}(\widehat\vartheta)\le\inf_\vartheta\mathcal J_{\mathsf M}(\vartheta)+\eta_{\mathrm{opt}}$
for $\eta_{\mathrm{opt}}\ge0$, and a feasible comparator $\vartheta^\circ$ satisfies
\[
\lVert G_{\widehat\vartheta}-I_m\rVert_{\mathrm{op}}\le\widehat\varepsilon<1,
\qquad \lVert G_{\vartheta^\circ}-I_m\rVert_{\mathrm{op}}\le\varepsilon_\circ<1.
\]
Define
\[
a_{\mathrm{spec}}^{\mathsf M}(\vartheta^\circ)
=\Tr(X_{\vartheta^\circ}^\top L_WX_{\vartheta^\circ})-\Omega_m^{\mathsf M},
\qquad
\Delta_{\mathcal Q}^{\mathsf M}(\vartheta^\circ)
=\mathcal Q_{\mathsf M}(\vartheta^\circ)-q_\star^{\mathsf M}.
\]
Then the learned centered subspace satisfies
\begin{equation}
\boxed{\displaystyle
d_{\mathsf M}^2(X_{\widehat\vartheta},U_\star^{\mathsf M})
\le
\frac{(\widehat\varepsilon+\varepsilon_\circ)\Omega_m^{\mathsf M}
+(1+\varepsilon_\circ)a_{\mathrm{spec}}^{\mathsf M}(\vartheta^\circ)
+\dfrac{\Delta_{\mathcal Q}^{\mathsf M}(\vartheta^\circ)+\eta_{\mathrm{opt}}}{\lambda_{\mathrm{rel}}}}
{(1-\widehat\varepsilon)\Delta_m^{\mathsf M}}.}
\label{eq:rev_mass_bound}
\end{equation}
\end{proposition}

\begin{proof}
Near-optimality and $\mathcal Q_{\mathsf M}(\widehat\vartheta)\ge q_\star^{\mathsf M}$ imply
\begin{equation}
\mathcal E_W(Y_{\widehat\vartheta})
\le\mathcal E_W(Y_{\vartheta^\circ})
+\frac{\Delta_{\mathcal Q}^{\mathsf M}(\vartheta^\circ)+\eta_{\mathrm{opt}}}{\lambda_{\mathrm{rel}}}.
\label{eq:rev_mass_obj_compare}
\end{equation}
Applying the lower inequality in \ref{eq:rev_mass_energy} to the learned representation and the upper inequality to the comparator gives
\begin{equation}
(1-\widehat\varepsilon)\Tr(X_{\widehat\vartheta}^\top L_WX_{\widehat\vartheta})
\le (1+\varepsilon_\circ)
[\Omega_m^{\mathsf M}+a_{\mathrm{spec}}^{\mathsf M}(\vartheta^\circ)] +\frac{\Delta_{\mathcal Q}^{\mathsf M}(\vartheta^\circ)+\eta_{\mathrm{opt}}}{\lambda_{\mathrm{rel}}}.
\label{eq:rev_mass_trace_compare}
\end{equation}
Dividing by $1-\widehat\varepsilon$, subtracting $\Omega_m^{\mathsf M}$, and applying \ref{eq:rev_mass_excess} proves \ref{eq:rev_mass_bound}.
\end{proof}

The choice of mass matrix determines the spectral reference associated with the whitening constraint. For the ordinary covariance formulation in \ref{eq:ordinary_whitening}, setting $\mathsf M=(N-1)^{-1}I_N$ and $\mathcal Q_{\mathsf M}=\mathcal Q$ gives $P_{\mathsf M}=P$ and $G_\vartheta=C_\vartheta$. The generalized eigenvalues satisfy $\mu_i=(N-1)\nu_i$, so $\Omega_m^{\mathsf M}=(N-1)\Omega_m$, $\Delta_m^{\mathsf M}=(N-1)\Delta_m$, and $a_{\mathrm{spec}}^{\mathsf M}=(N-1)a_{\mathrm{spec}}$. The weighted principal angles reduce to ordinary principal angles, recovering the spectral stability bound in \ref{eq:rev_joint_bound}. In contrast, choosing $\mathsf M$ proportional to the graph degree matrix $D_W$ yields the degree-weighted generalized eigenproblem of Laplacian Eigenmaps \citep{belkin2003laplacian,von2007tutorial}. Although both formulations minimize the same relation energy, their different whitening constraints generally produce different spectral reference subspaces.

\begin{remark}[Relation scaling]
Keeping $\mathsf M$ and $\mathcal Q_{\mathsf M}$ fixed, uniformly scaling the relation weights by $c>0$ replaces $L_W$ with $cL_W$ without changing its generalized eigenvectors. The corresponding eigenvalues, spectral excess, and eigengap all scale by $c$. Replacing $\lambda_{\mathrm{rel}}$ with $\lambda_{\mathrm{rel}}/c$ therefore leaves the joint objective and the bound in \ref{eq:rev_mass_bound} unchanged. In contrast, changing the relative edge weights or graph structure can alter the spectral reference. When $\mathsf M$ depends on the graph, as in the degree-weighted choice $\mathsf M=D_W$, changes to the relation weights also affect the normalization and must be accounted for separately.
\end{remark}

\begin{remark}[Graph connectivity]
The connectedness assumption in Theorem~\ref{thm:rev_spectral_stability} and Proposition~\ref{prop:rev_general_mass_bound} ensures that the nullspace of $L_W$ is spanned by the constant vector. For disconnected graphs, the nullspace is instead spanned by the indicator vectors of the connected components. An analogous spectral-excess bound can be established on the $\mathsf M$-orthogonal complement of this nullspace, provided the centering constraint removes all zero modes and the selected positive generalized eigenvalues have a boundary eigengap.
\end{remark}

\section{Proofs for Section \ref{sec:coordinate_curvature_theory}}
\label{app:coordinate_curvature_proof}

\begin{proof}[Proof of Proposition~\ref{prop:coordinate_curvature_bound}] 
The proof follows from the second-order chain rule. Throughout, $(z,u)\in\mathcal N_z$, $h=H_\Phi(z)$, and $h^+=T(h,u)$. Derivatives of $H_\Phi$, $T$, and $\Phi$ are evaluated at $z$, $(h,u)$, and $h^+$, respectively, using the local extensions specified in \ref{eq:coordinate_curvature_derivative_bounds}.

Define $A(z,u)=(H_\Phi(z),u)$, $G=T\circ A$, and $\widetilde\Psi=\Phi\circ G$, where $\widetilde\Psi$ denotes the chosen extension of the induced dynamics. Let $v=(v_z,v_u)$ and $w=(w_z,w_u)$ be arbitrary perturbations in $\mathbb R^m\times\mathbb R^{d_u}$. All product spaces carry the Euclidean product norm.

The first derivative of $A$ has block-diagonal form,
\begin{equation}
\begin{aligned}
DA(z,u)v&=\bigl(DH_\Phi(z)v_z,\,v_u\bigr),\\
D^2A(z,u)[v,w]&=\bigl(D^2H_\Phi(z)[v_z,w_z],\,0\bigr).
\end{aligned}
\label{eq:curvature_A_derivatives}
\end{equation}
Using the inverse-coordinate bounds in \ref{eq:coordinate_curvature_derivative_bounds}, we obtain
\begin{equation}
\|DA(z,u)\|_{\mathrm{op}}\le\max\{\alpha_\Phi^{-1},1\},
\qquad
\|D^2A(z,u)\|_{\mathrm{op}}\le M_H.
\label{eq:curvature_A_bounds}
\end{equation}

Since $G=T\circ A$, the first-order chain rule gives
\begin{equation}
DG(z,u)v
=D_hT(h,u)\,DH_\Phi(z)v_z
+D_uT(h,u)\,v_u.
\label{eq:curvature_first_derivative}
\end{equation}
Consequently,
\begin{equation}
\|DG(z,u)\|_{\mathrm{op}}
\le \frac{L_h}{\alpha_\Phi}+L_u.
\label{eq:curvature_intermediate_first_bound}
\end{equation}

For the second derivative, applying the chain rule once more yields
\begin{equation}
D^2G(z,u)[v,w]
=D^2T(h,u)\bigl[DA(z,u)v,DA(z,u)w\bigr] +D_hT(h,u)\,D^2H_\Phi(z)[v_z,w_z].
\label{eq:curvature_G_second_identity}
\end{equation}
The bounds on $D^2T$, $DA$, $D_hT$, and $D^2H_\Phi$ therefore give
\begin{equation}
\|D^2G(z,u)\|_{\mathrm{op}}
\le M_T\max\{\alpha_\Phi^{-2},1\}+L_hM_H.
\label{eq:curvature_intermediate_second_bound}
\end{equation}

Finally, $\widetilde\Psi=\Phi\circ G$ gives
\begin{equation}
D^2\widetilde\Psi(z,u)[v,w]
=D^2\Phi(h^+)\bigl[DG(z,u)v,DG(z,u)w\bigr] +D\Phi(h^+)\,D^2G(z,u)[v,w].
\label{eq:curvature_composed_second_identity}
\end{equation}
Using the encoder bounds at $h^+\in\mathcal R_h^+$ and the preceding estimates,
\begin{align*}
\|D^2\widetilde\Psi(z,u)\|_{\mathrm{op}}
&\le M_\Phi\|DG(z,u)\|_{\mathrm{op}}^2
   +\beta_\Phi\|D^2G(z,u)\|_{\mathrm{op}}\\
&\le M_\Phi\left(\frac{L_h}{\alpha_\Phi}+L_u\right)^2 +\beta_\Phi\left[M_T\max\{\alpha_\Phi^{-2},1\}+L_hM_H\right].
\end{align*}
Since the derivative bounds hold uniformly on $\mathcal N_z$, the resulting estimate holds for the full ambient Hessian of $\widetilde\Psi$ throughout this neighborhood. Restricting to $\mathcal D_z$ and to tangent state perturbations gives the bound on $M_\Psi$ in \ref{eq:coordinate_curvature_bound}.

\end{proof}

\begin{proof}[Proof of Remark~\ref{rem:affine_approx_error}]
    The approximation concerns the discrete-time transition map $\Psi$, viewed as a differentiable function of its state-control arguments. Let $\xi=(z,u)$ and $\xi_0=(z_0,u_0)$. By the assumptions of \ref{sec:affine_controllability_theory}, the line segment joining $\xi_0$ and each $\xi$ in the support of $\mu$ lies in $\mathcal N_z$, where the chosen $C^2$ extension $\widetilde\Psi$ satisfies $\|D^2\widetilde\Psi\|_{\mathrm{op}}\le\overline M_\Psi$. Taylor's theorem therefore gives
\begin{equation}
\bigl\|\widetilde\Psi(\xi)-\widetilde\Psi(\xi_0)
-D\widetilde\Psi(\xi_0)(\xi-\xi_0)\bigr\|_2
\le \frac{\overline M_\Psi}{2}\|\xi-\xi_0\|_2^2.
\label{eq:affine_taylor_remainder}
\end{equation}
The zeroth- and first-order terms define an affine predictor $K_0z+B_0u+c_0$, where $[K_0\;B_0]=D\widetilde\Psi(\xi_0)$ and $c_0=\widetilde\Psi(\xi_0)-K_0z_0-B_0u_0$. Since $\widetilde\Psi=\Psi$ on the support of $\mu$ and $\|\xi-\xi_0\|_2\le R$, the squared residual of this predictor is at most $\overline M_\Psi^2R^4/4$. Taking the expectation and then the infimum over $(K,B,c)$ in \ref{eq:affine_risk} proves \ref{eq:regional_affine_bound}.
\end{proof}

\section{Brunovsk\'y realization and controllability}
\label{app:structured_controllability_proof}

We give a brief account of the multi-input Brunovsk\'y parameterization for completeness. A detailed treatment of feedback equivalence, controllability chains, and related canonical forms can be found in \citet[Sec.~5.2]{sontag1998mathematical}.

For a chain of length $n\geq2$, define its shift matrix $J_n\in\R^{n\times n}$ and input vector $b_n\in\R^n$ by
\begin{equation}
J_n=\begin{bmatrix}
0&1&0&\cdots&0\\
0&0&1&\cdots&0\\
\vdots&\vdots&\ddots&\ddots&\vdots\\
0&0&\cdots&0&1\\
0&0&\cdots&0&0
\end{bmatrix},
\qquad
b_n=\begin{bmatrix}0\\\vdots\\0\\1\end{bmatrix}.
\label{eq:brunovsky_single_chain_matrices}
\end{equation}
For $n=1$, take $J_1=[0]$ and $b_1=[1]$. The discrete-time update $y_{t+1}=J_ny_t+b_nv_t$ shifts the state coordinates forward by one position and places the virtual input $v_t$ in the final coordinate. In scalar form, this gives
\begin{equation}
y_{k,t+1}=y_{k+1,t}\quad(1\leq k<n),
\qquad y_{n,t+1}=v_t.
\label{eq:brunovsky_chain_coordinates}
\end{equation}

For $q$ chains of lengths $n_1,\ldots,n_q$, the uncoupled realization is
\begin{equation}
A_{\mathrm{shift}} =\operatorname{blkdiag}(J_{n_1},\ldots,J_{n_q}),\qquad 
\widetilde B =\operatorname{blkdiag}(b_{n_1},\ldots,b_{n_q}).
\label{eq:brunovsky_block_matrices}
\end{equation}
Each virtual input acts directly on the last coordinate of one chain. Repeated application of $A_{\mathrm{shift}}$ propagates its influence to the preceding coordinates. Writing $e_j\in\R^q$ for the $j$-th virtual-input basis vector and $e_{j,k}\in\R^m$ for the basis vector of coordinate $k$ in chain $j$, we have
\begin{equation}
A_{\mathrm{shift}}^{\,n_j-k}\widetilde B e_j=e_{j,k},
\qquad 1\leq k\leq n_j.
\label{eq:brunovsky_chain_reachability}
\end{equation}
The reachable directions therefore span all $m$ coordinates. The trainable matrix $F\in\R^{q\times m}$ in \ref{eq:structured_brunovsky_pair} modifies the final-coordinate update of every chain. Unlike the uncoupled shift matrix, this allows each chain's terminal update to depend on coordinates belonging to other chains.

\begin{proof}[Proof of Proposition~\ref{prop:structured_affine_controllability}]
By \ref{eq:brunovsky_chain_reachability}, $(A_{\mathrm{shift}},\widetilde B)$ is controllable. For any pair $(A,B)$, the reachable subspace is the smallest $A$-invariant subspace containing $\operatorname{im}B$. A subspace containing $\operatorname{im}B$ is invariant under $A$ if and only if it is invariant under $A+BF$. Therefore $(A_{\mathrm{shift}}+\widetilde BF,\widetilde B)$ remains controllable for any feedback matrix $F$.

Since $g_j>0$ and $M$ has full row rank, the matrix $\operatorname{diag}(g)M$ has rank $q$. It follows that
\begin{equation}
\operatorname{im}B_c
=\operatorname{im}\bigl(\widetilde B\operatorname{diag}(g)M\bigr)
=\operatorname{im}\widetilde B.
\label{eq:input_span_preservation}
\end{equation}
Hence $(A_c,B_c)$ is controllable. Finally, the identities $K=QA_cQ^\top$ and $B=QB_c$ imply $K^jB=QA_c^jB_c$ for every $j\geq0$. Thus $\mathcal C(K,B)=Q\mathcal C(A_c,B_c)$ has rank $m$.
\end{proof}

The same identity $K^jB=QA_c^jB_c$ gives
\begin{equation}
\mathcal G_H(K,B)
=Q\mathcal G_H(A_c,B_c)Q^\top,
\label{eq:brunovsky_gramian_proof}
\end{equation}
which establishes \ref{eq:orthogonal_gramian_invariance}. The Gramians have identical eigenvalues and are positive definite for $H\geq m$. Their smallest eigenvalue is not bounded away from zero uniformly across all admissible parameters.

In our implementation, positive gains are parameterized by exponentiation with a positive floor. The mixer has orthonormal rows obtained by a reduced QR factorization of a learnable matrix. The control basis $Q$ is generated by a Cayley transform of a skew-symmetric matrix, which ensures orthogonality. The affine offset $d\in\R^m$ is trainable and unrestricted. None of these choices changes the rank argument above.

\section{Controlled spectral-stability experiment}
\label{app:exp_spectral_design}

\subsection{Weighted relation graph, transitions, and training}
\label{app:exp_spectral_graph}

We consider a grid $\mathcal S=\{(x,y):x,y\in\{0,\ldots,n-1\}\}$ with $n=9$ and $N=n^2=81$ states. The relation graph is constructed as the Cartesian product of two weighted paths, where the edge connecting nodes $i-1$ and $i$ has weight $\omega_i=i(n-i)$ for $1\le i\le n-1$. The resulting graph Laplacian is
\begin{equation}
L_W=L_{\mathrm{path}}\otimes I_n
+I_n\otimes L_{\mathrm{path}}.
\label{eq:exp_product_laplacian}
\end{equation}
The edge weights are chosen so that the centered grid coordinates are exact eigenvectors of $L_W$. For $f(i)=i-(n-1)/2$, with $\omega_0=\omega_n=0$, we have
\begin{equation}
(L_{\mathrm{path}}f)(i)
=\omega_i-\omega_{i+1}=2f(i).
\label{eq:exp_coordinate_eigenvector}
\end{equation}
The first three eigenvalues of $L_{\mathrm{path}}$ are $0,2,6$, giving the lowest eigenvalues $0,2,2,4$ for the product graph. Consequently, the two-dimensional spectral reference in \ref{eq:spectral_target} is
\begin{equation}
\mathcal U_\star=\operatorname{span}\left\{x-\frac{n-1}{2},\; y-\frac{n-1}{2}\right\}, \qquad \Omega_2=4,\qquad \Delta_2=2,
\label{eq:exp_exact_grid_spectrum}
\end{equation}
where the coordinate fields are evaluated across all $N$ graph nodes. An exactly whitened reference embedding is
\begin{equation}
z_\star(x,y)=\frac{\sqrt{12}}{n}
\begin{bmatrix}
x-(n-1)/2\\
y-(n-1)/2
\end{bmatrix}.
\label{eq:exp_exact_reference}
\end{equation}
The corresponding embedding matrix satisfies the ordinary covariance constraint $C_\star=(N-1)^{-1}Z_\star^\top PZ_\star=I_2$ in \ref{eq:ordinary_whitening}, with normalized relation energy $\mathcal E_W(Z_\star)/(N-1)=\Omega_2=4$.

We consider actions $u=(u_x,u_y)\in\{-1,0,1\}^2$ under two controlled transition laws. The affine-compatible dynamics are $(x',y')=(x+u_x,y+u_y)$, while the state-dependent dynamics introduce a piecewise drift,
\begin{equation}
(x',y')=
\left(
x+u_x+\mathbf1_{\{y\ge\lfloor n/2\rfloor\}},
y+u_y
\right).
\label{eq:exp_piecewise_transition}
\end{equation}
The affine-compatible and state-dependent systems admit 625 and 611 valid state-action transitions, respectively, where validity requires the successor to remain within $\mathcal S$. We restrict both systems to their intersection of 597 common valid state-action pairs to ensure a matched evaluation protocol. These pairs are ordered lexicographically and randomly permuted using a fixed permutation. We allocate 90 transitions (approximately 15\%) to the held-out set and the remaining 507 transitions to training. The same state-action partition is used in both regimes, although their successor states may differ. This partition remains fixed across all regularization configurations and model initialization seeds.

The reference embedding in \ref{eq:exp_exact_reference} admits an exact affine predictor for the compatible dynamics, with $K=I_2$, $B=(\sqrt{12}/n)I_2$, and $c=0$. For the state-dependent system, the piecewise drift cannot be represented exactly by an affine transition in these coordinates, resulting in a nonzero best affine prediction error over the common transition set. The two regimes therefore differ in their compatibility with the known spectral reference while sharing the same relation graph and state-action support.

We jointly optimize a trainable two-dimensional node-embedding lookup table and the structured controllable affine dynamics in \ref{eq:structured_brunovsky_pair}. Let $\mathcal T_{\mathrm{train}}$ denote the 507 training transitions and $C=(N-1)^{-1}Z^\top PZ$ the centered sample covariance. The finite-data objective corresponding to \ref{eq:rev_joint_decomposition} is
\begin{equation}
\mathcal J =
\frac{1}{|\mathcal T_{\mathrm{train}}|}
\sum_{(s,u,s')\in\mathcal T_{\mathrm{train}}} \left\|Kz(s)+Bu+c-z(s')\right\|_2^2 +w\sum_{k=1}^2(1-C_{kk})^2 +w\sum_{k\ne\ell}C_{k\ell}^2 +\lambda_g\frac{\mathcal E_W(Z)}{N-1},
\label{eq:exp_objective}
\end{equation}
where $w=\lambda_{\mathrm{var}}=\lambda_{\mathrm{cov}}$ and $\lambda_g=(N-1)\lambda_{\mathrm{rel}}$. All models are trained using Adam with a fixed learning rate of $0.01$ for 2000 optimization steps. The structured dynamics use a minimum control gain of $10^{-4}$.

Each configuration is evaluated using 25 independent initialization seeds. Figures~\ref{fig:exp_alignment} and \ref{fig:exp_prediction} report the median and inter-quartile range across seeds. Figure~\ref{fig:exp_spectral_whitening} reports median covariance deviations, with all individual-run deviations satisfying $\|C-I_2\|_{\mathrm{op}}<1$. Held-out prediction error is computed as the mean squared Euclidean residual over the 90 withheld transitions. Since the node embeddings are learned over the full relation graph, the held-out evaluation measures generalization to unseen state-action pairs rather than previously unseen graph nodes.

\subsection{Analytical compatible solution and covariance contraction}
\label{app:exp_spectral_scale}

The whitening results in Figure~\ref{fig:exp_spectral_whitening} show that stronger relation regularization can increase covariance deviation even as the learned representations approach the spectral reference. To determine whether this behavior is inherent to the joint objective, we examine the affine-compatible regime, where both the spectral reference and the exact transition model are known. This construction allows us to characterize a global optimum of \ref{eq:exp_objective} and derive the corresponding covariance deviation.

Consider the scaled spectral embedding $Z_t=\sqrt{t}\,Z_\star$ for $t>0$, where $Z_\star$ is defined in \ref{eq:exp_exact_reference}. Scaling preserves the column space $\mathcal U_\star$, while the covariance and normalized relation energy become
\begin{equation}
C_t=tI_2,\qquad \frac{\mathcal E_W(Z_t)}{N-1}=4t.
\label{eq:exp_scaled_spectral_properties}
\end{equation}
The compatible transitions remain exactly affine in these coordinates, with $K_t=I_2$, $B_t=\sqrt{t}(\sqrt{12}/n)I_2$, and $c_t=0$. Consequently, the dynamics and off-diagonal covariance losses vanish, reducing the joint objective to
\begin{equation}
\mathcal J_t=4\lambda_g t+2w(t-1)^2.
\label{eq:exp_scale_objective}
\end{equation}
For $0<\lambda_g<w$, minimizing this expression gives
\begin{equation}
t^\star=1-\frac{\lambda_g}{w}, \qquad \mathcal J_{t^\star} =4\lambda_g-\frac{2\lambda_g^2}{w}.
\label{eq:exp_scale_minimizer}
\end{equation}

This solution is also a global optimum of the full finite-data objective, provided the structured dynamics can realize the corresponding positive input gains. Since the smallest positive eigenvalue of $L_W$ is $\nu_1=2$, every centered embedding satisfies
\begin{equation}
\frac{\mathcal E_W(Z)}{N-1}
\geq 2\Tr(C).
\label{eq:exp_graph_covariance_lower}
\end{equation}
The non-negativity of the dynamics and off-diagonal covariance losses therefore gives
\begin{equation}
\mathcal J\geq 2\lambda_g(C_{11}+C_{22})+w\bigl[(C_{11}-1)^2+(C_{22}-1)^2\bigr].
\label{eq:exp_global_objective_lower}
\end{equation}

For $0<\lambda_g<w$, the right-hand side is minimized at $C_{11}=C_{22}=t^\star$. The scaled spectral solution attains this lower bound with zero prediction error and off-diagonal covariance loss. Hence, at the compatible global optimum,
\begin{equation}
d^2=0,\qquad
e_{\mathrm{spec}}=0,\qquad
\mathcal L_{\mathrm{dyn}}=0,\qquad
\varepsilon=\frac{\lambda_g}{w}.
\label{eq:exp_compatible_optimum_diagnostics}
\end{equation}
The result shows that the joint objective can favor covariance contraction even when the representation spans the exact low-frequency subspace and predicts the transitions without error.

\begin{wrapfigure}{r}{0.5\textwidth}
    \centering
    \includegraphics[width=\linewidth]{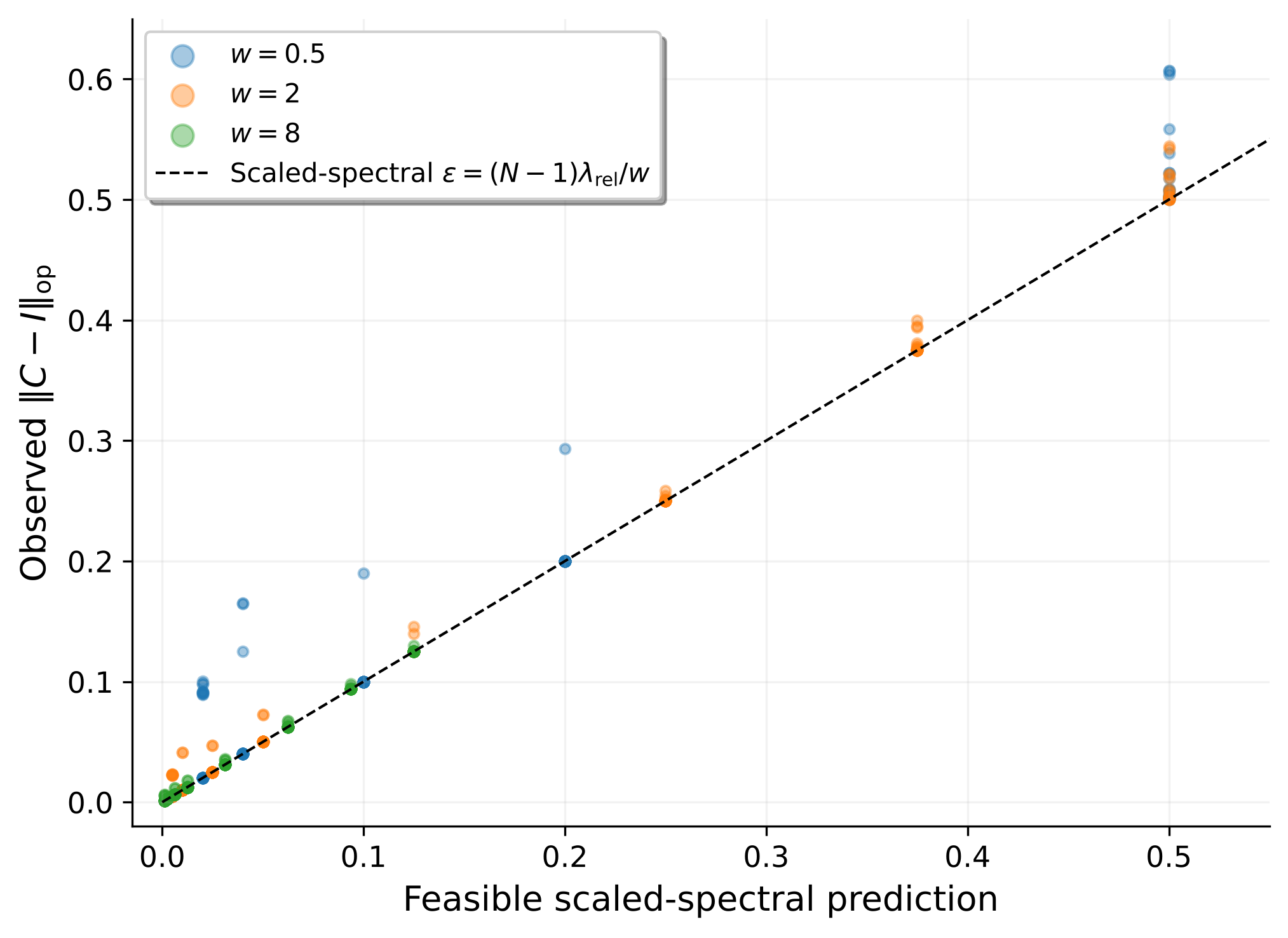}
    \caption{\textbf{Analytical covariance contraction.} Observed whitening deviation against the scaled-spectral prediction $\varepsilon=\lambda_g/w$. The dashed diagonal denotes the analytical optimum.}
    \label{fig:app_exp_scale_prediction}
\end{wrapfigure}

We next examine whether the learned solutions exhibit this analytically predicted contraction. Figure~\ref{fig:app_exp_scale_prediction} compares the observed covariance deviations in the affine-compatible regime with $\varepsilon=\lambda_g/w$. Each point corresponds to an individual training run, and all plotted configurations satisfy $0<\lambda_g<w$. The observations broadly follow the predicted increase in covariance deviation with $\lambda_g/w$. Agreement is particularly close for stronger anti-collapse regularization ($w=8$), while the solutions with $w=2$ exhibit greater dispersion. Under weaker regularization ($w=0.5$), several runs show substantially larger covariance deviations than the analytical optimum. These differences reflect the covariance scales attained by the optimization relative to the exactly realizable global solution.

The analytical prediction and the observed trends indicate that covariance contraction is not necessarily a consequence of predictive mismatch or imperfect optimization. It can arise from the competition between relation energy and soft whitening even when both spectral alignment and affine prediction are exact. This complements the treatment of approximate whitening in \ref{eq:rev_joint_bound} and the empirical covariance trends in Figure~\ref{fig:exp_spectral_whitening}.

\subsection{Spectral excess and comparator diagnostics}
\label{app:exp_spectral_diagnostics}

\paragraph{Re-whitened spectral excess.}
The spectral stability analysis in \ref{thm:rev_spectral_stability} relies on the relationship between \emph{excess relation energy} and \emph{deviation from the reference eigenspace}. We examine this relationship to characterize the spectral content of the errors in the learned representations. For a learned embedding $Z$ with $\varepsilon=\lVert C-I_2\rVert_{\mathrm{op}}<1$, let $Y=PZ$ and define its re-whitened representation
\begin{equation}
X=(N-1)^{-1/2}YC^{-1/2}, \qquad X^\top X=I_2.
\label{eq:exp_rewhitened_embedding}
\end{equation}
As in \ref{eq:rev_rewhiten_definition}, this transformation preserves the learned column space while removing the effects of covariance scaling. The re-whitened spectral excess and squared principal-angle deviation can be measured as
\begin{equation}
e_{\mathrm{spec}}=\Tr(X^\top L_WX)-\Omega_2,\qquad 
d^2 =\left\lVert\sin\Theta(\operatorname{col}(X),\mathcal U_\star)\right\rVert_{\mathrm F}^2.
\label{eq:exp_rewhitened_excess}
\end{equation}
The excess-energy inequality in \ref{eq:rev_spectral_excess} gives $e_{\mathrm{spec}}\ge\Delta_2d^2=2d^2$ for the graph defined in \ref{eq:exp_product_laplacian}.

The excess above this lower bound has an explicit spectral interpretation. Let $\rho_i=\lVert v_i^\top X\rVert_2^2$ denote the mass assigned to the $i$-th graph eigenvector. Since $\nu_1=\nu_2=2$ and $\nu_3=4$, we obtain
\begin{equation}
d^2=\sum_{i=3}^{N-1}\rho_i,
\qquad e_{\mathrm{spec}}=\sum_{i=3}^{N-1}(\nu_i-2)\rho_i,
\qquad e_{\mathrm{spec}}-2d^2 =\sum_{i=3}^{N-1}(\nu_i-4)\rho_i \ge 0.
\label{eq:exp_excess_frequency_slack}
\end{equation}
Consequently, equality in the eigengap bound occurs when the spectral leakage is confined to the first excluded eigenspace. A positive excess above $2d^2$ identifies contributions from higher graph-frequency modes.

\begin{figure*}[t]
    \centering
    \includegraphics[width=\textwidth]{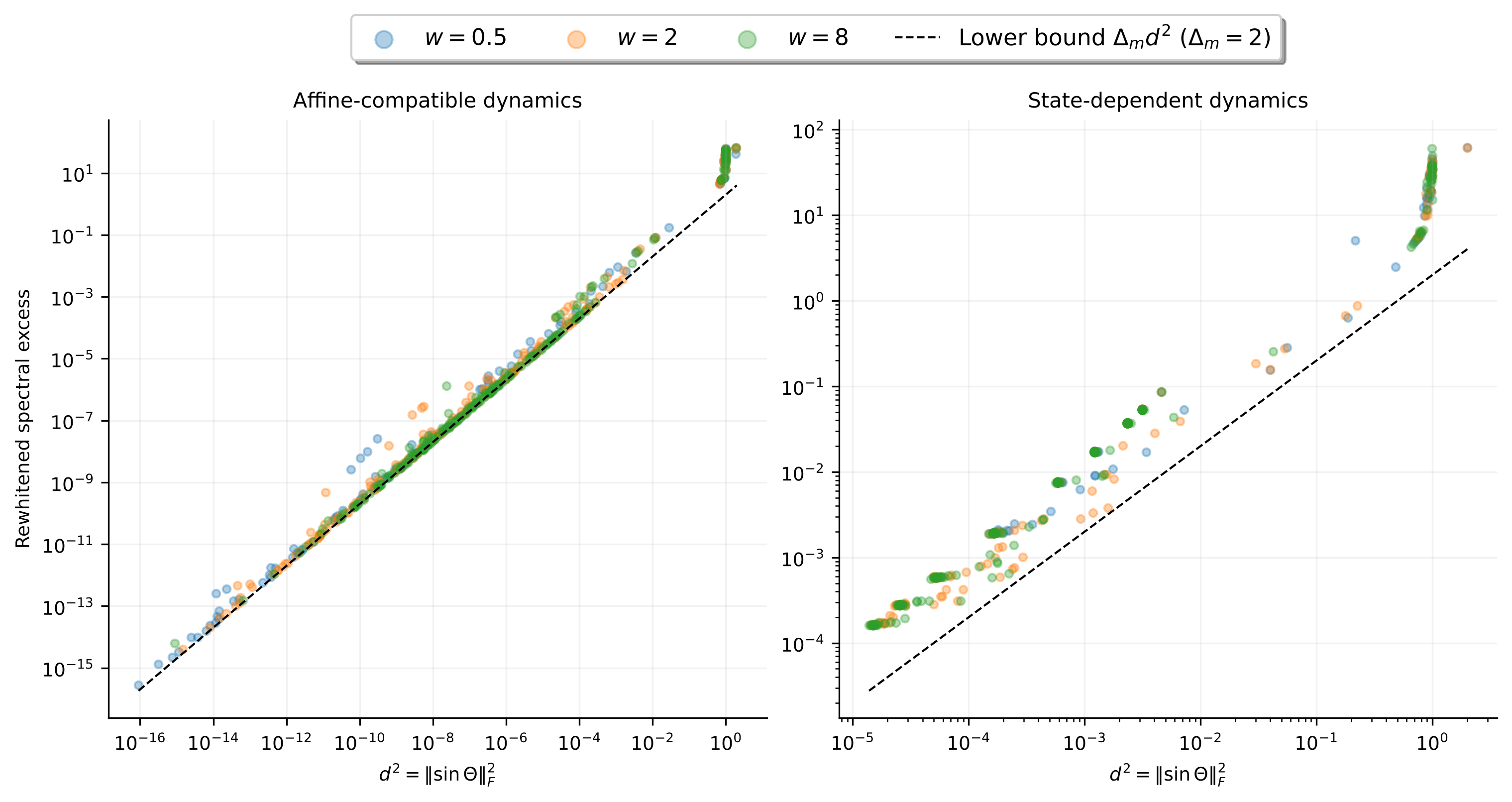}
    \caption{
        \textbf{Re-whitened spectral excess.}
        Excess relation energy against squared principal-angle deviation
        for both dynamics regimes. The dashed line denotes the
        eigengap lower bound $e_{\mathrm{spec}}=2d^2$.
        Points represent individual training runs.
    }
    \label{fig:app_exp_excess}
\end{figure*}

Figure~\ref{fig:app_exp_excess} compares these quantities for the trained representations in both dynamics regimes. The observations respect the lower envelope across a broad range of spectral deviations. The affine-compatible regime contains a concentration of solutions with very small deviation and excess energy, while deviations in the state-dependent regime remain larger. Many affine-compatible points lie near the eigengap lower bound, indicating that their spectral leakage is concentrated primarily in the first excluded modes. Other solutions, particularly under state-dependent dynamics, exhibit substantially greater excess energy relative to their subspace deviation, revealing additional contributions from higher-frequency components.

This comparison supports the spectral-excess mechanism underlying \ref{eq:rev_joint_bound} while providing a more detailed characterization of the learned geometry. The quantity $e_{\mathrm{spec}}-2d^2$ distinguishes representations with similar principal-angle deviations but different distributions of spectral error.

\paragraph{Realized comparator bound.}
We further examine how the stability bound in \ref{eq:rev_joint_bound} behaves for the learned representations. Estimating the global optimization error $\eta_{\mathrm{opt}}$ is generally infeasible for the jointly optimized objective. We therefore use the realized-loss refinement in \ref{eq:rev_posteriori_bound} to obtain a computable upper bound from the attained training objectives.

For each learned solution $\widehat\vartheta$, we construct a feasible comparator $\vartheta^\circ$ using the exactly whitened spectral reference $Z_\star$ from \ref{eq:exp_exact_reference} and a fitted structured affine predictor. This comparator satisfies $\varepsilon_\circ=0$ and $a_{\mathrm{spec}}(\vartheta^\circ)=0$. Define the realized objective-comparison tolerance
\begin{equation}
\eta_{\mathrm{cmp}}
=
\max\left\{
0,\mathcal J(\widehat\vartheta)
-\mathcal J(\vartheta^\circ)
\right\}.
\label{eq:exp_comparator_tolerance}
\end{equation}
By construction, $\mathcal J(\widehat\vartheta)\le
\mathcal J(\vartheta^\circ)+\eta_{\mathrm{cmp}}$.
Substituting this comparison into \ref{eq:rev_posteriori_bound}, with $\lambda_g=(N-1)\lambda_{\mathrm{rel}}$, gives
\begin{equation}
d^2\le B_{\mathrm{cmp}} =
\frac{\widehat\varepsilon\Omega_2+ \dfrac{
\mathcal Q(\vartheta^\circ) -\mathcal Q(\widehat\vartheta) +\eta_{\mathrm{cmp}}}{\lambda_g}}
{(1-\widehat\varepsilon)\Delta_2}.
\label{eq:exp_observable_comparator_bound}
\end{equation}
This inequality applies for $\lambda_g>0$ and $\widehat\varepsilon<1$. Unlike the global optimization tolerance in \ref{eq:rev_joint_bound}, $\eta_{\mathrm{cmp}}$ is computed directly from the learned and comparator objectives.

\begin{figure*}[t]
    \centering
    \includegraphics[width=\textwidth]{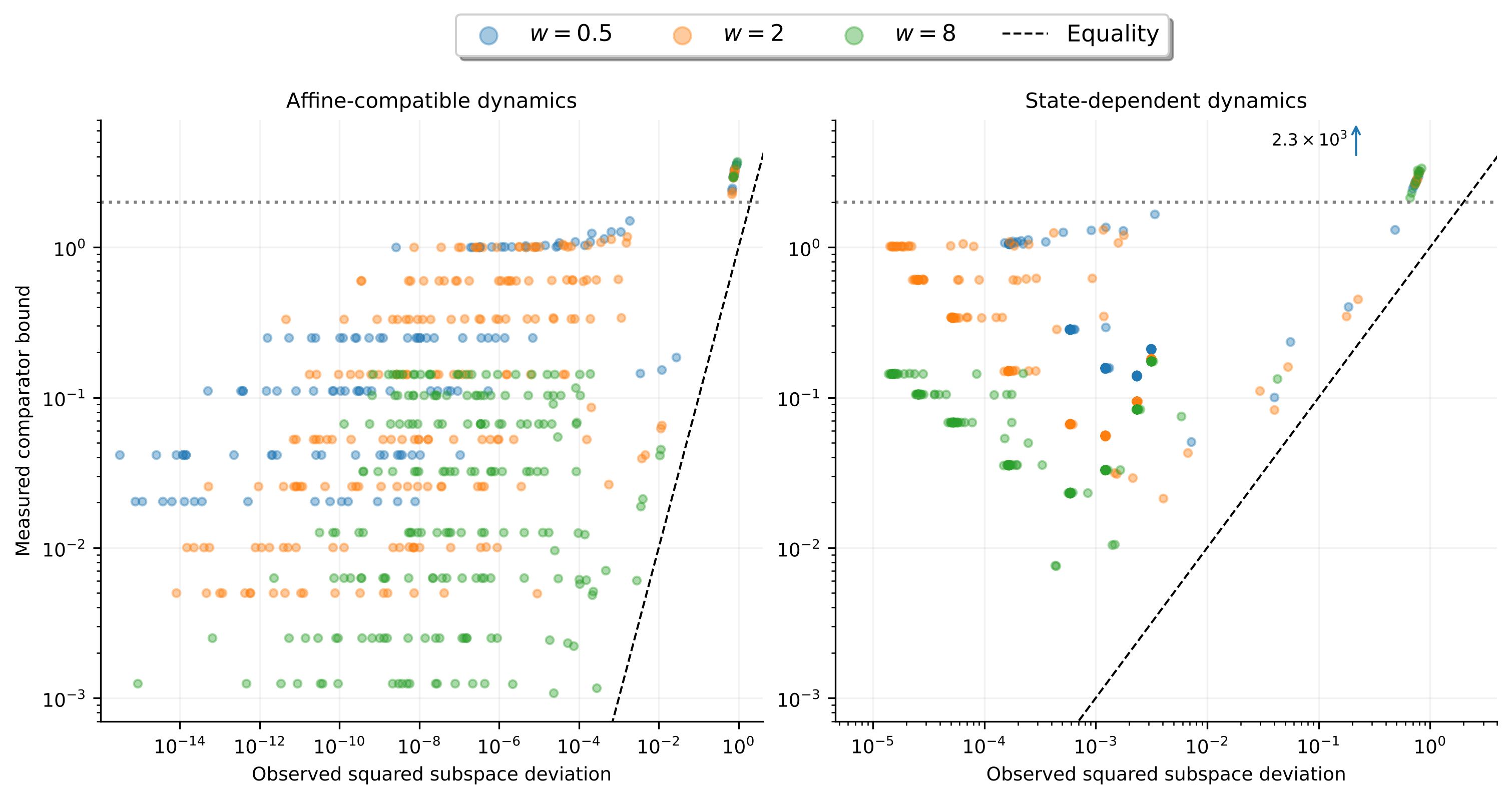}
    \caption{
        \textbf{Realized comparator bound.}
        Measured upper bound $B_{\mathrm{cmp}}$ against squared subspace deviation $d^2$ in both dynamics regimes. The dashed diagonal denotes equality, while the dotted horizontal line marks $B_{\mathrm{cmp}}=2$, above which the bound is vacuous. The arrow marks one nearly collapsed run ($\varepsilon>0.999$) whose bound, $B_{\mathrm{cmp}}\approx 2.3\times 10^3$, lies beyond the plotted range.
    }
    \label{fig:app_exp_comparator}
\end{figure*}

Figure~\ref{fig:app_exp_comparator} compares the resulting upper bounds with the observed squared subspace deviations. The measured deviations lie below their corresponding comparator bounds in both dynamics regimes following \ref{eq:exp_observable_comparator_bound}. The bounds are nevertheless conservative for many well-aligned representations and they exceed the maximum possible deviation $d^2=2$ for some poorly aligned runs.

The affine-compatible construction provides an explanation for this conservativeness. At the interior global optimum characterized in \ref{eq:exp_scale_minimizer}, the spectral comparator has $\mathcal Q(\vartheta^\circ)=0$, while the scaled spectral solution satisfies
\begin{equation}
\mathcal Q(\widehat\vartheta) =\frac{2\lambda_g^2}{w},\qquad
\widehat\varepsilon=\frac{\lambda_g}{w},\qquad
\eta_{\mathrm{cmp}}=0.
\label{eq:exp_compatible_comparator_terms}
\end{equation}
Substitution into \ref{eq:exp_observable_comparator_bound} yields
\begin{equation}
B_{\mathrm{cmp}} = \frac{\lambda_g}{w-\lambda_g}
=\frac{\widehat\varepsilon} {1-\widehat\varepsilon}>0,
\qquad d^2=0.
\label{eq:exp_comparator_slack_compatible}
\end{equation}
Thus, even at a global optimum with exact spectral alignment and affine prediction, the comparator bound can remain strictly positive because of covariance contraction. For fixed $\lambda_g$ in the interior regime, stronger anti-collapse regularization reduces this contribution to the bound. Under state-dependent dynamics, the realized predictive losses introduce additional terms into the comparison.

These observations are consistent with the conditional nature of the stability guarantee in \ref{eq:rev_joint_bound}. The comparator bound controls subspace deviation without necessarily estimating it tightly, while the re-whitened spectral excess provides a direct characterization of the spectral error itself.

\section{Planar representation geometry and control diagnostics}
\label{app:planar_experiments}

\subsection{Planar benchmark and obstacle-aware reference geometry}
\label{app:planar_reference}
The Planar navigation task consists of moving an agent between corners of a bounded two-dimensional environment containing six obstacles~\citep{shu2020predictive, levine2020pcc}. The agent starts from one of three corners and must reach the bottom-right corner while avoiding collisions, with success defined by a Euclidean distance of at most $2$ from the goal. Its deterministic physical transition is observed through rendered top-view images. This setting provides a controlled means of examining representation geometry since the underlying physical configuration is known, allowing geometric errors to be evaluated throughout the admissible state domain rather than inferred solely from the learned embeddings.

The obstacles introduce an additional geometric constraint. States separated by an obstacle may be close in Euclidean distance but require a longer traversable path to connect them. Consequently, a representation that preserves only ambient Euclidean proximity may introduce shortcuts between physically separated regions. The environment therefore permits direct measurements of whether learned coordinates preserve both local distances and neighborhoods defined by admissible movement.

To construct a common geometric reference, we discretize the domain into integer-grid states and retain positions for which the agent remains within the environment boundaries and avoids collisions. Let $V=\{s_i\}_{i=1}^{N}$ denote the resulting valid states, with $x_i$ their rendered observations and $z_i=E_\theta(x_i)$ their learned embeddings. We first construct a graph $\mathcal G_0$ by connecting horizontally and vertically adjacent valid states. The shortest-path distance $d_G(i,j)$ on this graph measures proximity along the traversable state domain. The reference relation graph $\mathcal G=(V,E,w)$ connects states within a local geodesic radius $r=3$, assigning weights according to
\begin{equation}
E=\bigl\{\{i,j\}:0<d_G(i,j)\le r\bigr\},\qquad w_{ij}=\exp\!\left(-\frac{d_G(i,j)^2}{2\sigma^2}\right).
\label{eq:planar_reference_graph}
\end{equation}

For the model comparisons, the relation objective is trained using sampled temporal pairs derived from offline transitions. The population free-space graph $\mathcal{G}$ is used for evaluation, where physical states are available to define the reference geometry. Its use as an alternative training relation is examined separately in Appendix~\ref{app:planar_relation_ablation}, allowing the influence of relation construction to be assessed independently of the dynamics parameterization.

\subsection{Experimental variants and training protocol}
\label{app:planar_models}

\paragraph{Shared representation architecture.}
We follow the experimental architecture and optimization protocol of PC3~\citep[Appendix B]{shu2020predictive}. For Planar, all models use the same deterministic encoder architecture as PC3, consisting of two fully connected hidden layers with 300 units each and ReLU activations, followed by a linear projection to the two-dimensional latent space. The shared architecture isolates the influence of the predictive model and learning objective on the resulting representation.

\paragraph{Dynamics parameterizations.}
We evaluate five models, chosen to isolate different aspects of the dynamics parameterization and representation-learning objective. The proposed \emph{orthogonal Brunovsk\'y} model uses the controllable affine construction in \ref{eq:orthogonal_effective_dynamics}, with a learned orthogonal basis, full state-feedback matrix, positive control gains, and full-row-rank input mixing. For the two-dimensional Planar system, the default construction contains two Brunovsk\'y chains of length $1$.

The \emph{unconstrained affine} model ($\widehat\Psi_{\mathrm{aff}}(z,u)=Kz+Bu+c$) directly optimizes $K$, $B$, and $c$ in \ref{eq:affine_surrogate}. It provides the closest architectural comparison, isolating the effect of the structured controllability parameterization within the global-affine transition family. The \emph{locally affine} model ($\widehat\Psi_{\mathrm{loc}}(z,u)=A_\psi(z,u)z+B_\psi(z,u)u+c_\psi(z,u)$) allows the affine coefficients to depend on the current latent state and action, while the \emph{residual MLP} ($\widehat\Psi_{\mathrm{MLP}}(z,u)=z+f_\psi(z,u)$) replaces the affine prediction with a nonlinear residual transition. These alternatives assess whether state-dependent coefficients or nonlinear predictive capacity improve the geometry learned under the same representation objective. Finally, \emph{PC3} provides a comparison against the predictive-coding approach of \citet{shu2020predictive}, retaining its original formulation.

For the locally affine model, a two-layer ReLU network with 30 hidden units per layer produces the state- and action-dependent matrices $A_\psi$, $B_\psi$, and offset $c_\psi$. The residual MLP uses the same two-layer, 20-unit architecture as the PC3 dynamics network to predict the latent-state increment. PC3 retains the dynamics architecture and hyperparameters of its original implementation.

\paragraph{Training protocol.}
The four VICReg-based variants are trained with a shared predictive and representation-learning objective. We use $\lambda_{\mathrm{dyn}}=\lambda_{\mathrm{var}}=\lambda_{\mathrm{cov}}=1$ and $\lambda_{\mathrm{graph}}=0.6$, with the relation term estimated from sampled temporal transitions using unit weights. For optimization, we use Adam with a learning rate of $5\times10^{-4}$, batch size 256, and an $\ell_2$ regularization coefficient of $10^{-3}$, following the PC3 experimental protocol. All models are trained for 2000 epochs, by which point their training objectives have converged. The experiments use comparable offline data budgets and the same observation and action interfaces across model variants.

The encoder architecture, optimization protocol, and benchmark-specific data settings are maintained consistently across the visual-control evaluations in Section~\ref{sec:exp_visual_control}, following the corresponding environment configurations in Appendix B of \citet{shu2020predictive}.

\subsection{Evaluation measures for geometry and control authority}
\label{app:planar_metrics}

We evaluate all learned representations against the physical reference graph in \ref{eq:planar_reference_graph}. Edge distortion and neighborhood overlap measure the preservation of local distances and adjacency, while local Jacobian conditioning characterizes the directional scaling of the learned coordinates. The control-authority metrics quantify the effect of inputs on the learned latent dynamics over finite horizons.

\paragraph{Local metric and neighborhood preservation.}
For each reference edge $\{i,j\}\in E$, let $\ell_{ij}=\lVert z_i-z_j\rVert_2$ and $d_{ij}=d_G(i,j)$. To remove an arbitrary uniform magnification of the latent coordinates, we first fit a single scale $a^*>0$ by weighted least squares,
\begin{equation}
a^*=\frac{\sum_{\{i,j\}\in E}w_{ij}\ell_{ij}d_{ij}}{\sum_{\{i,j\}\in E}w_{ij}d_{ij}^2},\qquad D_{\mathrm{edge}}=\frac{\sum_{\{i,j\}\in E}w_{ij}\left|\log\!\frac{\ell_{ij}}{a^*d_{ij}}\right|}{\sum_{\{i,j\}\in E}w_{ij}}.
\label{eq:planar_edge_distortion}
\end{equation}
Thus $D_{\mathrm{edge}}$ measures local compression and expansion after alignment by one global scale. The signed quantity $r_{ij}=\log[\ell_{ij}/(a^*d_{ij})]$ and its magnitude $|r_{ij}|$ are displayed on the physical grid in Appendix~\ref{app:planar_spatial_geometry}.

Let $\mathcal N_G^k(i)$ contain up to $k$ closest available neighbors of $i$ in \ref{eq:planar_reference_graph}, ranked by geodesic distance, and let $\mathcal N_Z^k(i)$ be the $k$ nearest neighbors among all evaluated latent states. We report
\begin{equation}
O_k=\frac{1}{|V|}\sum_{i\in V}
\frac{|\mathcal N_G^k(i)\cap\mathcal N_Z^k(i)|}{|\mathcal N_G^k(i)|},\qquad k=8.
\label{eq:planar_neighborhood_overlap}
\end{equation}
This measures whether graph-local physical neighbors remain neighbors in the learned latent space. The corresponding per-state false-neighbor score is $1-|\mathcal N_G^8(i)\cap\mathcal N_Z^8(i)|/|\mathcal N_G^8(i)|$.

\paragraph{Local coordinate conditioning.}
Around each valid state $s_i$, we estimate the physical-to-latent differential by fitting changes in neighboring encoded observations to physical displacements. For a local graph neighborhood $\mathcal N_G^{k_J}(i)$, define
\begin{equation}
\widehat J_i=\arg\min_{J\in\mathbb R^{2\times2}}
\sum_{j\in\mathcal N_G^{k_J}(i)}w_{ij}
\left\lVert(z_j-z_i)-J(s_j-s_i)\right\rVert_2^2,
\label{eq:planar_local_jacobian}
\end{equation}
with $k_J=16$. The local condition number and the spatial summaries are
\begin{equation}
\kappa_i=\frac{\sigma_{\max}(\widehat J_i)}{\sigma_{\min}(\widehat J_i)},\qquad 
\kappa_{50}=Q_{0.50}\{\kappa_i:i\in V\},\qquad
\kappa_{95}=Q_{0.95}\{\kappa_i:i\in V\}.
\label{eq:planar_conditioning_measures}
\end{equation}
The estimate is a finite-neighborhood diagnostic of the local directional scaling considered in \ref{eq:coordinate_conditioning}. The median describes typical anisotropy, while $\kappa_{95}$ records the upper tail across valid physical states.

\paragraph{Finite-horizon control authority.}
For a fixed set of reference state-action pairs $\mathcal{R}$, we evaluate the Jacobians $A_i=D_z\widehat\Psi(z_i,u_i)$ and $B_i=D_u\widehat\Psi(z_i,u_i)$ of the learned transition. For a frozen local pair and horizon $H$, we form
\begin{equation}
\mathcal C_H^{(i)}=[B_i,A_iB_i,\ldots,A_i^{H-1}B_i],\qquad
W_H^{(i)}=\mathcal C_H^{(i)}(\mathcal C_H^{(i)})^\top.
\label{eq:planar_local_gramian}
\end{equation}
For the global-affine models this is the exact finite-horizon Gramian. For state-dependent models it describes the corresponding frozen local linearization. Let $\Sigma_z$ be the covariance over the encoded reference states for that trained model. The covariance-standardized Gramian is
\begin{equation}
\widetilde W_H^{(i)}=\Sigma_z^{-1/2}W_H^{(i)}\Sigma_z^{-1/2}.
\label{eq:planar_standardized_gramian}
\end{equation}
The reachable fraction $\rho=|\mathcal R|^{-1}\sum_{i\in\mathcal R}\mathbf1\{\operatorname{rank}\mathcal C_2^{(i)}=2\}$ measures full local input reachability at the two-step horizon. The weakest-direction input authority is $g_H=\operatorname{median}_{i\in\mathcal R}\lambda_{\min}(\widetilde W_H^{(i)})$. For reachable pairs, the mean minimum squared steering effort over uniformly oriented unit standardized displacements is
\begin{equation}
e_H^{(i)}=\frac12\Tr\!\left[(\widetilde W_H^{(i)})^{-1}\right],\qquad
\mathcal E_H= Q_{0.50}\{e_H^{(i)}:i\in\mathcal R_{\mathrm{reach}}\}.
\label{eq:planar_steering_energy}
\end{equation}
We report $g_H$ and $\mathcal E_H$ at $H\in\{2,20\}$ in the subsequent control-authority experiment. Standardization makes the Gramian measurements comparable across different overall representation scales.

All reported geometric and control-authority measurements are aggregated over 15 independent training runs. The main tables report means and sample standard deviations, while the relation-construction sweeps display medians with interquartile ranges.

\subsection{Effect of relation construction on geometry}
\label{app:planar_relation_ablation}

The relation objective in \ref{eq:relation_dirichlet} depends on which pairs are related and on the weights assigned to them. We isolate these two choices by keeping the Brunovsk\'y dynamics and training protocol fixed while comparing three relation constructions. The \emph{graph heat} variant uses the obstacle-aware support in \ref{eq:planar_reference_graph} and its geodesic heat weights. The \emph{graph unit} variant retains exactly the same pairs with unit weights. The \emph{sampled temporal} variant constructs positive pairs from sampled transitions, whose distribution reflects behavior and admissible actions. Every model is evaluated on the common graph in Appendix~\ref{app:planar_reference}.

Figure~\ref{fig:planar_relation_ablation} compares the three relation constructions across regularization strengths, reporting medians and interquartile ranges of the metrics in \ref{eq:planar_edge_distortion}--\ref{eq:planar_conditioning_measures} over 15 independent trials per configuration. Increasing the relation weight generally improves geometric fidelity, with the population free-space relations achieving consistently lower edge distortion, higher neighborhood overlap, and better local conditioning than sampled temporal relations. The heat- and unit-weighted graphs exhibit closely matched behavior, although heat weighting provides modest additional improvements in distortion and conditioning. These results suggest that the selection of geometrically meaningful relation pairs contributes more strongly to the learned coordinate quality than the particular weighting assigned to pairs with identical support.

\begin{figure*}[t]
    \centering
    \includegraphics[width=0.32\textwidth]{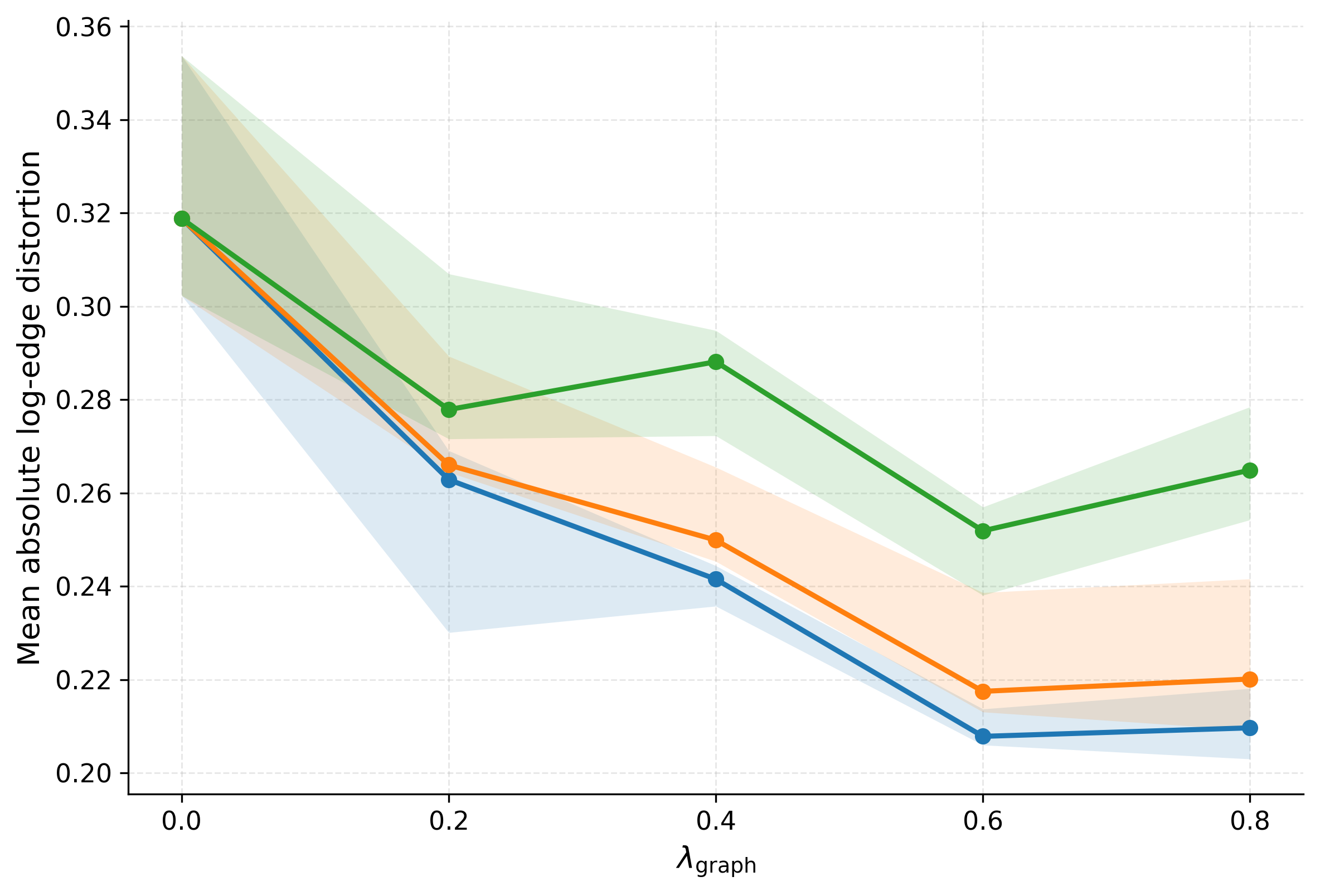}
    \includegraphics[width=0.32\textwidth]{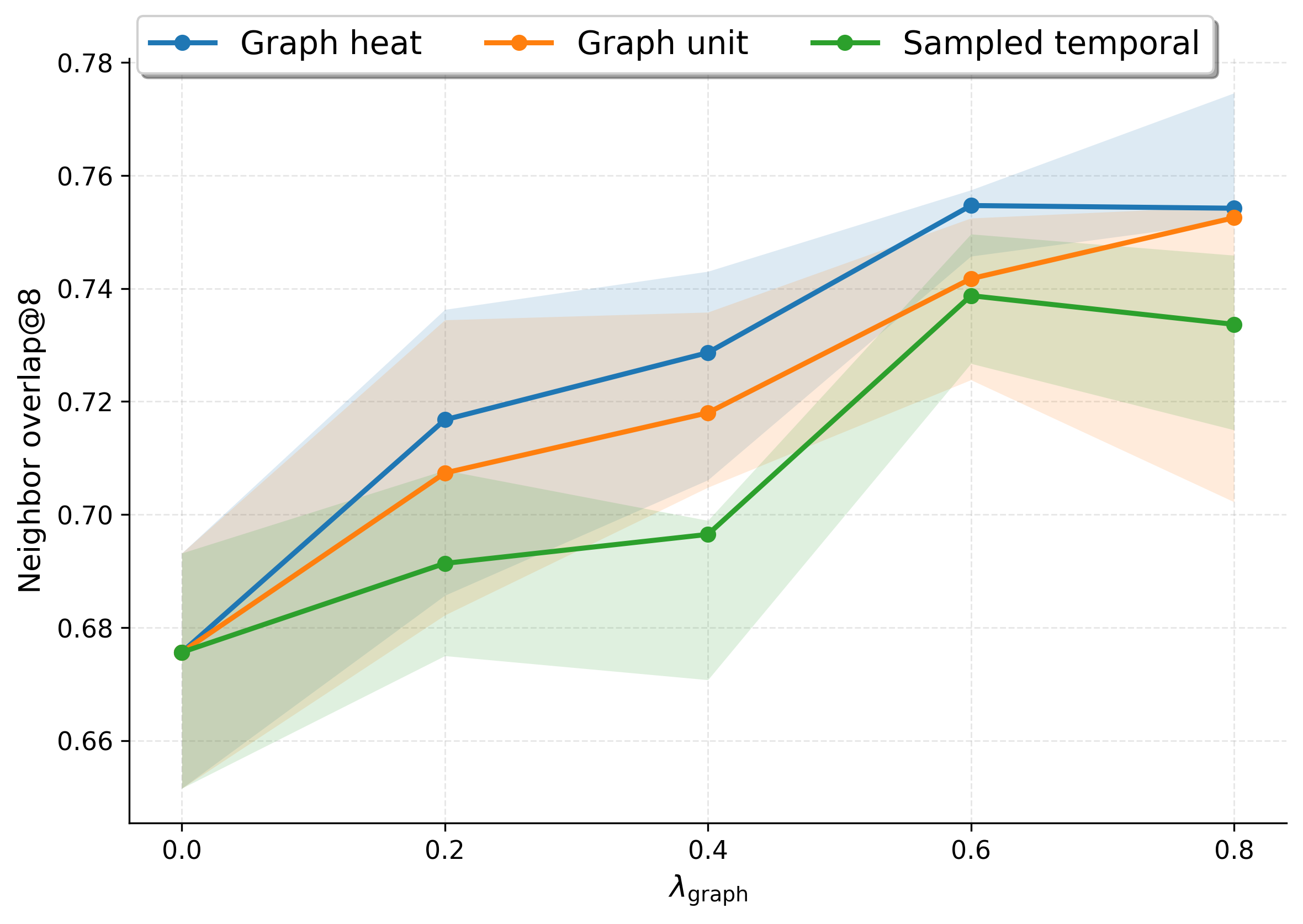}
    \includegraphics[width=0.32\textwidth]{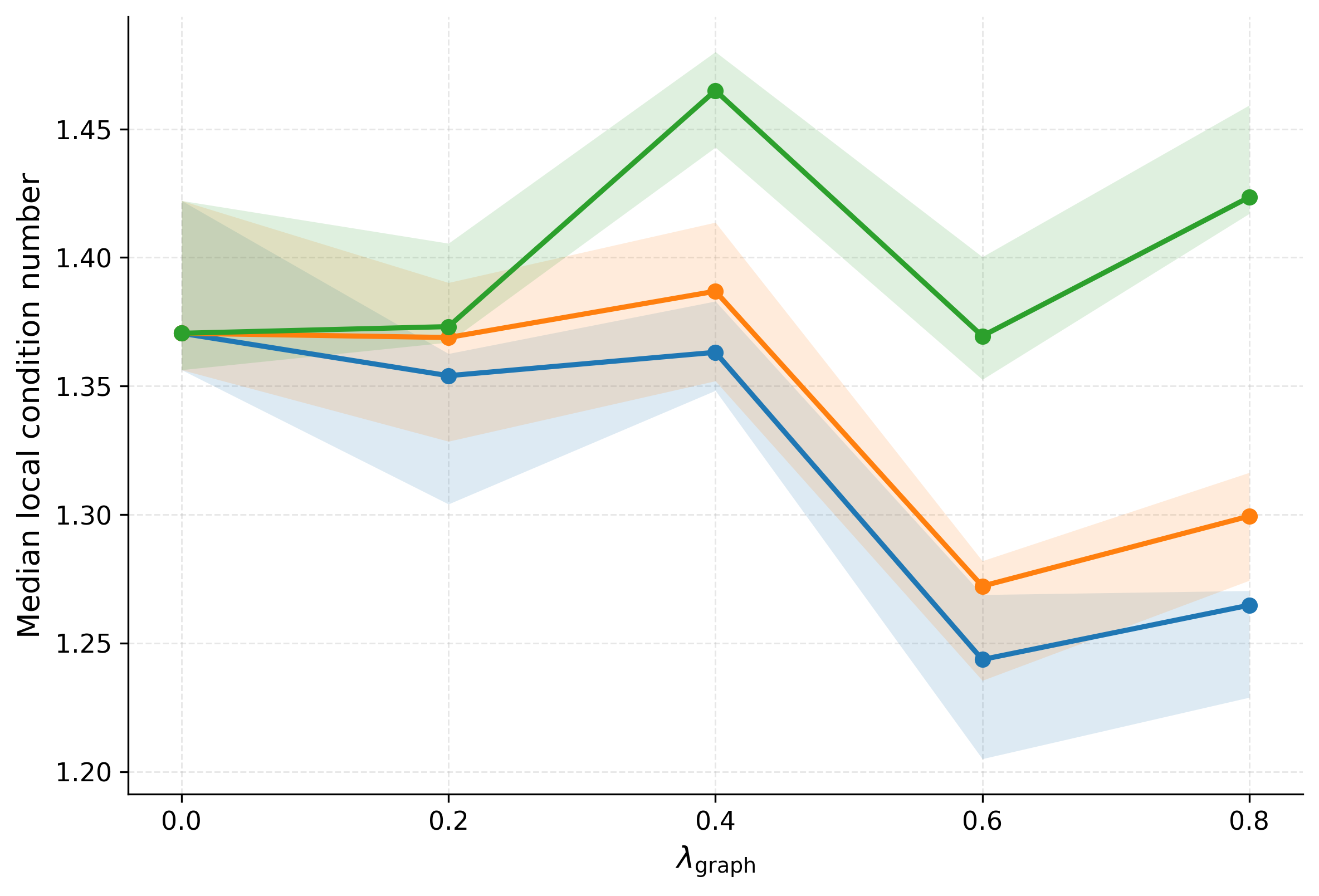}

    \caption{\textbf{Effect of relation construction on Planar representation geometry.} Edge distortion, neighborhood overlap, and median local conditioning under heat-weighted, unit-weighted, and sampled temporal relations. Curves show medians and interquartile ranges over 15 independent trials.}
 \label{fig:planar_relation_ablation}
\end{figure*}

\subsection{Emergence of learned free-space coordinates}
\label{app:planar_training_maps}
\begin{figure*}[t]
\centering
\small
\begin{tabular}{lccc}
 & Epoch 200 & Epoch 1000 & Epoch 2000\\[-1pt]
Brunovsk\'y & \includegraphics[width=.23\textwidth]{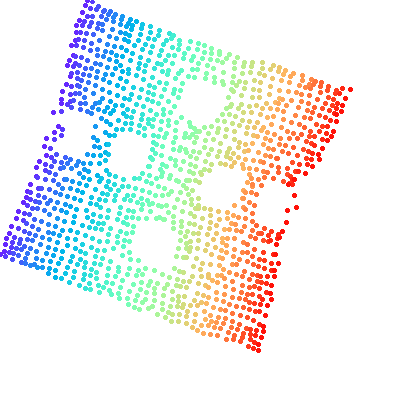} & \includegraphics[width=.23\textwidth]{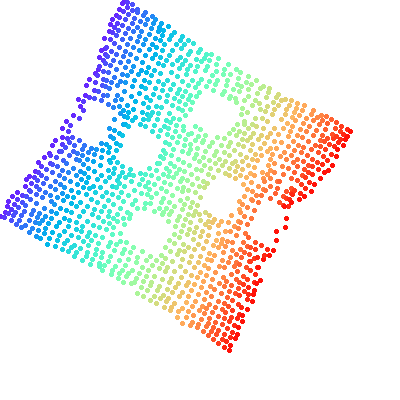} & \includegraphics[width=.23\textwidth]{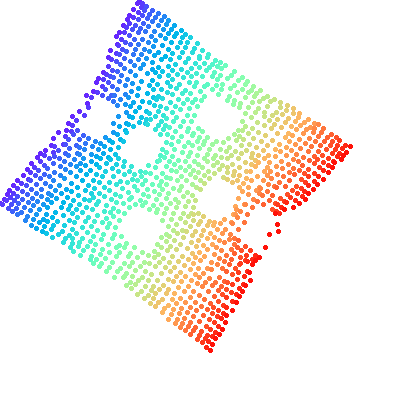}\\[-2pt]
Unconstrained affine & \includegraphics[width=.23\textwidth]{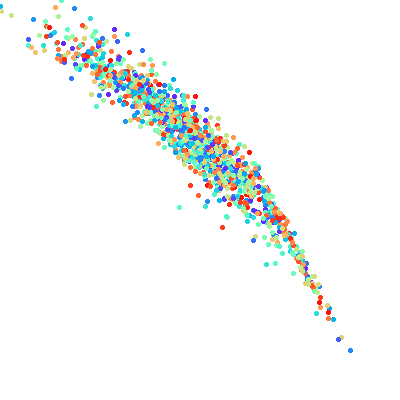} & \includegraphics[width=.23\textwidth]{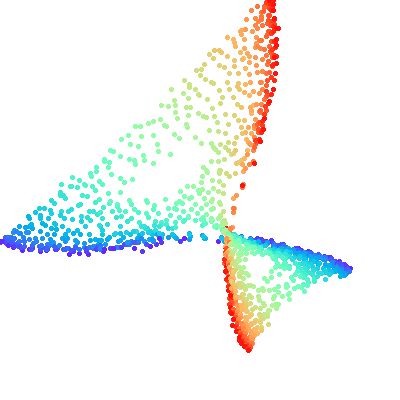} & \includegraphics[width=.23\textwidth]{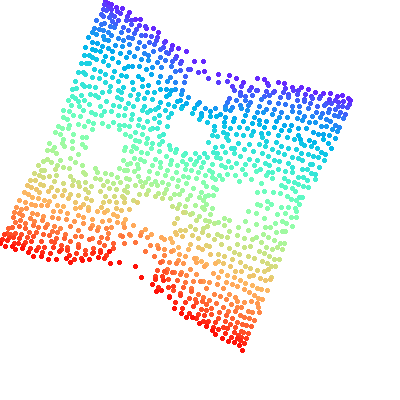}\\[-2pt]
Locally affine & \includegraphics[width=.23\textwidth]{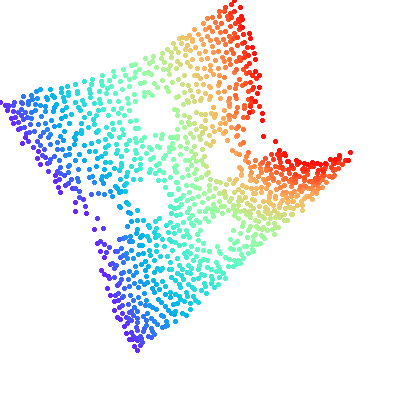} & \includegraphics[width=.23\textwidth]{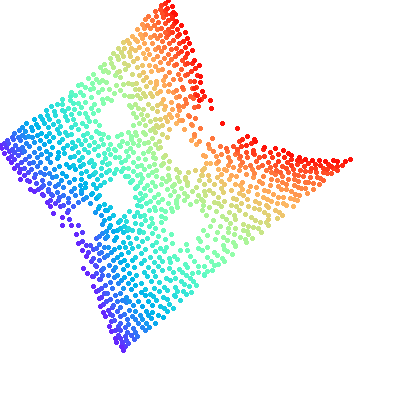} & \includegraphics[width=.23\textwidth]{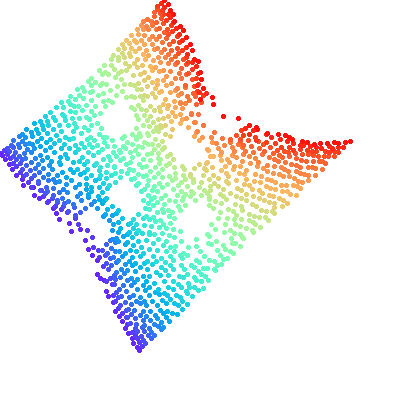}\\[-2pt]
Residual MLP & \includegraphics[width=.23\textwidth]{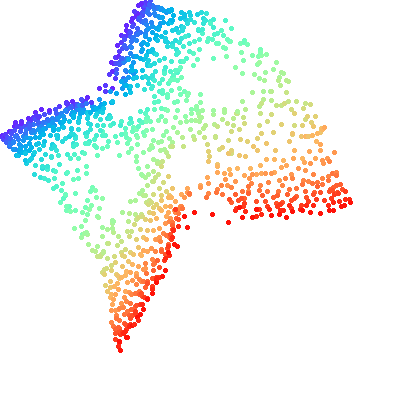} & \includegraphics[width=.23\textwidth]{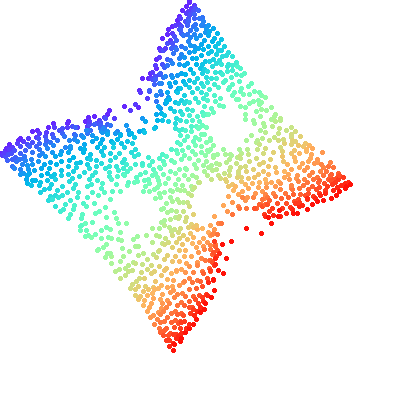} & \includegraphics[width=.23\textwidth]{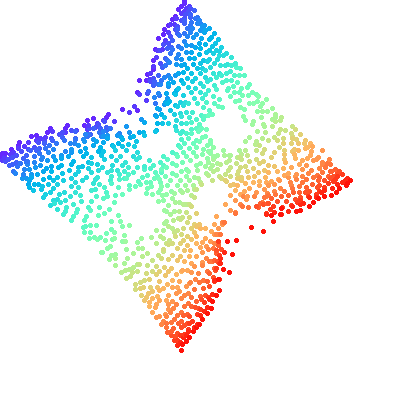}\\[-2pt]
PC3 & \includegraphics[width=.23\textwidth]{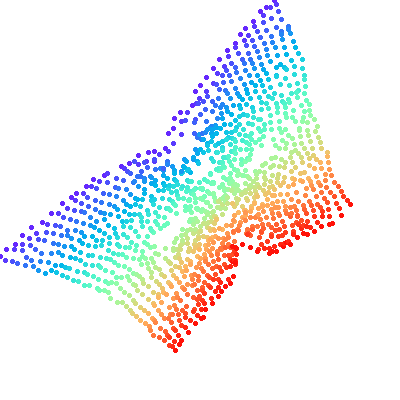} & \includegraphics[width=.23\textwidth]{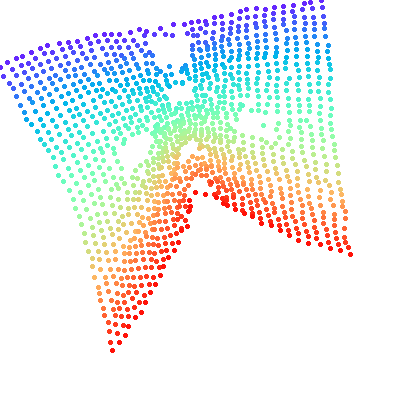} & \includegraphics[width=.23\textwidth]{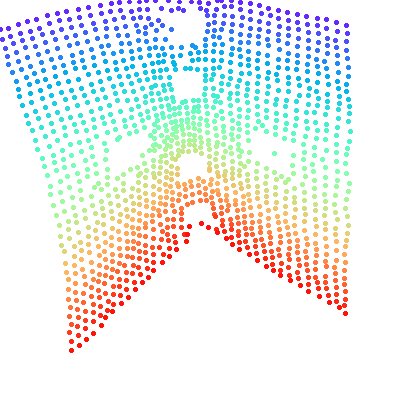}
\end{tabular}
\caption{\textbf{Formation of Planar embeddings during training.} Selected runs for the five dynamics and representation objectives at epochs 200, 1000 and 2000 (end of training). The contrast between structured and unconstrained global-affine models is visible before the final checkpoint.}
\label{fig:planar_training_maps}
\end{figure*}

Figure~\ref{fig:planar_training_maps} illustrates how the learned maps develop in representative runs. By epoch 200 (early training), the Brunovsk\'y map already displays a recognizable free-space arrangement, including the obstacle-induced gaps, and becomes more evenly organized by epoch 1000. In contrast, the unconstrained global-affine model initially compresses the physical domain into a narrow diagonal band with overlapping colors. It develops distinct branches by epoch 1000, and the final checkpoint recovers a recognizable obstacle-aware arrangement. This is a particularly informative comparison because both models implement a globally affine effective transition.

The locally affine and residual MLP models also recover a coarse obstacle-aware layout early, although their coordinate maps retain more pronounced bending or nonuniform stretching. PC3 initially exhibits a wedge-shaped arrangement that becomes more organized during training, while the central deformation persists. These training trajectories indicate that the structured global-affine parameterization promotes the early formation of spatially-meaningful coordinates. The distinction is more pronounced relative to the unconstrained affine model.

\subsection{Spatial distribution of geometric errors}
\label{app:planar_spatial_geometry}

\begin{figure*}[p]
\centering
\small
\begin{tabular}{lcc}
 & Orthogonal Brunovsk\'y & PC3\\
False neighbors & \includegraphics[width=.29\textwidth]{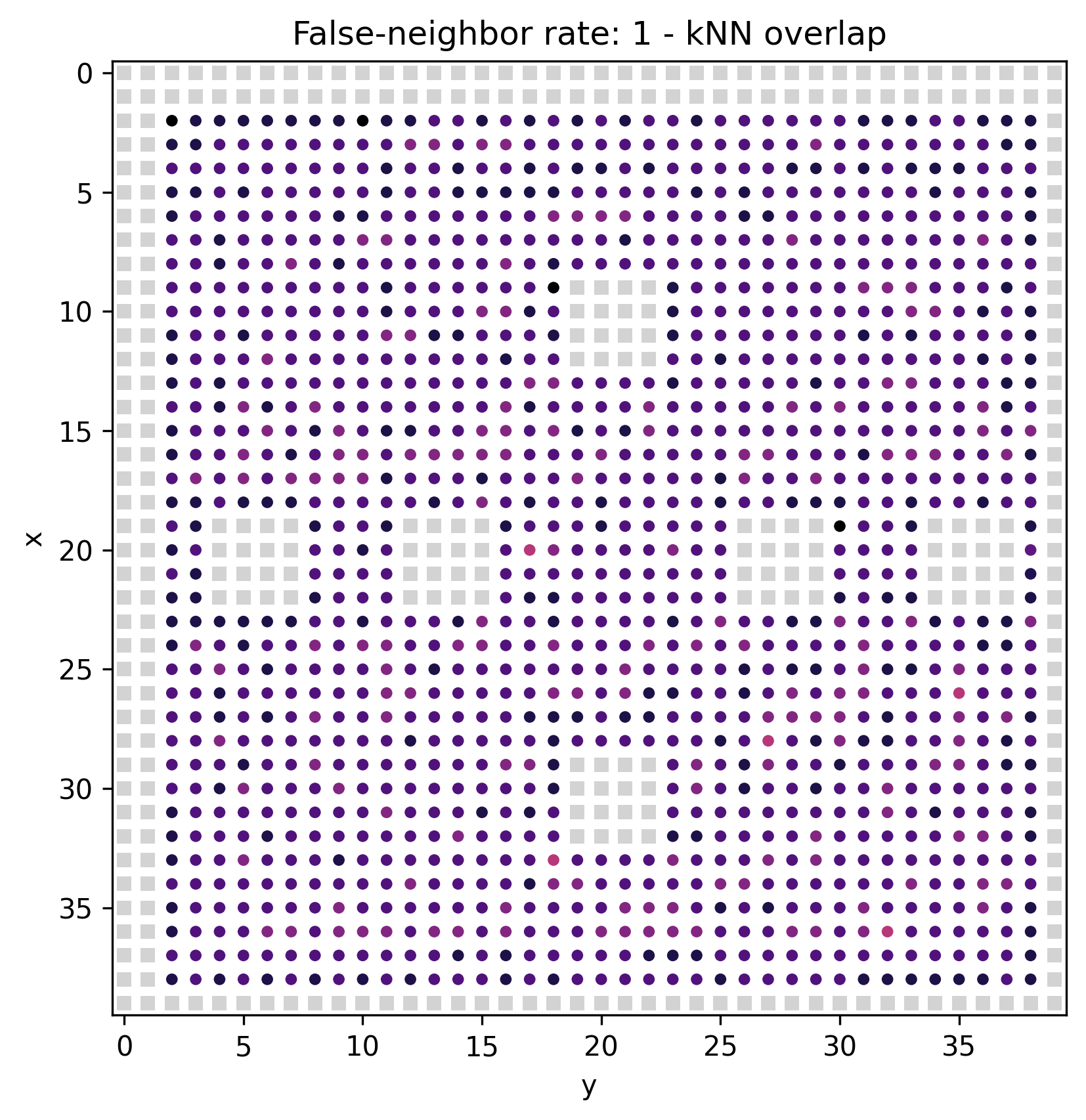} & \includegraphics[width=.29\textwidth]{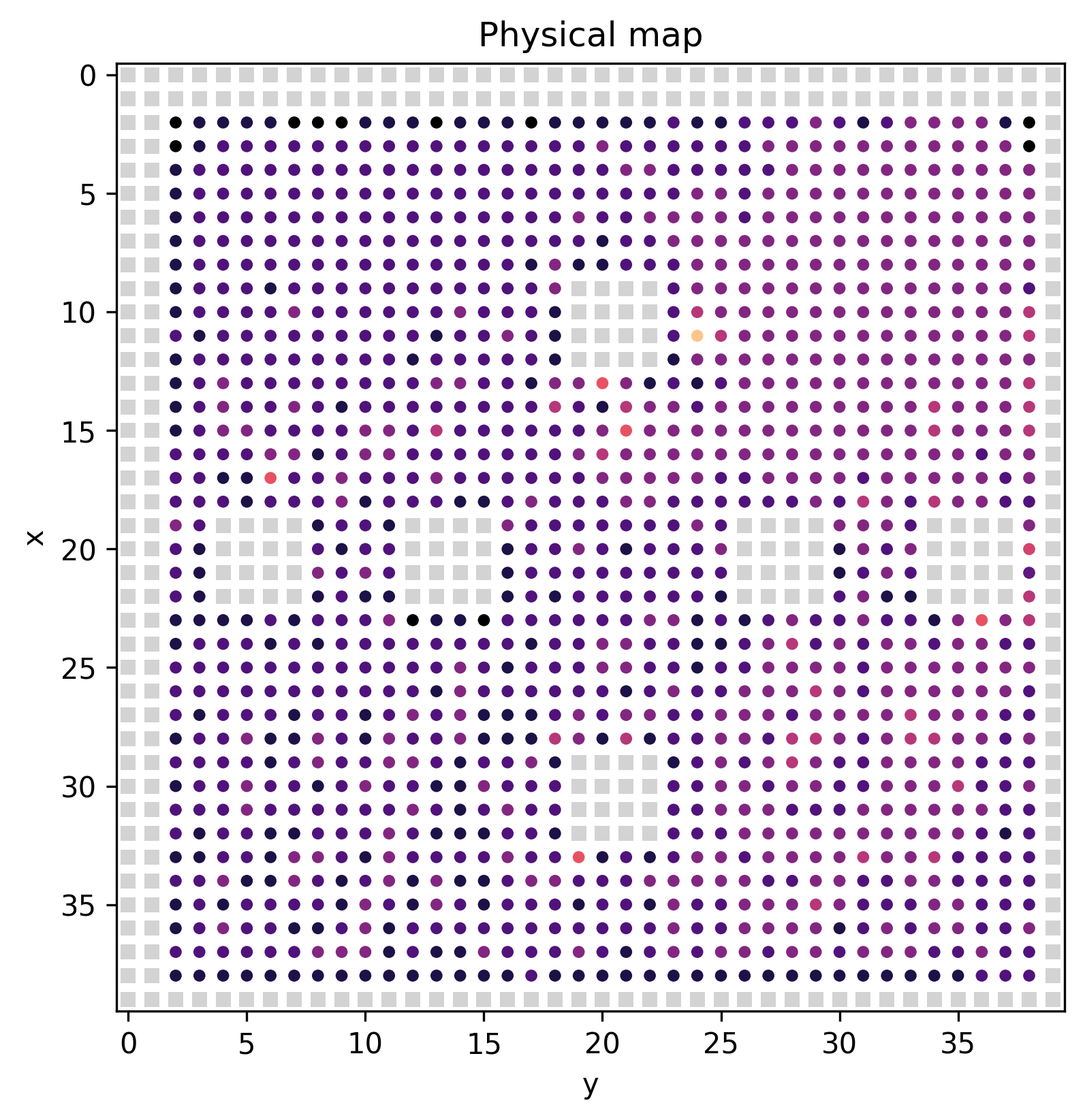}\\[-3pt]
Signed distortion & \includegraphics[width=.29\textwidth]{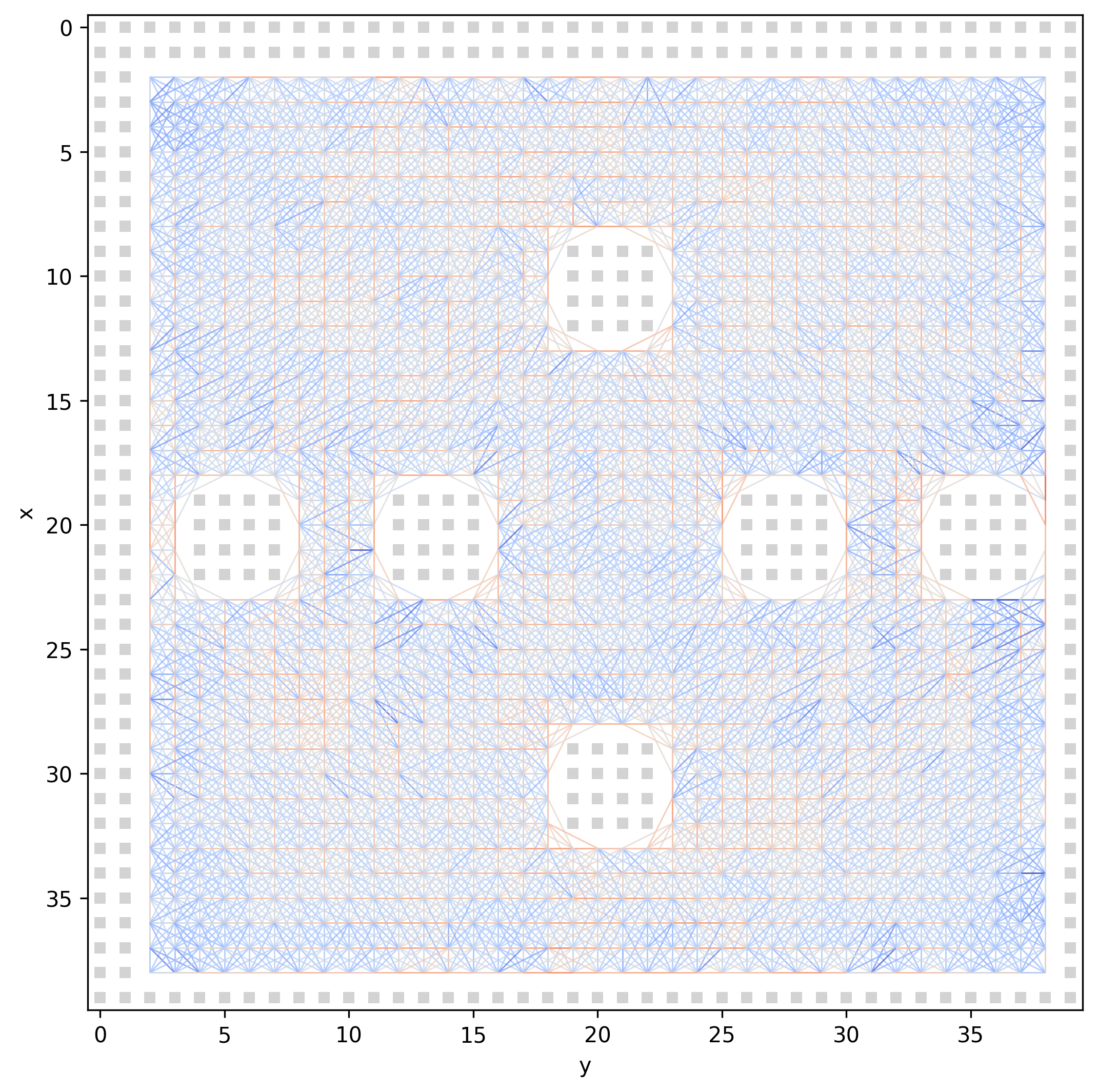} & \includegraphics[width=.29\textwidth]{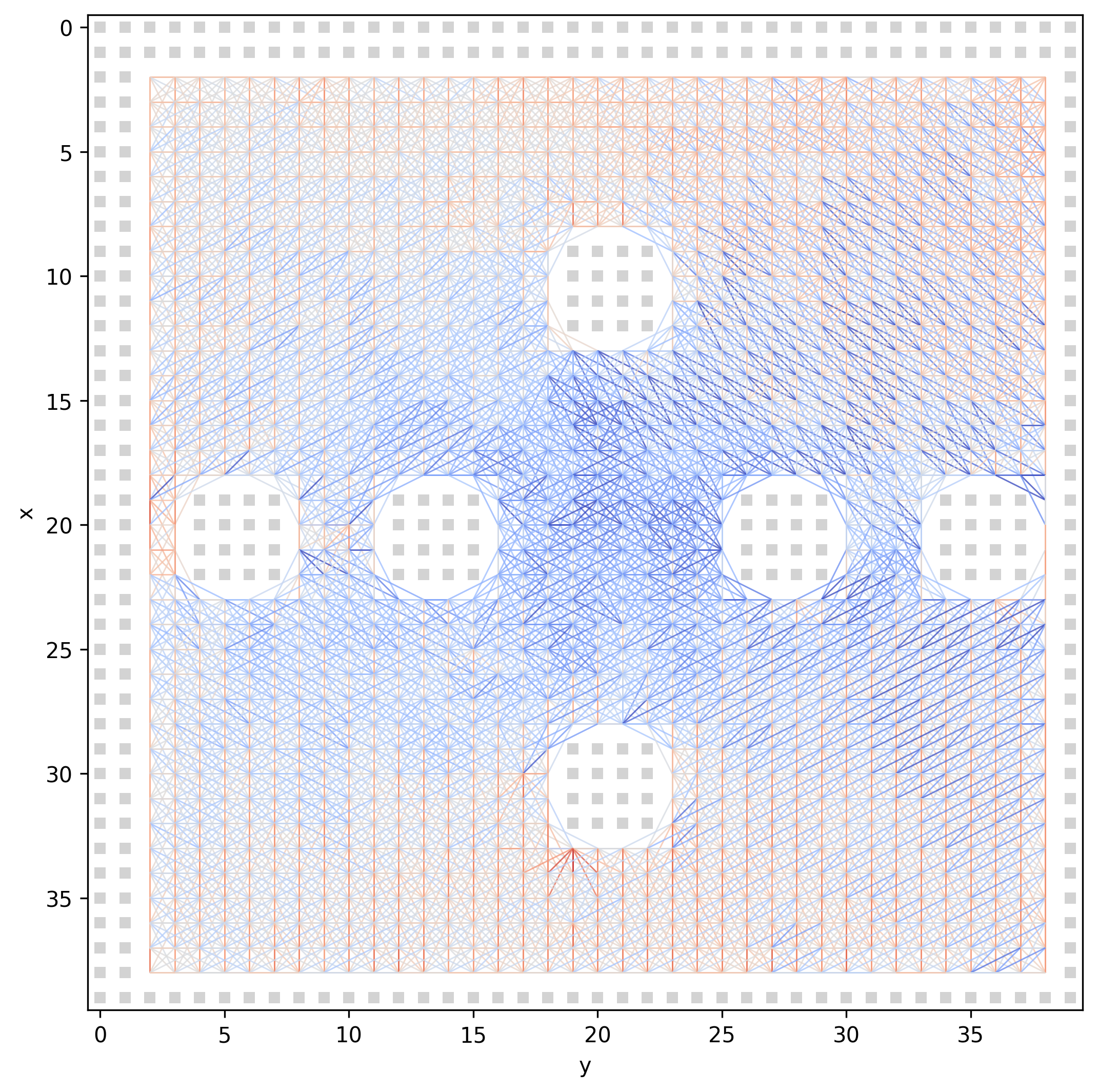}\\[-3pt]
Absolute distortion & \includegraphics[width=.29\textwidth]{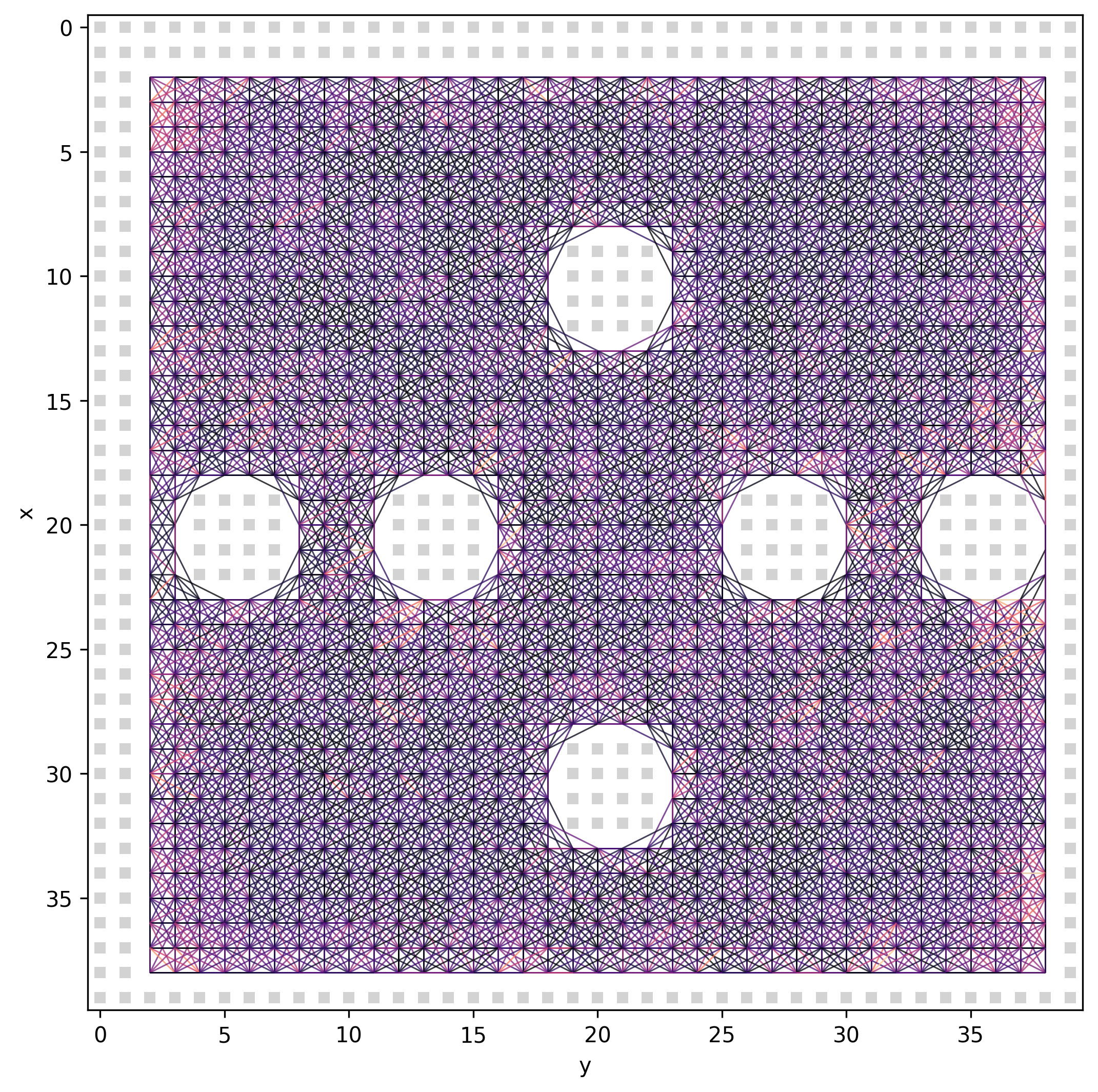} & \includegraphics[width=.29\textwidth]{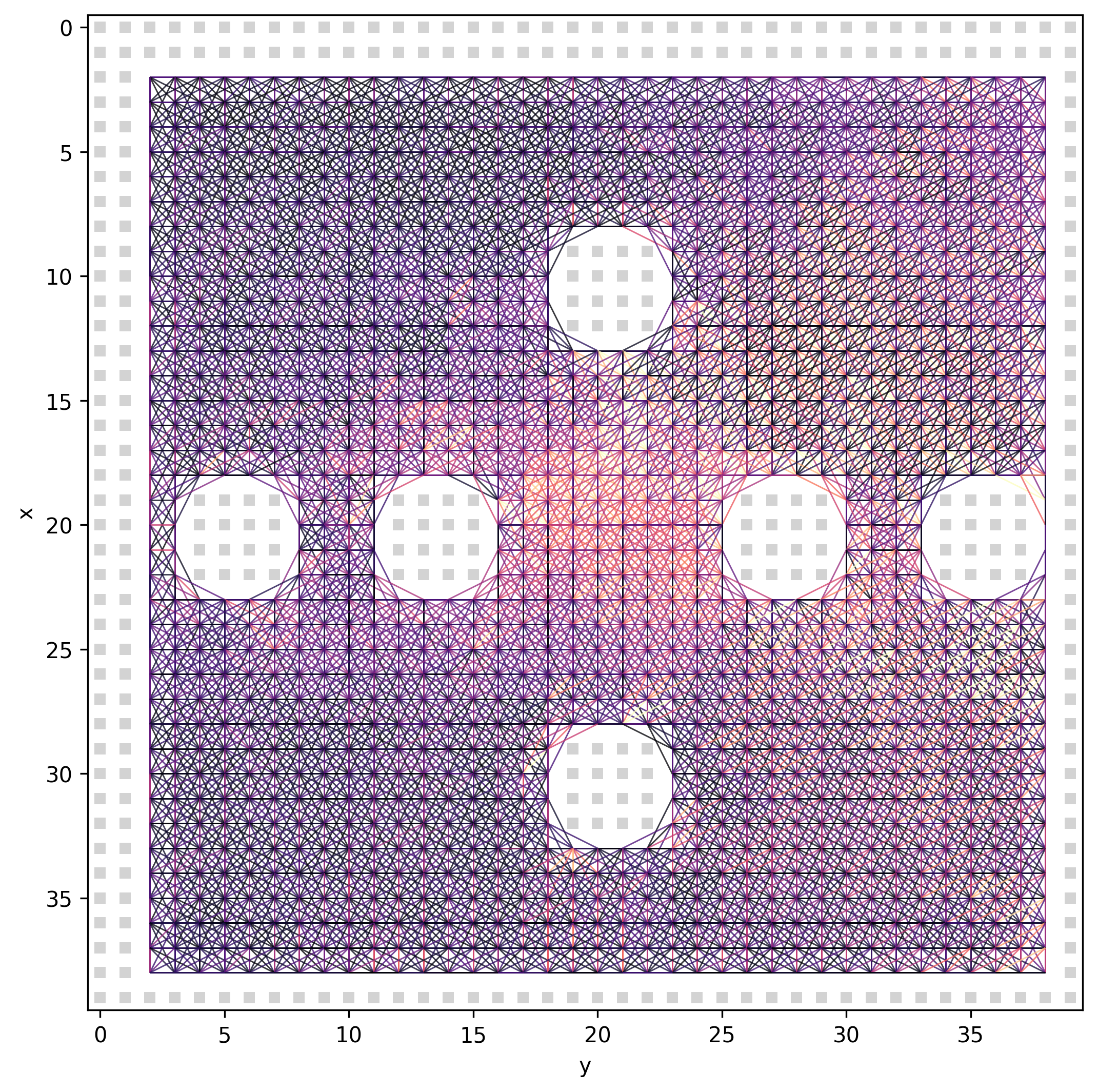}\\[-3pt]
Local conditioning & \includegraphics[width=.29\textwidth]{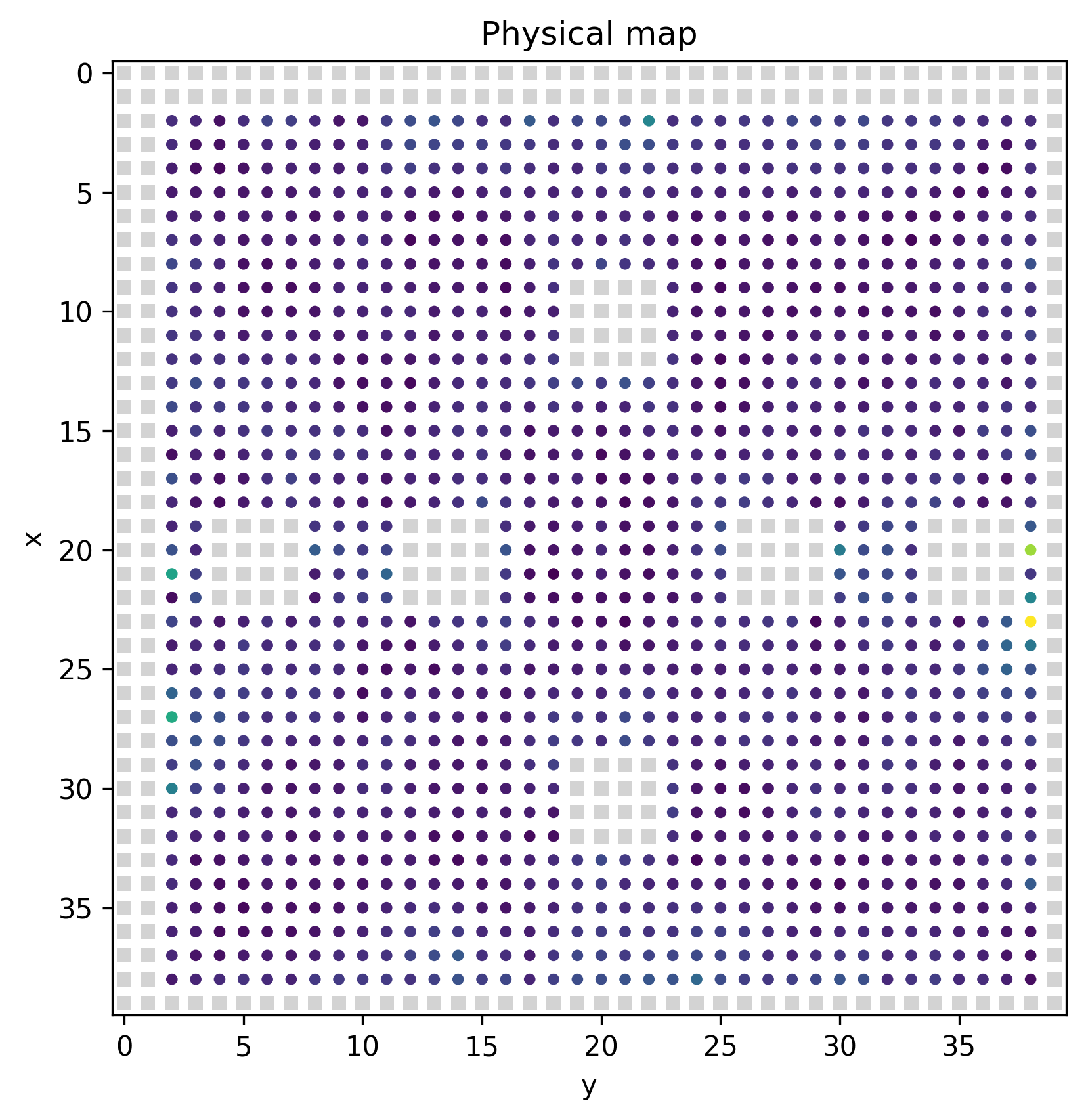} & \includegraphics[width=.29\textwidth]{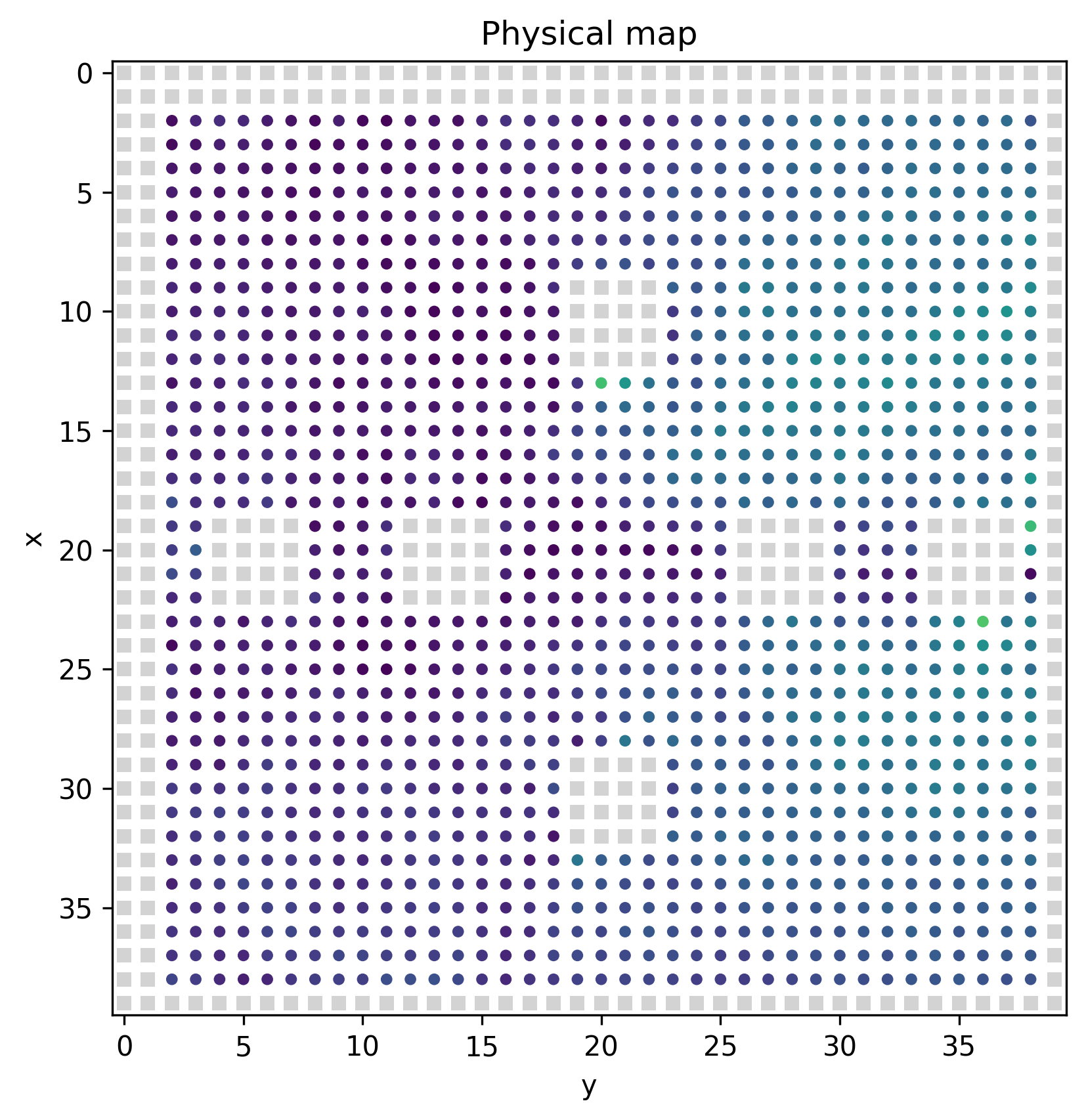}
\end{tabular}
\caption{\textbf{Spatial localization of representation error.} Representative physical-grid diagnostics for the Brunovsk\'y and PC3 embeddings, showing false-neighbor rates, signed and absolute scale-aligned edge distortion, and local $\log_{10}\kappa_i$. Gray regions are invalid physical states. Cross-seed summaries are in Table~\ref{tab:planar_geometry}.}
\label{fig:planar_spatial_geometry}
\end{figure*}

To locate the geometric differences summarized by Table~\ref{tab:planar_geometry}, Figure~\ref{fig:planar_spatial_geometry} displays the node- and edge-level diagnostics on the same physical free-space grid for representative Brunovsk\'y and PC3 models. The false-neighbor maps use the per-state complement of \ref{eq:planar_neighborhood_overlap}, while the signed and absolute distortion maps derive from \ref{eq:planar_edge_distortion}. The conditioning panels display the local estimates in \ref{eq:planar_conditioning_measures}.

Brunovsk\'y exhibits relatively low false-neighbor rates over most of the valid domain, with localized increases near obstacles and passage boundaries. PC3 has a broader region of elevated false neighbors toward the right-hand side of the map. Its signed-distortion plot also shows a spatially coherent central band of edge contraction, with neighboring regions of expansion, whereas the Brunovsk\'y distortions are weaker and more dispersed. The absolute-distortion panels confirm that PC3 allocates larger geometric errors around the central obstacle corridors. The most pronounced difference is in local conditioning, which remains low across much of the Brunovsk\'y map but is elevated over a large right-side region under PC3. The extended regions of elevated anisotropy in PC3 are consistent with its larger median and upper-tail condition numbers, while the distortion patterns near the central passages help explain its poorer local metric preservation. Together with the training snapshots and Table~\ref{tab:planar_geometry}, the spatial comparisons show that the Brunovsk\'y predictor maintains more uniform local coordinate geometry across the valid physical domain.

\section{Latent-space iLQR and control evaluation protocol}
\label{app:visual_control_protocol}

We follow the latent-space iLQR-MPC procedure of \citet{levine2020pcc,shu2020predictive}. Given the current observation history $h_t$, the encoder provides the initial latent state $z_t=E_\theta(h_t)$. The controller optimizes a finite-horizon action sequence under the learned dynamics:
\begin{equation}
\begin{aligned}
\min_{U_t}\quad&
\sum_{k=0}^{H-1}
\ell_k(\widehat z_{t+k|t},u_{t+k|t}) +\ell_T(\widehat z_{t+H|t}),\\
\text{s.t.}\quad&
\widehat z_{t|t}=E_\theta(h_t),\quad \widehat z_{t+k+1|t}=\widehat\Psi(\widehat z_{t+k|t},u_{t+k|t}),
\end{aligned}
\label{eq:visual_control_ilqr}
\end{equation}
where $H$ is the planning horizon, and $\ell_k$ and $\ell_T$ denote the task-dependent running and terminal costs. At each iteration, iLQR linearizes the learned dynamics and forms a quadratic approximation of the objective around a nominal trajectory. A backward pass computes local control updates, followed by a forward pass that refines the trajectory. The first optimized action is applied to the environment, and the procedure is repeated using the subsequent observation. We refer to \citet[Appendix B]{levine2020pcc} for a detailed derivation of latent-space iLQR and its receding-horizon implementation.

For each environment, we use a common planning budget across all methods, including the iLQR planning horizon, iteration budget, and solver settings. The benchmark-specific encoder architectures and offline data budgets follow the experimental conventions in \citet[Appendix B.2.2]{shu2020predictive}. All methods within an environment use the same evaluation subtasks and controller settings.

\end{document}